\documentclass{article}
\PassOptionsToPackage{numbers,sort&compress}{natbib}
\usepackage[preprint]{neurips_2026}
\usepackage[utf8]{inputenc}
\usepackage[T1]{fontenc}
\usepackage{amsmath,amssymb}
\usepackage{booktabs,graphicx,microtype,xcolor}
\usepackage{tikz}
\usetikzlibrary{arrows.meta,calc}
\usepackage[hidelinks]{hyperref}
\definecolor{Navy}{HTML}{202327}
\definecolor{Ink}{HTML}{242627}
\definecolor{Muted}{HTML}{52585A}
\definecolor{Wire}{HTML}{657F90}
\definecolor{Rule}{HTML}{CCD9E0}
\definecolor{Wash}{HTML}{F1F5F7}
\definecolor{Blue}{HTML}{55474A}
\definecolor{Ice}{HTML}{F2EFF0}
\definecolor{Teal}{HTML}{006C63}
\definecolor{Mint}{HTML}{E1F4EF}
\definecolor{Rust}{HTML}{A34617}
\definecolor{Sand}{HTML}{FCEDDF}
\definecolor{Plum}{HTML}{654798}
\definecolor{Lilac}{HTML}{F1EDFA}

\newcommand{\fine}{\sffamily\normalsize}
\newcommand{\micro}{\sffamily\small}
\newcommand{\xy}[1]{\path[use as bounding box] (0,0) rectangle (460,#1);}
\tikzset{
 paper/.style={x=1pt,y=1pt,>=Stealth,font=\fine,inner sep=1pt,outer sep=0pt,text=Navy},
 edge/.style={draw=Wire,line width=.85pt,-{Stealth[length=4.5pt,width=4pt]},shorten >=1pt},
 link/.style={draw=Wire,line width=.85pt},
 dash/.style={draw=Wire,densely dashed,line width=.7pt},
 block/.style={rounded corners=3pt,draw=Blue!78,fill=Ice,text=Navy,line width=.65pt,minimum height=23pt,align=center,inner xsep=5pt,inner ysep=3.5pt},
 green/.style={block,draw=Teal!78,fill=Mint},
 amber/.style={block,draw=Rust!75,fill=Sand},
 grey/.style={block,draw=Wire!65,fill=Wash},
 purple/.style={block,draw=Plum!76,fill=Lilac},
 tag/.style={font=\micro\bfseries,anchor=west,text=Muted},
 smalltext/.style={font=\micro,text=Muted},
}

\definecolor{FlowAccent}{HTML}{365486}
\definecolor{FlowTint}{HTML}{EDF2F8}
\definecolor{FlowLine}{HTML}{535961}
\definecolor{FlowRule}{HTML}{CDD1D6}
\definecolor{FlowPaper}{HTML}{F7F7F7}
\tikzset{
  comparison/.style={paper,
    panel/.style={font=\sffamily\bfseries\large,anchor=base west,inner sep=0pt},
    cell/.style={rectangle,rounded corners=3pt,draw=FlowLine,fill=white,line width=.65pt,
                 minimum height=20pt,inner xsep=3pt,inner ysep=1pt},
    focus/.style={draw=FlowAccent,fill=FlowTint,text=FlowAccent,line width=1pt},
    dependency/.style={line width=.8pt,draw=FlowLine,
                       -{Stealth[length=4.2pt,width=4pt]},shorten >=.6pt},
    separator/.style={draw=FlowLine,line width=.65pt},
    hairline/.style={draw=FlowRule,line width=.5pt}}}

\newcommand{\comparisonhead}[3]{%
  \node[panel] at (0,#1) {(a) #2};
  \node[panel] at (240,#1) {(b) #3};
  \draw[separator] (0,{#1-8})--(220,{#1-8}) (240,{#1-8})--(460,{#1-8});
  \draw[hairline] (230,{#1-13})--(230,2);}

\newcommand{\planline}{\noalign{\color{Rule}\hrule height .4pt}}

\newcommand{\planhead}[1]{\textcolor{Muted}{\bfseries #1}}

\newcommand{\best}[1]{\textcolor{Teal}{\textbf{\boldmath #1}}}

\newcommand{\paperTitle}{ENIGMA: Equivalent but Non-Isomorphic Computational Graphs for Model Training Acceleration}
\newcommand{\paperSubtitle}{LLM-Guided Optimization of Step Time, Peak Memory, and Numerical Error}
\title{\mdseries
\textbf{ENIGMA:} \textbf{E}quivalent but \textbf{N}on-\textbf{I}somorphic\\
Computational \textbf{G}raphs for \textbf{M}odel Training \textbf{A}cceleration\\[5pt]
{\large\itshape\paperSubtitle}}
\author{%
  Zheng Li \qquad Jerry Cheng \qquad Huanying Helen Gu\\[2pt]
  Department of Computer Science, New York Institute of Technology\\
  New York, NY 10023, USA\\
  \texttt{zli66@nyit.edu\quad jcheng18@nyit.edu\quad hgu03@nyit.edu}%
}
\hypersetup{pdftitle={\paperTitle\space — \paperSubtitle},pdfauthor={Zheng Li, Jerry Cheng, Huanying Helen Gu}}
\begin{document}
\pdfbookmark[0]{\paperTitle}{title}\label{titlepage}
\maketitle
\begin{abstract}
The growing hardware demands of large models have made training increasingly inaccessible to universities and small research institutions. How much of this computational cost is intrinsic to the model, and how much depends on how we compute it?

We formulate the entire training process, including forward computation, loss evaluation, backpropagation, and optimization, as a unified state transition. The same mathematical state transition can be realized through numerous equivalent but non-isomorphic computation graphs.

We propose ten claims to guide large language models in discovering such graphs for faster computation, lower memory consumption, and higher numerical accuracy.

% Section 3.2. Use the measured median over the paired compiled cases only.
Across six model families on one RTX A6000, the rewritten updates achieved a median $1.408\times$ speedup over compiled baselines in 83 timed comparisons. Two further workloads fit only after rewriting.
\par\smallskip
\noindent We plan to release the implementations at\\
\mbox{\textcolor{Teal}{\url{https://huggingface.co/UniversalAlgorithmic/ENIGMA}}}.
\end{abstract}

\section{Introduction}\label{sec:introduction}

The growing computational demands of large neural networks have created substantial barriers to research, particularly for universities and small research institutions with limited access to advanced hardware. As models continue to grow, an increasingly important question is how researchers can train them more efficiently using the computational resources already available to them.

To address this question, we begin with two observations.

% web/strategies.js:408-417 and paper/latex/strategies/01-update.tex
\textbf{Observation 1. The standard training procedure is sufficient but not necessary.} Conventionally, a model makes predictions, a loss function measures their error, backpropagation computes gradients, and an optimizer updates the parameters. Given a batch $\mathcal B_t$, these four stages implement a single transition from the current training state $\mathcal S_t$ to the next,
\[
\mathcal S_{t+1}=\mathcal F(\mathcal S_t,\mathcal B_t).
\]
An equivalent graph can update all persistent state without retaining any of the four stages. Even the model's predictions can disappear, allowing training to run independently of inference.

% web/strategies.js:420-478, 520-560 and paper/latex/strategies/02-complexity.tex
\textbf{Observation 2. More computation can make training faster and more accurate.} Computing an intermediate value twice can be faster than storing it and reading it back. Extra arithmetic can also expose parallelism or preserve small differences that rounding would otherwise erase.

% web/strategies.js:408-417, 448-478 and paper/latex/strategies/01-update.tex
%
  \begin{figure}[!ht]
    \centering
    \resizebox{1\linewidth}{!}{% web/index.html:43-54 and web/strategies.js:408-417, 562-570
% Search semantics: huggingface/experiments/dit/math-search-20261216/README.md
% These are schematic DAGs, not traces. Only (a) has stage labels.
% The candidate DAGs share only the state-transition interface with (a).
% paper/latex/figures/flow.tex:23
\begin{tikzpicture}[comparison,
  code/.style={font=\normalfont\ttfamily\normalsize,anchor=base west,inner sep=0pt,text=Ink},
  number/.style={font=\normalfont\ttfamily\small,anchor=base,inner sep=0pt,text=Muted},
  row/.style={font=\fine,anchor=base west,text=black,inner sep=0pt},
  stage/.style={cell,minimum width=100pt,inner sep=0pt},
  op/.style={circle,minimum size=14pt,inner sep=0pt,draw=FlowLine,
             fill=white,line width=.85pt},
  tagname/.style={font=\fine\bfseries,anchor=base},
  terminal/.style={font=\fine,inner sep=0pt,text height=8pt,text depth=2.5pt}]
\path[use as bounding box] (0,-23) rectangle (460,324);
\newcommand{\flowcodebox}[2]{%
  \fill[FlowPaper] (0,304) rectangle (#1,#2);
  \draw[FlowRule,line width=.5pt] (21,301) -- (21,{#2+3});}
\newcommand{\flowline}[2]{%
  \node[number] at (10.5,{302-13*#1}) {#1};
  \node[code] at (28,{302-13*#1}) {#2};}

\node[panel] at (0,313) {(a) Conventional training};
\node[panel] at (240,313) {(b) Rewritten update};
\flowcodebox{220}{217}
\flowline{1}{x, y = batch}
\flowline{2}{p = model(x)}
\flowline{3}{loss = criterion(p, y)}
\flowline{4}{\textcolor{FlowAccent}{loss.backward()}}
\flowline{5}{optimizer.step()}
\flowline{6}{optimizer.zero\_grad()}

\begin{scope}[xshift=240pt]
  \flowcodebox{220}{280}
  \flowline{1}{compute\_step(state, batch)}
  \node[row] at (28,258) {Updated in place};
  \node[code] at (122,258) {state\quad $\mathcal S_t\longrightarrow\mathcal S_{t+1}$};
  \draw[FlowRule,line width=.45pt] (28,248) -- (206,248);
  \node[row] at (28,232) {Return value};
  \node[code] at (122,232) {None};
\end{scope}

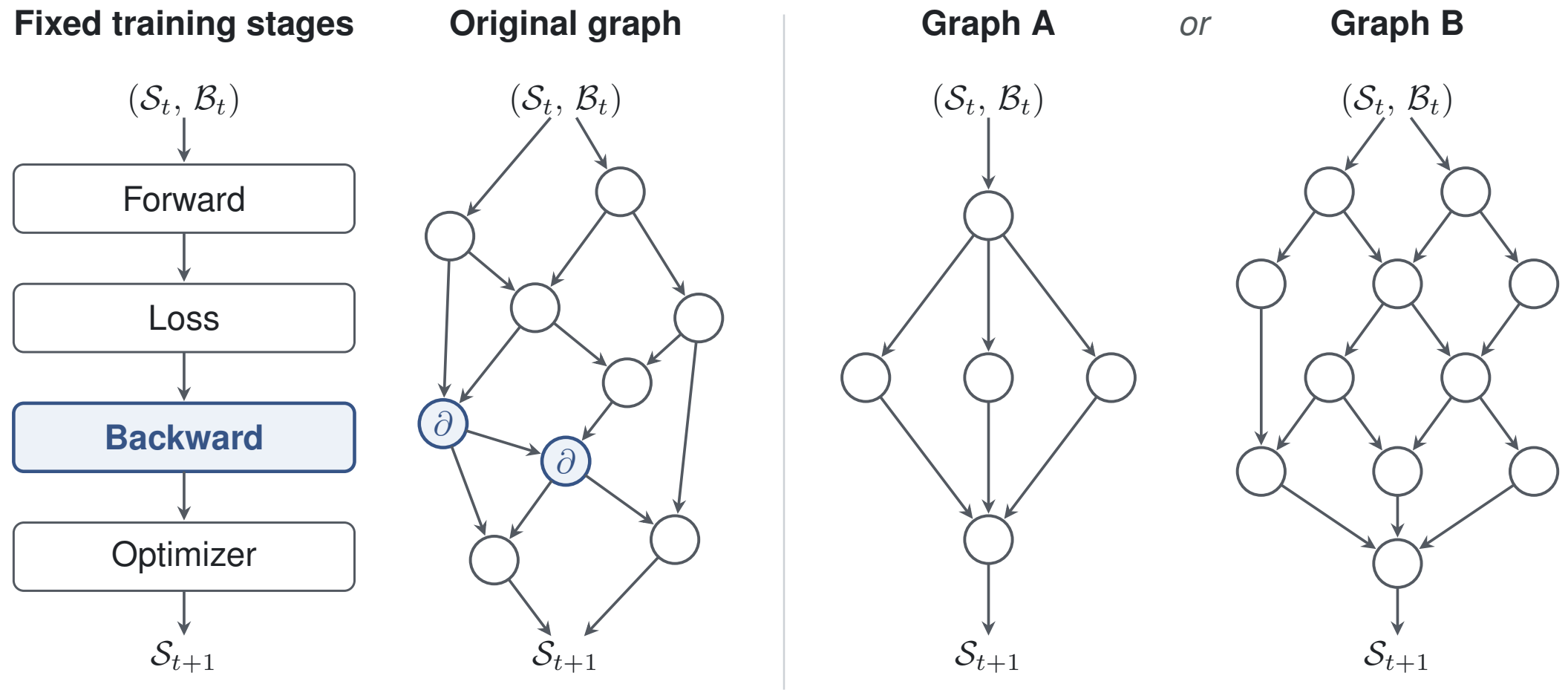
\draw[FlowLine,line width=.65pt] (0,207)--(220,207) (240,207)--(460,207);
\node[tagname] at (54,192) {Fixed training stages};
\node[tagname] at (166,192) {Original graph};
\node[tagname] at (290,192) {Graph A};
\node[tagname] at (410,192) {Graph B};
\node[font=\fine\itshape,anchor=base,text=Muted] at (350,192) {or};
\draw[FlowRule,line width=.55pt] (230,198)--(230,0);

\foreach \x/\id in {54/S,166/L,290/A,410/B}{
  \node[terminal] (in\id) at (\x,173) {$(\mathcal S_t,\,\mathcal B_t)$};
  \node[terminal] (out\id) at (\x,10) {$\mathcal S_{t+1}$};
}

% The backward stage and its gradient operations share an accent only in (a).
\begin{scope}
  \node[stage] (fwd) at (54,144) {Forward};
  \node[stage] (loss) at (54,109) {Loss};
  \node[stage,focus] (bwd) at (54,74) {\bfseries Backward};
  \node[stage] (opt) at (54,39) {Optimizer};
  \foreach \i/\j in {inS/fwd,fwd/loss,loss/bwd,bwd/opt,opt/outS}
    \draw[dependency] (\i)--(\j);

  \node[op] (La) at (182,146) {};
  \node[op] (Lb) at (132,133) {};
  \node[op] (Lc) at (157,112) {};
  \node[op] (Ld) at (205,109) {};
  \node[op,focus] (Le) at (130,78) {$\partial$};
  \node[op,focus] (Lf) at (166,67) {$\partial$};
  \node[op] (Lg) at (198,44) {};
  \node[op] (Lh) at (145,38) {};
  \node[op] (Lj) at (184,90) {};
  \foreach \i/\j in {inL/La,inL/Lb,La/Lc,La/Ld,Lb/Lc,Lb/Le,Lc/Le,Lc/Lj,
                      Ld/Lj,Lj/Lf,Le/Lf,Ld/Lg,Le/Lh,Lf/Lh,Lf/Lg,Lg/outL,Lh/outL}
    \draw[dependency] (\i)--(\j);
\end{scope}

% Independent layouts for the alternative computations.
\node[op] (Aa) at (290,139) {};
\node[op] (Ab) at (254,91.5) {};
\node[op] (Ac) at (290,91.5) {};
\node[op] (Ad) at (326,91.5) {};
\node[op] (Ae) at (290,44) {};
\foreach \i/\j in {inA/Aa,Aa/Ab,Aa/Ac,Aa/Ad,Ab/Ae,Ac/Ae,Ad/Ae,Ae/outA}
  \draw[dependency] (\i)--(\j);

\node[op] (Ba) at (390,146) {};
\node[op] (Bb) at (430,146) {};
\node[op] (Bc) at (370,119) {};
\node[op] (Bd) at (410,119) {};
\node[op] (Be) at (450,119) {};
\node[op] (Bf) at (390,91.5) {};
\node[op] (Bg) at (430,91.5) {};
\node[op] (Bh) at (370,64) {};
\node[op] (Bi) at (410,64) {};
\node[op] (Bj) at (450,64) {};
\node[op] (Bk) at (410,37) {};
\foreach \i/\j in {inB/Ba,inB/Bb,Ba/Bc,Ba/Bd,Bb/Bd,Bb/Be,Bc/Bh,Bd/Bf,
                    Bd/Bg,Be/Bg,Bf/Bh,Bf/Bi,Bg/Bi,Bg/Bj,Bh/Bk,Bi/Bk,Bj/Bk,Bk/outB}
  \draw[dependency] (\i)--(\j);
% Lamprou et al., Theorem 3 (offset assignment for parallel execution).
\draw[FlowRule,line width=.5pt] (0,-3)--(460,-3);
\node[font=\fine,anchor=base,inner sep=0pt,text=black] at (230,-17)
  {Even with the graph fixed, optimal static memory allocation can be \textbf{NP-hard}~\citep{lamprou}.};
\end{tikzpicture}\unskip}
    \caption{\textbf{Could doing more computation make training faster?} In (a), $\partial$ marks gradient operations in the backward pass. In (b), Graph A has fewer nodes than the original graph, while Graph B has more. All three graphs are schematic. For every admissible state and batch, they must yield the same complete next state in exact arithmetic.}\label{fig:flow}
  \end{figure}

% web/strategies.js:562-594 and paper/latex/strategies/10-recombination.tex
These observations motivate the search for \emph{equivalent but non-isomorphic computation graphs}. In Figure~\ref{fig:flow}, preserving the four conventional stages could rule out both alternatives, while accepting only smaller graphs would discard Graph B before testing it. Even for a fixed parallel graph, finding an optimal static memory allocation is NP-hard~\citep{lamprou}. Predefined rewrite rules limit which graphs a search can reach. Rejecting every slower candidate can also discard a useful subgraph or prevent a later simplification. We propose \hyperref[sec:claims]{\textbf{ten claims}} to guide the search for shorter step times, lower peak memory, and smaller numerical errors. In ENIGMA, a large language model applies these claims to the fully expanded expressions, indices, and dependencies of a training update.

Section~\ref{sec:claims} develops the ten claims. In Section~\ref{sec:experiments}, we evaluate the resulting graphs across six model families, vary the workloads, and isolate the contributions of individual rewrites. Section~\ref{sec:related} compares ENIGMA with prior work. In Section~\ref{sec:discussion}, we discuss the limits of the evidence and show how a rewritten graph can be refolded into a different training pipeline. Section~\ref{sec:conclusion} summarizes the implications for graph selection. Appendices~\ref{app:guide}--\ref{app:comparison} provide links to the experiments, implementation details, a visual trace of a Transformer update, and a comparison of optimization strategies.

\clearpage
\section{Principles for Discovering\texorpdfstring{\\\hspace*{1.5em}}{ }Equivalent but Non-Isomorphic Computation Graphs}\label{sec:claims}
% The three subsections group the ten web strategies. Preserve each source identifier
% in the PDF outline, independently of reading order.
\newcounter{principle}
\newcommand{\sourceclaim}[2]{%
  \setcounter{principle}{\numexpr#1-1\relax}%
  \refstepcounter{principle}\label{sec:s#1}%
  \pdfbookmark[3]{Claim \theprinciple. #2}{claim.#1}}
\newcommand{\principlesubsection}[1]{%
  \subsection{#1}}
\begingroup
% Share stretch between illustrations and transitions instead of leaving
% a single large gap between examples on a page.
\setlength{\intextsep}{9pt plus .20fill minus 1pt}
\setlength{\parskip}{3pt minus 1.5pt}
% web/strategies.js:570
Many computation graphs can implement the same state transition in exact arithmetic (Figure~\ref{fig:flow}). Without these ten claims in the prompt, an LLM may treat layer boundaries, forward and backward passes, losses, gradients, and optimizer steps as mandatory and search only for simplifications, overlooking useful graph expansions. What makes one graph preferable to another?

\principlesubsection{Operation Counts, Parallelism, and Numerical Accuracy}\label{sec:arithmetic}
% web/strategies.js:408
% paper/latex/strategies/01-update.tex  SHA-256 a778bce2597e986d52ce344cb32a404f74cd197de71f9b2a4591e218c035d2d8
\sourceclaim{01}{One Update, Many Non-Isomorphic Graphs}
% web/strategies.js:408-417 and huggingface/experiments/qwen3-8b/p1-frontier-20261221/DERIVATION.md
Consider one term in Qwen3-8B's RMSNorm derivative. For a single token, it combines an input vector $x$ and a scaled output derivative $a$ to give one value per channel.
{
\[
    y_i=\sum_{j=1}^{4096} x_i x_j a_j
       =x_i\,\underbrace{\sum_{j=1}^{4096}x_j a_j}_{\text{shared sum}},
       \qquad i=1,\ldots,4096 .
\]}
As $j$ varies, $x_i$ stays fixed. Factoring it out replaces 4,096 sums with \hyperref[fig:rmsnorm]{one shared dot product}. Would it make sense to search only for graphs with fewer operations?

% web/strategies.js:420
% paper/latex/strategies/02-complexity.tex  SHA-256 f65155be9e6a0c5845052219213a2becb381c3f4ca33fe4b654398f3bc539821
\sourceclaim{02}{Simplest \texorpdfstring{$\ne$}{≠} Best}
% web/strategies.js:448
% paper/latex/strategies/03-parallelism.tex  SHA-256 8c9d118253b1168268bf19c917d293a06168c670a75f471fd135f484a0df1b6b
\sourceclaim{03}{More Operations \texorpdfstring{$\ne$}{≠} Less Efficiency}
% web/strategies.js:428-445
Consider what this rule would do to a cubic (Figure~\ref{fig:cubic}). Factoring out $x$ repeatedly gives Horner's form. Its three multiplications form a chain. Distributing $x$ gives Estrin's form, with four multiplications, three of which can start together.

  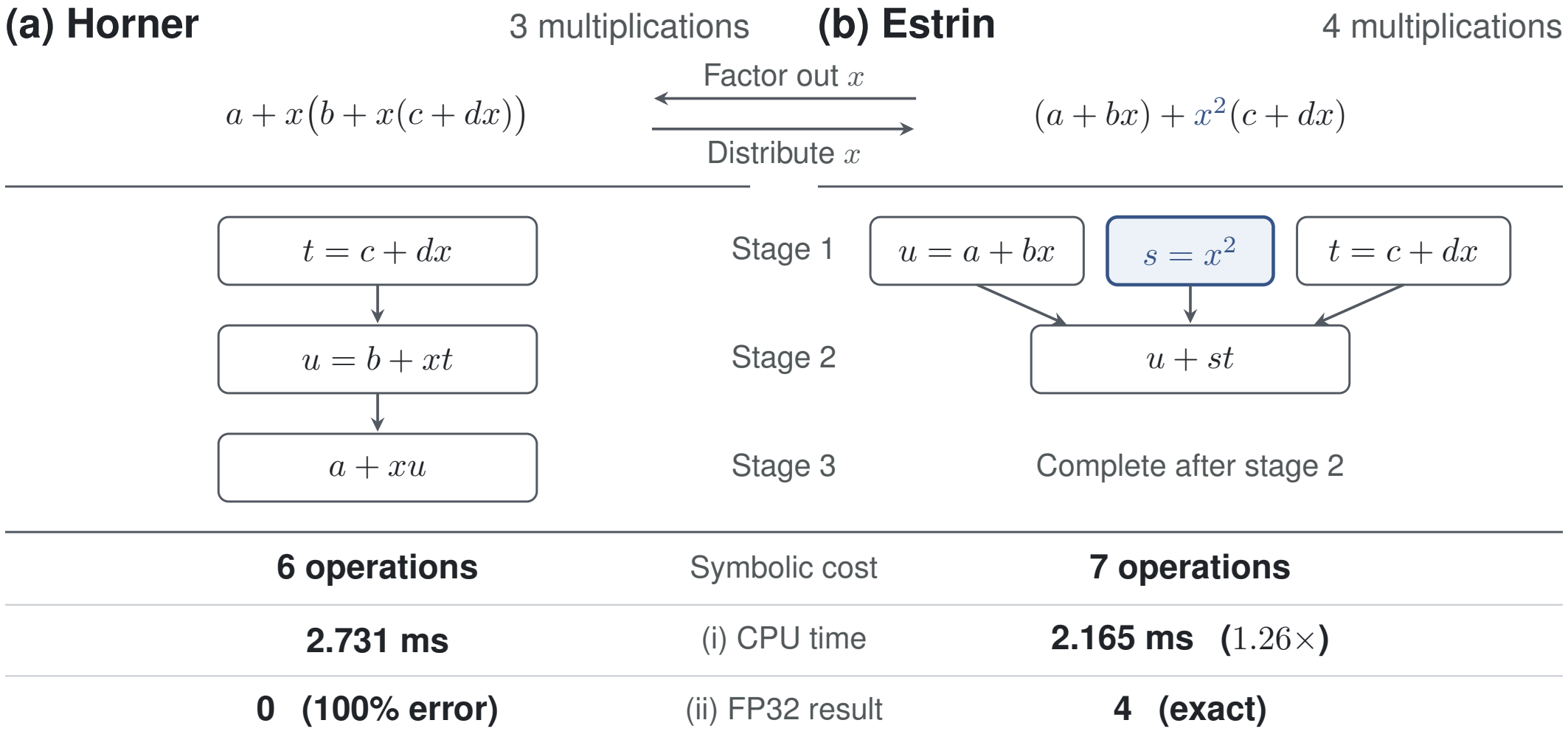
\begin{figure}[!ht]
    \centering
    \resizebox{1\linewidth}{!}{% Two independent demonstrations on the same pair of graphs.
% Web Strategies 02, CPU medians 2.730870 ms and 2.165260 ms.
% The error example has different coefficients and a known exact value.
\begin{tikzpicture}[comparison,
  count/.style={font=\fine,anchor=base east,inner sep=0pt,text=Muted},
  result/.style={font=\fine\bfseries}]
\xy{219}
\node[panel] at (0,208) {(a) Horner};
\node[panel] at (240,208) {(b) Estrin};
\node[count] at (220,208) {3 multiplications};
\node[count] at (460,208) {4 multiplications};
\node at (110,185) {$a+x\bigl(b+x(c+dx)\bigr)$};
\node at (350,185) {$(a+bx)+\textcolor{FlowAccent}{x^2}(c+dx)$};
\node[smalltext] at (230,197) {Factor out $x$};
\draw[dependency] (269,190)--(191,190);
\draw[dependency] (191,181)--(269,181);
\node[smalltext] at (230,174) {Distribute $x$};
\draw[separator] (0,164)--(220,164) (240,164)--(460,164);
% Nodes on the same row can start together. A multiply-add is one FMA.
\foreach \y/\n in {145/1,113/2,81/3}
  \node[smalltext] at (230,\y) {Stage \n};
\node[cell,minimum width=94pt] (ht) at (110,145) {$t=c+dx$};
\node[cell,minimum width=94pt] (hu) at (110,113) {$u=b+xt$};
\node[cell,minimum width=94pt] (hp) at (110,81) {$a+xu$};
\draw[dependency] (ht)--(hu);
\draw[dependency] (hu)--(hp);
\node[cell,minimum width=63pt] (eu) at (287,145) {$u=a+bx$};
\node[cell,minimum width=49pt,focus] (es) at (350,145) {$s=x^2$};
\node[cell,minimum width=63pt] (et) at (413,145) {$t=c+dx$};
\node[cell,minimum width=94pt] (ep) at (350,113) {$u+st$};
\draw[dependency] (eu.south)--([xshift=-36pt]ep.north);
\draw[dependency] (es.south)--(ep.north);
\draw[dependency] (et.south)--([xshift=36pt]ep.north);
\node[smalltext] at (350,81) {Complete after stage 2};
% SymPy counts x^2 as one power. The FP32 implementation computes x*x.
\draw[separator] (0,62)--(460,62);
\foreach \y/\s in {51/Symbolic cost,30/{(i) CPU time},9/{(ii) FP32 result}}
  \node[smalltext] at (230,\y) {\s};
\draw[hairline] (0,40.5)--(460,40.5) (0,19.5)--(460,19.5);
\node[result] at (110,51) {6 operations};
\node[result] at (350,51) {7 operations};
\node[result] at (110,30) {2.731 ms};
\node[result] at (350,30) {2.165 ms \enspace($1.26\times$)};
\node[result] at (110,9) {0 \enspace(100\% error)};
\node[result] at (350,9) {4 \enspace(exact)};
\end{tikzpicture}\unskip}
    \caption{\textbf{Fewer multiplications or fewer dependent stages?} (i) One million FP32 evaluations on one i7-11370H thread. (ii) A separate FP32 test at $x=2$ with $(a,b,c,d)=(-2\cdot10^8,10^8,-1,1)$.}\label{fig:cubic}
  \end{figure}

% web/strategies.js:466
% paper/latex/strategies/04-rounding.tex  SHA-256 8f2e46e6bb1181fd17e1ac981d8b9bc71b428dec729f52963d675f9c8bbf2757
\sourceclaim{04}{Extra Operations Can Reduce Rounding Error}
SymPy's default cost measure favors Horner~\citep{sympy}. Estrin ran $1.26\times$ faster. Extra work can also \hyperref[example:dit-more]{reduce step time in DiT}.

The same rewrite changes which quantities round first. In Figure~\ref{fig:cubic}(ii), Horner rounds $10^8+2$ to $10^8$ in FP32 and returns $0$. Estrin cancels the large terms first and returns the exact value $4$. Reordering can also preserve a small difference between two square roots (Section~\ref{sec:related}).

% web/strategies.js:479
% paper/latex/strategies/05-error-cancellation.tex  SHA-256 57e88b334a1913d5d66122b254b9bffbb66aae8cd129ec2c2a98c108a91d7422
\sourceclaim{05}{Two FP32 Graphs Can Estimate an FP64 Result}
% web/strategies.js:479-491 and the two sets of coefficients in the appendix.
Can two errors cancel? In Figure~\ref{fig:cubic}, set $x=1$ and $(a,b,c,d)=(-M,1,M,k)$ with $M=2^{24}+4$. At $k=2$, Horner returns $4$ and Estrin $2$ in FP32. Their mean is exact. At $k=4$, both return $4$ instead of $5$.

\principlesubsection{Graph Selection under Memory Constraints}\label{sec:resources}
% web/strategies.js:493
% paper/latex/strategies/06-memory.tex  SHA-256 e4e84f025be2c411759a9b0dc0847017415724fd9ddfcd11c997f46c41dc9d8f
\sourceclaim{06}{Selecting Graphs to Fit GPU Memory}
Can we afford both evaluations? Two independent branches each need 3\,GiB and half the GPU's compute capacity. At 4\,GiB they take turns. At 6\,GiB they can overlap (Figure~\ref{fig:memory}a--b)~\citep{lamprou}. Only \hyperref[example:dit-budget]{two of 16 DiT-S/2 schedules} fit in 460\,MiB. All fit in 640\,MiB.

% web/strategies.js:506
% paper/latex/strategies/07-batching.tex  SHA-256 5ac6a18aa6e5e1e965fd831b6d5dd75491132650088b674e9596965b95d33115
\sourceclaim{07}{Batching Operations to Reduce Kernel Launches}\phantomsection\label{example:momentum}
Short operations can spend much of their time waiting for kernel launches. Grouping MobileNetV2 momentum updates reduced the launch count from 474 to 11.
\clearpage
\setlength{\parskip}{4pt}

  \begin{figure}[!ht]
    \centering
    \resizebox{1\linewidth}{!}{% web/strategies.js:309 and 493--505. Left pair: two independent operators at half compute capacity each.
% Right pair: schematic, not a measurement. Assume the peak scales with
% physical batch size here. Both halves of (d) belong to ONE update.
\begin{tikzpicture}[comparison,
    heading/.style={panel,font=\sffamily\bfseries\normalsize},
    op/.style={cell,minimum width=38pt,minimum height=29.4pt,inner sep=0pt},
    batch/.style={cell,fill=FlowAccent!20,draw=FlowLine,minimum width=74pt,
                  minimum height=39pt,inner sep=0pt},
    samepeak/.style={FlowAccent,line width=1.05pt,dash pattern=on 4pt off 2pt},
    axislabel/.style={font=\micro,text=Muted,inner sep=0pt},
    peak/.style={font=\fine\bfseries,inner sep=0pt}]
\xy{146}
\begin{scope}[yshift=27pt]
\node[heading] at (0,108) {(a) Overlap};
\node[heading] at (108,108) {(b) Serialize and reuse};
\node[heading] at (240,108) {(c) Original};
\node[heading] at (356,108) {(d) Rewrite};
\draw[separator] (0,100)--(220,100) (240,100)--(460,100);
\draw[hairline] (230,95)--(230,-26);
% The same vertical scale in all panels: ten points per GiB.
\foreach \offset/\id in {0/0,111/1,240/2,356/3}{
 \begin{scope}[xshift=\offset pt]
 \draw[dependency] (10,16)--(104,16);
 \draw[dependency] (10,16)--(10,93);
 \node[axislabel,anchor=east] at (7,16) {0};
 \ifnum\id<2
   \node[axislabel,anchor=east] at (7,56) {4};
   \foreach \n in {3,6}{\node[axislabel,anchor=east] at (7,{16+10*\n}) {\n};}
   \node[op] at (32,31) {$f(x)$};
   \ifnum\id=0
     \node[op] at (32,61) {};
     \node at (32,67) {$g(x)$};
     \node[peak] at (56,88) {Peak 6 GiB};
     \node[axislabel] at (56,6) {Time $t$};
   \else
     \node[op] at (70.5,31) {$g(x)$};
     \node[peak] at (56,88) {Peak 3 GiB};
     \node[axislabel] at (56,6) {Time $2t$};
   \fi
   \draw[FlowAccent,densely dashed,line width=.8pt] (10,56)--(100,56);
   \node[font=\micro\bfseries,anchor=east,text=FlowAccent,fill=white] at (101,56) {Limit 4};
 \else
   \ifnum\id=2
     \node[axislabel,anchor=east,text=black,font=\micro\bfseries] at (7,56) {4};
     \node[axislabel,anchor=east] at (7,36) {2};
   \else
     \node[axislabel,anchor=east] at (7,56) {4};
     \node[axislabel,anchor=east,text=black,font=\micro\bfseries] at (7,36) {2};
   \fi
   % Give the same B samples the same fill in both graphs. The dashed
   % line in (d) marks the peak at B, before the extra B samples are added.
   \ifnum\id=2
     \node[peak,text=black] at (56,88) {4 GiB at $B$};
     \node[batch] at (51,36) {$B$ samples};
   \else
     \node[peak,text=black] at (56,88) {2 GiB at $B$};
     \node[batch] (fullbatch) at (51,36) {};
     \begin{scope}
       \clip[rounded corners=3pt] (fullbatch.south west) rectangle (fullbatch.north east);
       \fill[white] (14,36) rectangle (88,56);
       \foreach \x in {-6,-1,...,89}
         \draw[FlowAccent!44,line width=.55pt] (\x,36)--({\x+20},56);
     \end{scope}
     \draw[FlowLine,line width=.65pt,rounded corners=3pt] (fullbatch.south west) rectangle (fullbatch.north east);
     \draw[samepeak] (10,36)--(100,36);
     \node[text=black] at (51,26) {$B$ samples};
     \node[text=black,fill=white,inner sep=1.2pt] at (51,46) {$+B$};
   \fi
   \node[axislabel,text=black] at (56,6) {\ifnum\id=2 $B$\else $2B$\fi\ in time $T$};
 \fi
 \end{scope}
}
\end{scope}
% Separate the resource used by a schedule from the number of examples
% processed under a given memory and time budget.
\draw[hairline] (0,19)--(220,19) (240,19)--(460,19);
\node[font=\micro\bfseries,text=black,fill=white,inner xsep=5pt] at (110,19) {Compute capacity used};
\node[font=\micro\bfseries,text=black,fill=white,inner xsep=5pt] at (350,19) {Samples per GiB-second};
\foreach \x/\width/\pct in {8/58/100,122/29/50}{
 \begin{scope}[xshift=\x pt]
   \fill[rounded corners=1pt,FlowRule!60] (0,3) rectangle (58,9);
   \fill[rounded corners=1pt,FlowAccent] (0,3) rectangle (\width,9);
   \node[font=\micro\bfseries,anchor=west,inner sep=0pt,text=black] at (63,6) {\pct\%};
 \end{scope}
}
\node[text=black] at (294,6) {$B/(4T)$};
\draw[dependency] (327,6)--(374,6) node[midway,fill=white,text=black,inner xsep=3pt] {$2\times$};
\node[text=black] at (410,6) {$2B/(4T)$};
\end{tikzpicture}\unskip}
    \caption{\textbf{Which resource is underused?} In this illustration, running the branches in sequence halves peak memory (a$\to$b). Overlap halves the time (b$\to$a). At batch $B$, a rewrite halves the peak (dashed line), leaving room for $B$ more samples (hatched) in the same time (c$\to$d).}\label{fig:memory}
  \end{figure}
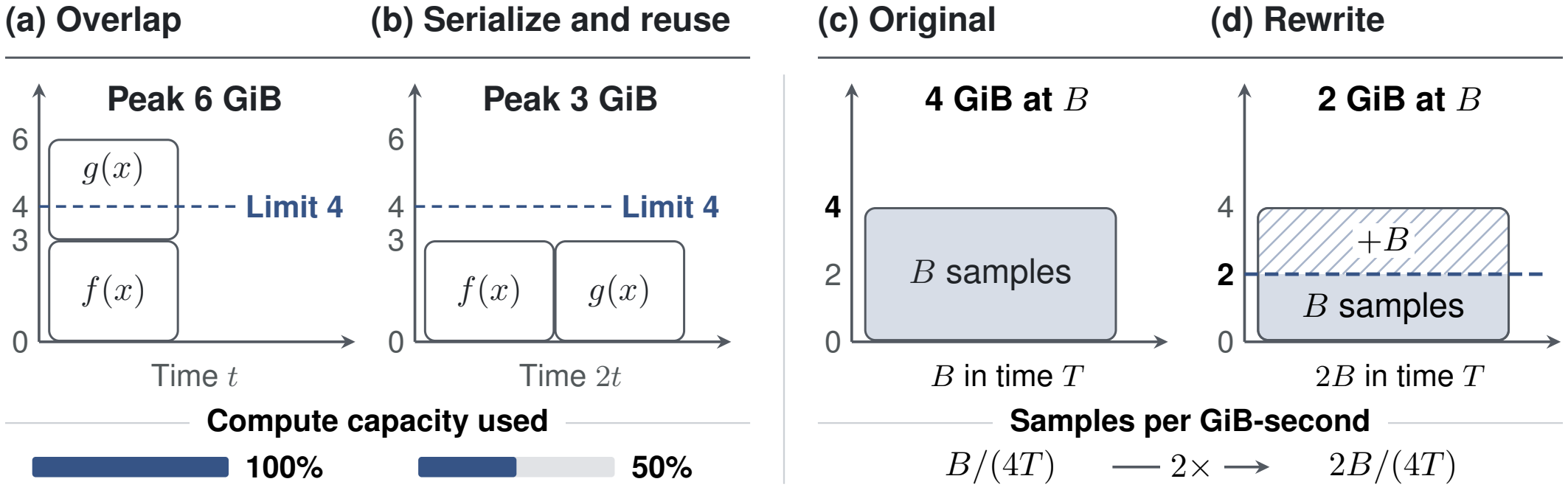

% huggingface/experiments/smolvla/p2-cross-20261221/final/b144.json (ref, suffix)
% sha256 c6a74a284e7457c7aafe90d1b912e1705b5f829bca374a2a60817726bbb9fa8a
% B=144, median seconds t=2.5243756475 / 1.46036078, peak allocated GiB
% M=41.8377275467 / 11.2667040825. Compare B/t and B/(tM) separately.
% huggingface/experiments/wan/p0-adjoint-20261221/results/{orig1,orig2,fast2}.json
With the same memory budget, doubling the batch doubles throughput if step time stays fixed. Under a 16\,GiB allocator limit, host prefetching let Wan process two videos instead of one. Step time rose from 9.60 to 12.11\,s, giving $1.58\times$ the throughput (Table~\ref{tab:wan-p0-budget}).

At fixed batch size $B$, we measure samples per second, $B/T$, and samples per GiB-second, $B/(MT)$, where $T$ is step time and $M$ is peak memory. On 144 synthetic samples, SmolVLA achieved $1.73\times$ the throughput and $6.42\times$ the throughput per GiB.

% web/strategies.js:520
% paper/latex/strategies/08-storage.tex  SHA-256 464959747ee4809ec27404851b829bf657d496506c83fe759ec2d60da737fc34
\sourceclaim{08}{Rewriting Graphs to Reduce Storage}
\phantomsection\label{sec:store-or-recompute}
% web/strategies.js:514-554
Where can we free memory? Recall the shared sum in RMSNorm. Sharing saves arithmetic, but each value must remain available until its last use. Computing a value separately in each branch can save storage and let the branches run independently (Figures~\ref{fig:storage} and~\ref{fig:shared-matrix}).

\principlesubsection{Graph Search with Large Language Models}\label{sec:reasoning}
% web/strategies.js:562
% paper/latex/strategies/09-search.tex  SHA-256 85701978cedcebf70114826cb18b6c67e48ac860a288bebee95b1c25b773301f
\sourceclaim{09}{Agents Propose and Test Graphs in Parallel}
% web/strategies.js:449-462, 562-578. This illustrates proposed reasoning.
What if the graph shows only a single chain? We ask the LLM to trace dependencies in the fully expanded update. In $H^{\mathsf T}(P-Y)$, the features $H$ and one-hot labels $Y$ are ready. Which terms must wait for the probabilities $P$ computed from $H$ and weights $W$?

As in the cubic, distributing a factor breaks the chain. It also appears to add a matrix product $H^{\mathsf T}Y$. Before discarding this graph, the LLM can inspect the indices, just as in RMSNorm.

  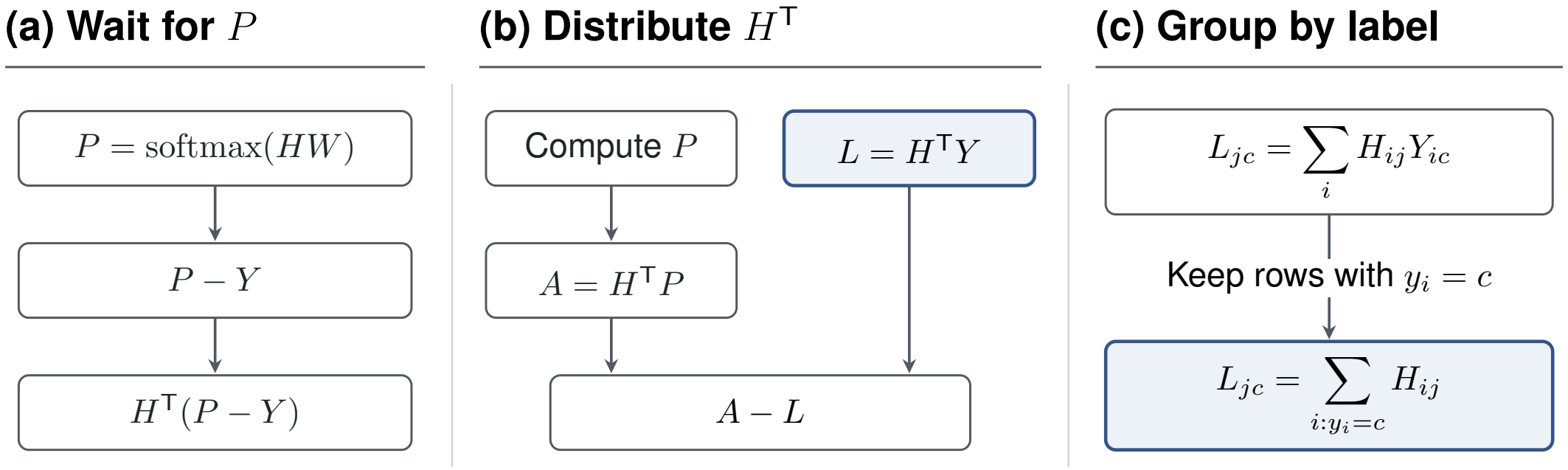
\begin{figure}[!ht]
    \centering
    \resizebox{1\linewidth}{!}{% web/strategies.js:449-462 and paper/latex/strategies/03-parallelism.tex.
% (c) expands the highlighted term in (b). H is common to both branches.
\begin{tikzpicture}[comparison,
    heading/.style={panel,font=\sffamily\bfseries\large,text=black},
    term/.style={cell,minimum width=102pt,minimum height=22pt},
    branch/.style={cell,minimum width=74pt,minimum height=22pt}]
\xy{139}
\node[heading] at (0,128) {(a) Wait for $P$};
\node[heading] at (140,128) {(b) Distribute $H^{\mathsf T}$};
\node[heading] at (322,128) {(c) Group by label};
\draw[separator] (0,120)--(124,120) (140,120)--(306,120) (322,120)--(460,120);
\draw[hairline] (132,115)--(132,2) (314,115)--(314,2);
\foreach \y/\id/\expr in {96/prob/{P=\operatorname{softmax}(HW)},57/diff/{P-Y},18/result/{H^{\mathsf T}(P-Y)}}{
  \node[term,minimum width=116pt] (\id) at (62,\y) {$\expr$};
}
\draw[dependency] (prob)--(diff);
\draw[dependency] (diff)--(result);
\node[branch] (p) at (179,96) {Compute $P$};
\node[branch,focus,text=black] (b) at (267,96) {$L=H^{\mathsf T}Y$};
\node[branch] (a) at (179,57) {$A=H^{\mathsf T}P$};
\node[term,minimum width=124pt,text=black] (out) at (223,18) {$A-L$};
\draw[dependency] (p)--(a);
\draw[dependency,rounded corners=3pt] (a.south)--([xshift=-44pt]out.north);
\draw[dependency,rounded corners=3pt] (b.south)--([xshift=44pt]out.north);
\node[term,minimum height=31pt,minimum width=132pt,text=black] (dense) at (391,92)
      {$\displaystyle L_{jc}=\sum_i H_{ij}Y_{ic}$};
\node[term,focus,minimum height=32pt,minimum width=132pt,text=black] (sparse) at (391,23)
      {$\displaystyle L_{jc}=\sum_{i:y_i=c}H_{ij}$};
\draw[dependency] (dense)--(sparse) node[midway,fill=white,text=black] {Keep rows with $y_i=c$};
\end{tikzpicture}\unskip}
    \caption{\textbf{What can start before softmax finishes?} Each row of $Y$ has a single $1$. The extra product reduces to summing rows of $H$ by label. Only labels present in the batch need a sum.}\label{fig:search}
  \end{figure}

The LLM can propose starting the label sum early to overlap it with softmax, or later to shorten its lifetime. Once we establish equivalence of the full update, agents can test both schedules in parallel and share results. We compare every state tensor with independent runs over multiple inputs and consecutive steps, assess error against a higher-precision reference and measure peak memory and whole-step time in isolation.

% web/strategies.js:580
% paper/latex/strategies/10-recombination.tex  SHA-256 5b4cec980ea240054c9c18a8e6130ee2c11996a81c377f4b268337e0a576bebe
\sourceclaim{10}{Agents Revisit and Combine Earlier Rewrites}
For a fixed batch, we choose the fastest update that fits in memory and meets the accuracy target. A slower graph can still supply a useful subgraph. For example, one candidate may reduce storage and another may reorder independent tiles. Their combination requires its own timing and state checks (Section~\ref{sec:dit-uvl}).
\endgroup

\clearpage
% Generated from the archived groups by summarize_experiments.py.
\newcommand{\layoutRows}{%
  FP32 & 150.012 & 120.001 & 115.677 & \best{1.297} & 10.10 & 8.71 & 13.79\\\planline
  BF16 & 83.665 & 56.094 & 52.137 & \best{1.605} & 10.12 & 9.53 & 5.75\\\planline
}
\newcommand{\storageRows}{%
  FP32 & 124.075 & 117.791 & 112.775 & 1.102\\\planline
  BF16 & 63.686 & 56.079 & 52.079 & 1.223\\\planline
}
\newcommand{\gridRows}{%
  S/2 & FP32 & \best{1.203} & 1.187 & 1.136 & 1.105 & -- & --\\\planline
  S/2 & BF16 & \best{1.345} & 1.326 & 1.236 & 1.085 & -- & --\\\planline
  B/2 & FP32 & \best{1.144} & 1.148 & 1.110 & 1.043 & 1.074 & 1.034\\\planline
  B/2 & BF16 & \best{1.362} & 1.269 & 1.178 & 1.023 & 1.168 & 1.040\\\planline
  L/2 & FP32 & \best{1.224} & 1.181 & 1.119 & 1.024 & -- & --\\\planline
  L/2 & BF16 & \best{1.399} & 1.318 & 1.200 & 1.054 & -- & --\\\planline
  XL/2 & FP32 & \best{1.193} & 1.142 & 1.097 & 1.005 & 1.071 & 1.004\\\planline
  XL/2 & BF16 & \best{1.402} & 1.304 & 1.200 & 1.042 & 1.195 & 1.054\\\planline
}
\newcommand{\switchRows}{%
  Neither & U & 0.9750 & 5/40 & 16.68 & 40/40\\\planline
  Neither & V & 1.0018 & 28/40 & 0.00 & 8/40\\\planline
  U & U + V & 1.0132 & 40/40 & 0.00 & 0/40\\\planline
  V & U + V & 0.9938 & 11/40 & 15.90 & 40/40\\\planline
}
\newcommand{\momentRows}{%
  Original & 32.876 & 1.000 & 1.482 & 1.77406 & 0.00 & 0.00\\\planline
  Neither & 31.229 & 1.052 & 1.970 & 1.77174 & 47.07 & 38.84\\\planline
  V & 31.149 & 1.055 & 1.970 & 1.77182 & 47.10 & 38.83\\\planline
  U & 32.002 & 1.027 & 1.483 & 1.77164 & 47.02 & 38.81\\\planline
  U + V & 31.588 & 1.041 & 1.483 & 1.77182 & 46.96 & 38.74\\\planline
}
\newcommand{\reviewRows}{%
  S/2 & FP32 & 256 & 4 & 1.138 & -0.047 & 2.9512\\\planline
  B/2 & FP32 & 512 & 1 & 1.074 & -0.048 & \best{0.0300}\\\planline
  B/2 & BF16 & 512 & 2 & 1.041 & -0.048 & \best{0.1263}\\\planline
  B/2 & FP32 & 512 & 2 & 1.034 & -0.048 & 0.0009\\\planline
  B/2 & FP32 & 256 & 4 & 1.111 & -0.049 & \best{0.0163}\\\planline
  XL/2 & BF16 & 512 & 1 & 1.199 & -0.049 & 0.0236\\\planline
  XL/2 & FP32 & 512 & 1 & 1.072 & -0.058 & 0.0028\\\planline
}
\newcommand{\videoRows}{%
  base & 1324.16 & 39.499 & 1.966\\\planline
  checkpoint & 1691.93 & 22.979 & 2.053\\\planline
  raw & 1310.33 & 42.980 & 2.170\\\planline
  rank1 & 1310.49 & 42.980 & 2.241\\\planline
  short & 1311.95 & 42.971 & 2.025\\\planline
  gram1 & 1310.50 & 42.980 & 2.127\\\planline
}
\newcommand{\pairRows}{%
  base & raw & 1323.20 & 1309.47 & 1.01051 & 6/6\\\planline
  raw & short & 1307.56 & 1306.95 & 1.00028 & 4/6\\\planline
}

\newcommand{\studytable}[5]{%
  \begin{table}[!ht]
  \centering
  \caption{#1}\label{tab:#2}
  \sffamily\small\color{Navy}
  \setlength{\tabcolsep}{3pt}\renewcommand{\arraystretch}{1.35}
  \begin{tabular*}{\linewidth}{@{\extracolsep{\fill}}#3@{}}
    \noalign{\color{Teal}\hrule height .8pt}
    #4\\\noalign{\color{Wire}\hrule height .45pt}
    #5%
  \end{tabular*}
  \end{table}}

\begingroup
% Keep model letters and the destinations of individual rewrite names independent.
\DeclareRobustCommand{\modelref}[2]{\hyperref[app:#1]{Appendix~\ref*{app:#1}}}
\DeclareRobustCommand{\variant}[2]{\hyperref[code:#1:#2]{\textit{#2}}}
\newcommand{\studyheading}[1]{\subsection{#1}}
\setlength{\intextsep}{8pt plus .15fill minus 1pt}
\setlength{\parskip}{4pt}
\section{Experiments}\label{sec:experiments}
\studyheading{Experimental Setup}\label{sec:setup}
% Sources are relative to gradient-agent/. No external files are needed to build.
% web/{model-graphs,strategies}.js (complete update, claim 01).
% paper/latex/experiments/{px-modes,px-scaling}.tex and the six model appendices.
% huggingface/experiments/enigma/{GUIDE,README}.md.
\begingroup
\setlength{\parskip}{3.5pt plus .2fill minus .5pt}
\newcommand{\resultpanel}[2]{\textbf{#1\enspace #2.}}
We use GPT-6.3 Astra to reason about candidate graph rewrites. For each workload, we time one complete update per program on the same 48\,GB RTX A6000. Each program returns the updated weights and persistent state, including optimizer moments, buffers and the learning-rate schedule.

\subsubsection*{Models, inputs and trainable parameters}
% qwen-p1.tex: px:qtri, px:lora. enigma/GUIDE.md: Qwen3 input pairs.
\resultpanel{A}{Qwen3-8B}
For next-token prediction, full tuning updates every weight. Low-rank adaptation (LoRA) freezes the backbone and trains rank-eight factors in seven projections per layer.
We accumulate 16 sequences per update, one per microbatch. Each letter identifies a pair of batches.

% dino-p3.tex: px:dmain, px:dobjective, px:dprecision. px-scaling.tex: B.
\resultpanel{B}{DINOv2-B/14}
We train a linear segmentation head on two ADE20K images per batch.
The encoder is frozen.
The 116,886 trainable parameters are the classifier and batch normalization (BN) affine terms.
We evaluate \variant{dinov2}{Strict} and \variant{dinov2}{Mixed}. Strict uses a deterministic reference for bitwise checks.

% sam-p4.tex: px:emain. px-scaling.tex: C.
\resultpanel{C}{SAM 3}
We fine-tune the full model on individual DAVIS images for mask segmentation or bounding-box detection.
The mask task uses two prompts. The box task uses the official detection loss.
There is no cross-frame memory or video training in this experiment.

% wan-p0.tex: app:p0-updates and px:wanmath.
\resultpanel{D}{Wan2.1-1.3B}
For text-to-video generation, we train the full model on pre-encoded videos and text conditions.
Each batch produces one FP32 flow-matching loss, one global norm clip at 1, one AdamW update and one scheduler advance.

% smolvla-p2.tex: px:cbatch and px:cback. px-scaling.tex: E.
\resultpanel{E}{SmolVLA}
The robot policy predicts actions from images, text and robot state.
The visual and language backbones are frozen.
We train the action expert and projections. Each example supplies three fresh synthetic camera views resized from $256^2$ to $512^2$.

% dit-p5.tex: px:ditmain. enigma/README.md: initialization.
\resultpanel{F}{DiT}
We train diffusion transformers for class-conditional image generation.
The model predicts both noise and a variance parameter.
The suffix /2 denotes $2\times2$ latent patches. Only DiT starts from seeded random weights. The other five families load pretrained weights.
Both modes keep weights, AdamW moments and the loss in FP32. BF16 refers to autocast.

% px-modes.tex: operating points and compilation. px-scaling.tex: sampling.
% three-modes-20261222, figure-sweep-20261222 and ecr-grid-20261222 READMEs.
\subsubsection*{Eager and compiled training steps}
The eager baseline ($E$) runs without explicit compilation. We compile selected regions of the original graph for $C$ and of the rewritten graph for $R$.
Inputs match within each comparison. Compilation coverage varies by workload. Variant names refer to the corresponding model appendix.

Step time includes optimizer updates and synchronization. We exclude compilation and input setup. Peak GPU allocation excludes unused reserved memory and host buffers. In Figure~\ref{fig:highlights}, we time Qwen3's second update. DINOv2 and SmolVLA use medians of four and eight updates. SAM~3 averages steps 4--7 over three orders for masks and one for boxes. Wan averages four steps.

% dit-uvl-20261222/{protocol.md,study.py,timing.py} and report-02/main.csv.
For DiT we compare $C$, \variant{dit}{Retain} and \variant{dit}{Release} from the same initial weights. Each group uses four warmup and three timed steps without replay. We report the median of eight group means, or twelve for the highlighted XL/2 case. The peak includes the reset copy and all seven inputs.

% Formula: huggingface/experiments/rmse-grid-20261222/README.md.
% Reference and interpretation: enigma/GUIDE.md and px-scaling.tex.
\subsubsection*{Numerical reference}
For each mode $m$, we compare $N$ final trainable weights with the same reference $W_\star$. The root mean squared error (RMSE) pools $T$ independent trajectories with matched starts and inputs.
\[
  \operatorname{RMSE}_m =
  \sqrt{\frac{1}{TN}\sum_{t=1}^{T}\sum_{i=1}^{N}
         (W^{(t)}_{m,i}-W^{(t)}_{\star,i})^2},\quad m\in\{E,C,R\}.
\]
We use $T=2$ for DINOv2 and $T=1$ elsewhere.
DiT errors use step seven. Other families use step two.
We compute RMSE in FP64.
In Figure~\ref{fig:highlights}, \texttt{64} denotes an FP64 reference.
\texttt{32/64} uses FP32 model and gradient arithmetic with TF32 disabled and FP64 AdamW master weights and moments.
These measurements do not establish downstream accuracy or convergence.
\par\endgroup

% The overview and its follow-up use the same template text block.
\clearpage
\studyheading{Main Results}\label{sec:model-results}
% Proposal p. 18. Panels use the model names.
\begingroup
\setlength{\parskip}{0pt}
\setlength{\intextsep}{8pt plus 1pt minus 1pt}
\definecolor{StudyInk}{HTML}{142F4A}
\definecolor{StudyGray}{HTML}{556C81}
\definecolor{StudyGrid}{HTML}{CDD9E2}
\definecolor{StudyBlue}{HTML}{325E9F}
\definecolor{CaseWash}{HTML}{F0F5F8}
\definecolor{ModeE}{HTML}{9CBEDF}
\definecolor{ModeC}{HTML}{527FB3}
\definecolor{ModeR}{HTML}{006C63}
\definecolor{ModeEdge}{HTML}{395E87}
\definecolor{OOMRed}{HTML}{D01820}
\newcommand{\modelcell}[1]{\textcolor{StudyBlue}{\bfseries #1}}
\newcommand{\pxsep}{\noalign{\color{Rule}\hrule height .45pt}}
\newcommand{\point}[1]{\begingroup\setlength{\fboxsep}{.65pt}%
  \colorbox{CaseWash}{\color{Rust}\bfseries\boldmath #1}\endgroup}
\newcommand{\qpair}[3]{\textbf{#1}\hspace{.24em}#2$\scriptstyle\rightarrow$#3}
\newcommand{\qline}[3]{\makebox[46pt][l]{#1}\makebox[53pt][l]{#2}#3}
\newcommand{\celllines}[1]{\begin{tabular}[t]{@{}l@{}}#1\end{tabular}}
\newcommand{\crops}{$512^2$, $1024^2$, $1536^2$, \point{2048$^2$}, $2560^2$}
\newcommand{\bothmodes}{Full, BF16 / FP32}

% Rows combine settings only where the trainable count and batch grid coincide.
\begin{table}[!ht]
\centering
\caption{Workloads and trainable parameter counts on one RTX A6000. Qwen3 shows tokens across 16 sequences (first $\to$ timed update). Table~\ref{tab:featured} reports the nine highlighted cases.}\label{tab:models}
\sffamily\scriptsize\color{StudyInk}
\setlength{\tabcolsep}{1.75pt}\renewcommand{\arraystretch}{1.04}
\begin{tabular*}{\linewidth}{@{\extracolsep{\fill}}llllr@{}}
\toprule
\planhead{Model} & \planhead{Update} & \planhead{Input} & \planhead{Batch size} & \planhead{Parameters}\\
\midrule
\modelcell{Qwen3-8B} & Full tuning &
  \celllines{\qline{\qpair{A}{1,038}{791}}{\qpair{T}{795}{795}}{\point{\qpair{B}{795}{1,142}}}\\
             \qpair{M}{13,058}{18,677}\quad\point{\qpair{L}{22,140}{29,037}}} & 16 & 8,190,735,360\\\pxsep
\modelcell{Qwen3-8B} & LoRA &
  \celllines{\qline{\point{\qpair{R}{699}{699}}}{\qpair{A}{1,038}{791}}{\qpair{T}{795}{795}}\\
             \qline{\qpair{B}{795}{1,142}}{\qpair{D}{2,477}{2,477}}{\qpair{M}{13,058}{18,677}}} & 16 & 21,823,488\\\pxsep
\modelcell{DINOv2-B/14} & Head, strict / mixed & \crops & 2 & 116,886\\\pxsep
\modelcell{SAM 3} & Full, masks & \point{1008$^2$}, two prompts & 1 & 840,509,750\\
\modelcell{SAM 3} & Full, boxes & $1008^2$ & 1 & 838,210,869\\\pxsep
\modelcell{Wan2.1-1.3B} & Full tuning & $17$ or $33$ frames, $480\times832$ & 1 & 1,418,996,800\\
\modelcell{Wan2.1-1.3B} & Full tuning & \point{49} frames, $480\times832$ & 1, \point{2}, 4, 7, 8, 10, 12, 17 & 1,418,996,800\\\pxsep
\modelcell{SmolVLA} & Expert, projections & $3\times256^2\rightarrow512^2$ &
  \celllines{1, 2, 4, 8, 16, 32, 48,\\64, 80, 96, 128, \point{144}} & 99,880,992\\\pxsep
\modelcell{DiT-XL/2} & Full, \point{BF16} / FP32 & \point{256$^2$} & 1, \point{2}, 4, 8 & 674,834,720\\
\modelcell{DiT-XL/2} & \bothmodes & $512^2$ & 1, 2 & 674,834,720\\
\modelcell{DiT-L/2} & \bothmodes & $256^2$ & 1, 2, 4, 8 & 457,840,672\\
\modelcell{DiT-B/2} & \bothmodes & $256^2$ & 1, 2, 4, 8 & 130,315,808\\
\modelcell{DiT-B/2} & \bothmodes & $512^2$ & 1, 2 & 130,315,808\\
\modelcell{DiT-S/2} & \bothmodes & $256^2$ & 1, 2, 4, 8 & 32,865,056\\
\bottomrule
\end{tabular*}
\end{table}

% Local data for the overview. Baseline tables (SHA-256).
% DiT C and R timing and allocation use the paired compiled runs.
% DiT R weight errors use the released programs with the same FP64 reference inputs.
% dit-uvl-20261222/report-02/main.csv  5eb2d50f57d0e8c1e51dead9a384b4dbce479d0a589e86011e011c9d43c46d4d
% px-grid.csv  415423ab7f097102ae1dab89cfc75c6d86b65c95ae349d1b5209f6281e36a45f
% px-accuracy.csv  f732bb3beb0aeeaa3c8e9eb4b9404cbf0bf13f99148eadb178497fffe661ebed
% Each workload gives an x label, radar index (0 if unselected), then E, C, R.
% Each arm contains step time (ms), peak allocation (GiB), final weight RMSE.
% The error for an OOM arm was measured separately using staged tensors.

\newcommand{\studyA}{%
  \workload{A}{0}{{4708.051205001539}{42.29740524291992}{7.627429121544182e-06}}{{4876.868220977485}{42.29740524291992}{7.627146457247589e-06}}{{4484.523085004184}{42.297386169433594}{7.627146457247589e-06}}% qwen3-full-A
  \workload{T}{0}{{4715.3001010010485}{42.29742908477783}{7.636273690064794e-05}}{{4763.019102014368}{42.29742908477783}{7.636273690064794e-05}}{{1226.5434449946042}{44.94034814834595}{7.636273690064794e-05}}% qwen3-full-T
  \workload{B}{1}{{4778.801149019273}{42.298322677612305}{7.623880012122805e-05}}{{4806.009451014688}{42.298322677612305}{7.623880012122805e-05}}{{1460.6485970143694}{44.53119134902954}{7.623880012122805e-05}}% qwen3-full-B
  \workload{M}{0}{{20977.126576006413}{46.47030830383301}{7.659594442622923e-05}}{{20911.64488098002}{46.47030830383301}{7.659594442622923e-05}}{{11220.982126978924}{45.48747682571411}{7.659594442622923e-05}}% qwen3-full-M
  \workload{L}{2}{{31477.62505299761}{45.21305561065674}{7.720444440456568e-05}}{{31898.99299098761}{45.21305561065674}{7.720444440456568e-05}}{{16207.31232201797}{45.73760414123535}{7.720444440456568e-05}}% qwen3-full-L
  \workload{R}{3}{{7242.676384979859}{15.775650024414062}{2.1752093914203855e-05}}{{7270.755692006787}{15.749282836914062}{1.8921692216739143e-05}}{{1360.2151710074395}{15.797508716583252}{1.8921692216739143e-05}}% qwen3-lora-R
  \workload{A}{0}{{7356.76814999897}{15.807807445526123}{4.0662057343196154e-07}}{{7075.533312978223}{15.784899711608887}{3.797349304974293e-07}}{{5062.595174007583}{16.5209698677063}{3.797349304974293e-07}}% qwen3-lora-A
  \workload{T}{0}{{6917.2098340059165}{15.803444862365723}{2.823803656523981e-05}}{{7179.323974996805}{15.779762744903564}{2.25513145762041e-05}}{{1382.6914480014239}{15.725505352020264}{2.25513145762041e-05}}% qwen3-lora-T
  \workload{B}{0}{{7046.99759898358}{15.881775856018066}{2.5636054698518115e-05}}{{7214.481472998159}{15.881775856018066}{2.5636054698518115e-05}}{{4973.630319989752}{17.073647499084473}{2.5636054698518115e-05}}% qwen3-lora-B
  \workload{D}{0}{{8511.84928699513}{18.82202959060669}{2.103042639655896e-05}}{{8761.640612006886}{18.82202959060669}{1.9581768648157413e-05}}{{2596.6157170187216}{18.449453353881836}{1.9581768648157413e-05}}% qwen3-lora-D
  \workload{M}{0}{{23257.944250974106}{18.92143440246582}{2.5366377604838508e-05}}{{22947.062585008098}{18.92143440246582}{2.5366377604838508e-05}}{{17684.3742490164}{18.96318244934082}{2.5366377604838508e-05}}% qwen3-lora-M
}

\newcommand{\studyB}{%
  \workload{512}{0}{{102.394093}{1.2604279518127441}{1.0157246070935493e-07}}{{100.352609}{1.2604279518127441}{7.374442177134627e-08}}{{46.654143}{0.4722428321838379}{1.6706642629083308e-07}}% dinov2-strict-512
  \workload{1024}{0}{{586.1186495}{3.9734487533569336}{2.0050036669846867e-07}}{{576.9344345}{3.9734487533569336}{2.3284096613702197e-07}}{{376.03223049999997}{0.7085461616516113}{4.4469902485807366e-07}}% dinov2-strict-1024
  \workload{1536}{0}{{2064.5188605}{8.493475914001465}{3.0192905053887214e-07}}{{2062.0630585}{8.493489265441895}{3.2461130785869095e-07}}{{935.854484}{1.5547585487365723}{4.3407929239090666e-07}}% dinov2-strict-1536
  \workload{2048}{4}{{5699.964422}{14.82300090789795}{1.3857694431335483e-07}}{{5606.9740870000005}{14.823018550872803}{1.5373564269786062e-07}}{{2508.1672959999996}{2.492426872253418}{2.279670406494493e-07}}% dinov2-strict-2048
  \workload{2560}{0}{{13113.428898499998}{22.9570255279541}{1.2597319615728452e-07}}{{13132.347973}{22.9570255279541}{1.208967826277559e-07}}{{5786.470542}{3.668792247772217}{2.147538153277094e-07}}% dinov2-strict-2560
  \workload{512}{0}{{102.394093}{1.2604279518127441}{1.0157246070935493e-07}}{{100.352609}{1.2604279518127441}{7.374442177134627e-08}}{{35.962194}{0.4722428321838379}{1.7514082385525217e-07}}% dinov2-mixed-512
  \workload{1024}{0}{{586.1186495}{3.9734487533569336}{2.0050036669846867e-07}}{{576.9344345}{3.9734487533569336}{2.3284096613702197e-07}}{{189.69604349999997}{0.7085461616516113}{3.145456612258358e-07}}% dinov2-mixed-1024
  \workload{1536}{0}{{2064.5188605}{8.493475914001465}{3.0192905053887214e-07}}{{2062.0630585}{8.493489265441895}{3.2461130785869095e-07}}{{528.0447335}{1.3450169563293457}{3.6525846309532367e-07}}% dinov2-mixed-1536
  \workload{2048}{5}{{5699.964422}{14.82300090789795}{1.3857694431335483e-07}}{{5606.9740870000005}{14.823018550872803}{1.5373564269786062e-07}}{{1310.4180795}{2.120722770690918}{1.1533964148544587e-07}}% dinov2-mixed-2048
  \workload{2560}{0}{{13113.428898499998}{22.9570255279541}{1.2597319615728452e-07}}{{13132.347973}{22.9570255279541}{1.208967826277559e-07}}{{2783.1215025}{3.0923304557800293}{1.5545184259355663e-07}}% dinov2-mixed-2560
}

\newcommand{\studyC}{%
  \workload{Masks}{6}{{1073.4935365010945}{16.29590082168579}{1.695381167108506e-07}}{{1008.3077113304171}{15.717424869537354}{1.898791359289102e-07}}{{531.8880448345832}{15.53822374343872}{1.898791359289102e-07}}% sam3-masks
  \workload{Boxes}{0}{{896.247907250654}{15.672411918640137}{1.7347652365468265e-07}}{{875.8987239925773}{15.0939359664917}{1.9127837996465234e-07}}{{549.3093695040443}{14.716738224029541}{1.9127837996465234e-07}}% sam3-boxes
}

\newcommand{\studyD}{%
  \workload{1}{0}{{2211.3902404962573}{11.678718566894531}{3.751896106177009e-08}}{{1610.272559497389}{11.359570980072021}{3.75189536238147e-08}}{{1502.1792059924337}{11.225558757781982}{3.751895136869925e-08}}% wan-17f-b1
  \workload{1}{0}{{4565.075311009423}{12.592210292816162}{3.7934390293326556e-08}}{{3584.8446517484263}{12.020124912261963}{3.793440158745146e-08}}{{3236.7284380088677}{11.778902530670166}{3.793440288518148e-08}}% wan-33f-b1
  \workload{1}{0}{{11229.887374996906}{13.505702018737793}{3.680406854397768e-08}}{{9668.945712997811}{12.680678844451904}{3.680400374373877e-08}}{{6497.791953996057}{13.683444499969482}{3.680400374373877e-08}}% wan-49f-b1
  \workload{2}{7}{{24106.74926725187}{17.32544469833374}{4.2375801776130355e-08}}{{19987.09755975142}{15.675792217254639}{4.2375679074579155e-08}}{{12344.21719799866}{6.372247695922852}{4.2375679074579155e-08}}% wan-49f-b2
  \workload{4}{0}{{48304.69485899084}{26.621124267578125}{4.105799864115217e-08}}{{40379.47944601183}{23.321032524108887}{4.105796446034124e-08}}{{24015.72791702347}{12.563333988189697}{4.105796446034124e-08}}% wan-49f-b4
  \workload{7}{0}{{79416.72047699103}{40.56464672088623}{4.41044299570705e-08}}{{65084.91338501335}{34.789485931396484}{4.4104370561047434e-08}}{{45895.387383992784}{34.789485931396484}{4.4104370561047434e-08}}% wan-49f-b7
  \workload{8}{0}{{97214.56962899538}{45.21248435974121}{4.294782908681829e-08}}{{80870.91605097521}{38.612300872802734}{4.2949086933759576e-08}}{{47072.04471397563}{42.533589363098145}{4.2949086933759576e-08}}% wan-49f-b8
  \workload{10}{0}{{OOM}{OOM}{4.357198176179571e-08}}{{93782.02549900743}{46.257935523986816}{4.357191492514349e-08}}{{65231.98865199811}{35.81405735015869}{4.357191492514349e-08}}% wan-49f-b10
  \workload{12}{0}{{OOM}{OOM}{4.4253745349559534e-08}}{{OOM}{OOM}{4.4253686868843225e-08}}{{79156.7366149975}{41.37091541290283}{4.4253686868843225e-08}}% wan-49f-b12
  \workload{17}{0}{{OOM}{OOM}{5.909248772086379e-05}}{{OOM}{OOM}{5.906972953705677e-05}}{{114354.1445400042}{42.07430839538574}{5.906972953705677e-05}}% wan-49f-b17
}

\newcommand{\studyE}{%
  \workload{1}{0}{{119.1234785}{1.680840015411377}{2.2666265446686554e-07}}{{115.349061}{1.932793140411377}{2.266625681452595e-07}}{{42.130055}{1.9395122528076172}{2.266625681452595e-07}}% smolvla-b1
  \workload{2}{0}{{125.9978295}{1.859757423400879}{2.230840439357158e-07}}{{126.3507625}{2.111710548400879}{2.230879359082253e-07}}{{61.438038500000005}{1.9506254196166992}{2.230879359082253e-07}}% smolvla-b2
  \workload{4}{0}{{147.429308}{2.427258014678955}{2.3288373581103217e-07}}{{141.28565350000002}{2.679211139678955}{2.3288383871724098e-07}}{{95.8522775}{1.9728517532348633}{2.3288383871724098e-07}}% smolvla-b4
  \workload{8}{0}{{188.39831}{3.562312126159668}{2.3508930148003051e-07}}{{181.551017}{3.814265251159668}{2.3508989947301512e-07}}{{167.526056}{2.030026912689209}{2.3508989947301512e-07}}% smolvla-b8
  \workload{16}{0}{{334.222019}{5.797245025634766}{2.613747969930978e-07}}{{316.70996649999995}{5.797245025634766}{2.613751417810096e-07}}{{234.70409899999999}{2.930424213409424}{2.613751417810096e-07}}% smolvla-b16
  \workload{32}{0}{{634.8822675}{10.302299976348877}{2.66088387984581e-07}}{{591.8783639999999}{10.302299976348877}{2.6608844647283803e-07}}{{406.93105349999996}{4.52612829208374}{2.6608844647283803e-07}}% smolvla-b32
  \workload{48}{0}{{919.6110194999999}{14.807358741760254}{2.680306732997426e-07}}{{862.612909}{14.807358741760254}{2.6803078231763786e-07}}{{583.477208}{6.121836185455322}{2.6803078231763786e-07}}% smolvla-b48
  \workload{64}{0}{{1211.07788}{19.31240940093994}{2.712118904130034e-07}}{{1120.433852}{19.31240940093994}{2.712118883480771e-07}}{{622.510722}{5.748915195465088}{2.712118883480771e-07}}% smolvla-b64
  \workload{80}{0}{{1515.073997}{23.817482948303223}{2.723402046570451e-07}}{{1413.2726595}{23.817482948303223}{2.7234023472757077e-07}}{{947.1517905}{9.313257217407227}{2.7234023472757077e-07}}% smolvla-b80
  \workload{96}{0}{{1807.564386}{28.322538375854492}{2.760466013273225e-07}}{{1670.3974684999998}{28.322538375854492}{2.7604667215294205e-07}}{{928.0062389999999}{7.9560322761535645}{2.7604667215294205e-07}}% smolvla-b96
  \workload{128}{0}{{2419.7533274999996}{37.33263969421387}{2.771440800041803e-07}}{{2228.336684}{37.33263969421387}{2.7714421034420166e-07}}{{1235.181548}{10.163121223449707}{2.7714421034420166e-07}}% smolvla-b128
  \workload{144}{8}{{2720.1605680000002}{41.837727546691895}{2.756797540194531e-07}}{{2501.535962}{41.837727546691895}{2.7567991146944714e-07}}{{1398.0260589999998}{11.266704082489014}{2.7567991146944714e-07}}% smolvla-b144
}

\newcommand{\studyF}{%
  \workload{1}{0}{{83.17645316613682}{12.616933822631836}{3.232277195593809e-06}}{{79.16201183333334}{12.625284194946289}{3.2279110413329993e-06}}{{56.8508785}{11.698817729949951}{3.2274973518580434e-06}}% dit-XL-bf16-256-b1
  \workload{2}{9}{{94.91853516374249}{12.611923217773438}{4.8196218705400745e-06}}{{84.76434950000001}{12.622977256774902}{4.817653420726368e-06}}{{54.401011999999994}{12.036665439605713}{4.819781746103186e-06}}% dit-XL-bf16-256-b2
  \workload{4}{0}{{118.01557649838894}{12.933713436126709}{3.89564071560239e-06}}{{106.93097449999999}{12.691619396209717}{3.893369098750025e-06}}{{88.9615845}{12.629781246185303}{3.894958429941196e-06}}% dit-XL-bf16-256-b4
  \workload{8}{0}{{166.16081882966682}{14.43639612197876}{2.855073314483605e-06}}{{144.092441}{13.894104957580566}{2.8568345703862108e-06}}{{137.8978885}{13.865008354187012}{2.858009837699219e-06}}% dit-XL-bf16-256-b8
  \workload{1}{0}{{109.9254561656077}{12.600831031799316}{1.0520588196359352e-09}}{{108.42821599999999}{12.595219612121582}{1.0557560700597023e-09}}{{91.35369183333333}{10.68041706085205}{1.0544299539203055e-09}}% dit-XL-fp32-256-b1
  \workload{2}{0}{{155.12288333654095}{12.599918842315674}{1.0337095515977424e-09}}{{152.11691916666666}{12.598091125488281}{1.0336710606171377e-09}}{{132.81442149999998}{11.226250171661377}{1.0338227360592097e-09}}% dit-XL-fp32-256-b2
  \workload{4}{0}{{243.84804633640064}{12.661090850830078}{1.0151932408624202e-09}}{{239.47514533333333}{12.724133491516113}{1.0142872780339378e-09}}{{218.28948483333335}{12.359945297241211}{1.0146556846102846e-09}}% dit-XL-fp32-256-b4
  \workload{8}{0}{{411.93249966696993}{15.139586925506592}{1.0487227146926785e-09}}{{401.86889733333334}{14.607316970825195}{1.0488525310115822e-09}}{{400.063913}{14.657693862915039}{1.04929685567929e-09}}% dit-XL-fp32-256-b8
  \workload{1}{0}{{124.74405100025857}{12.931088924407959}{2.6680784604131388e-06}}{{112.33503816666666}{12.696795463562012}{2.667767016162219e-06}}{{93.93239233333333}{12.633384227752686}{2.6656268363683114e-06}}% dit-XL-bf16-512-b1
  \workload{2}{0}{{179.07294433583348}{14.43640422821045}{2.713994538169495e-06}}{{154.29954983333334}{13.89543628692627}{2.7123402356758847e-06}}{{146.39005916666667}{13.86768388748169}{2.7138404398503914e-06}}% dit-XL-bf16-512-b2
  \workload{1}{0}{{302.16230600005173}{12.663715362548828}{1.037596890019606e-09}}{{297.77018599999997}{12.725732326507568}{1.0287592630061715e-09}}{{278.18393449999996}{12.36015796661377}{1.029402538920067e-09}}% dit-XL-fp32-512-b1
  \workload{2}{0}{{525.4037978350727}{15.13625955581665}{1.0052463318731211e-09}}{{514.4743463333334}{14.605720520019531}{1.0162172129059453e-09}}{{513.7395141666667}{14.656615734100342}{1.016737617687354e-09}}% dit-XL-fp32-512-b2
  \workload{1}{0}{{60.33881566933512}{8.556767463684082}{3.555800723314793e-06}}{{54.625926}{8.561935424804688}{3.5510708621665764e-06}}{{38.80223216666667}{7.951215744018555}{3.5634113324469616e-06}}% dit-L-bf16-256-b1
  \workload{2}{0}{{67.05337383512719}{8.559354305267334}{2.22072938028821e-06}}{{60.086215333333335}{8.570428371429443}{2.2175792549019674e-06}}{{45.931894666666665}{8.196913719177246}{2.2212719646693976e-06}}% dit-L-bf16-256-b2
  \workload{4}{0}{{84.30523766340532}{8.873053550720215}{1.9370981085318346e-06}}{{74.45679666666666}{8.654158115386963}{1.933852770470291e-06}}{{62.20171033333333}{8.658794403076172}{1.9364825246607667e-06}}% dit-L-bf16-256-b4
  \workload{8}{0}{{121.13473549834453}{10.03066349029541}{2.7652120986918483e-06}}{{102.25738966666665}{9.609169483184814}{2.764695918134428e-06}}{{96.53975750000001}{9.624860763549805}{2.7669945102271456e-06}}% dit-L-bf16-256-b8
  \workload{1}{0}{{76.20080933459879}{8.557769775390625}{1.1264280896374136e-09}}{{75.79619683333334}{8.550994873046875}{1.116250239079517e-09}}{{62.2814575}{7.302184104919434}{1.1190437342203975e-09}}% dit-L-fp32-256-b1
  \workload{2}{0}{{110.02226533310022}{8.555450439453125}{1.0726919762747295e-09}}{{108.37881066666667}{8.55166244506836}{1.0728758175130727e-09}}{{91.78904716666668}{7.71922492980957}{1.0731535539936645e-09}}% dit-L-fp32-256-b2
  \workload{4}{0}{{172.97506433775803}{8.786042213439941}{1.058669652547009e-09}}{{170.05987883333333}{8.841671466827393}{1.0588273676909258e-09}}{{152.5983518333333}{8.58505630493164}{1.0590596599464001e-09}}% dit-L-fp32-256-b4
  \workload{8}{0}{{297.90505033452064}{10.68822193145752}{1.0651369722646146e-09}}{{290.0089193333333}{10.277504444122314}{1.064639411389843e-09}}{{283.10063683333334}{10.318843841552734}{1.065147958784643e-09}}% dit-L-fp32-256-b8
  \workload{1}{0}{{22.03507983358577}{2.4557089805603027}{1.4797197937736135e-06}}{{19.309998666666665}{2.4613752365112305}{1.4770135513688804e-06}}{{13.007729}{2.3045129776000977}{1.4826300616640657e-06}}% dit-B-bf16-256-b1
  \workload{2}{0}{{22.372308167784162}{2.459268569946289}{2.1956734864852933e-06}}{{19.344465666666665}{2.469972610473633}{2.1947958648032553e-06}}{{15.120375666666668}{2.3980460166931152}{2.1932665284862752e-06}}% dit-B-bf16-256-b2
  \workload{4}{0}{{28.100693836070906}{2.6707682609558105}{1.6402724354573735e-06}}{{23.595988499999997}{2.587636947631836}{1.6370048151438257e-06}}{{20.013747333333335}{2.581084728240967}{1.64265218861586e-06}}% dit-B-bf16-256-b4
  \workload{8}{0}{{39.45777283418768}{3.1144518852233887}{1.4193637854769024e-06}}{{31.69410083333333}{2.944460868835449}{1.4206794998376574e-06}}{{30.77496383333333}{2.949939250946045}{1.4151763728704325e-06}}% dit-B-bf16-256-b8
  \workload{1}{0}{{25.04555566702038}{2.455524444580078}{1.589037373783213e-09}}{{23.0869125}{2.4502205848693848}{1.5829755477749415e-09}}{{20.137417}{2.1347999572753906}{1.58322983348571e-09}}% dit-B-fp32-256-b1
  \workload{2}{0}{{34.74722950098415}{2.45698881149292}{1.2434338695759396e-09}}{{33.11220316666667}{2.458435535430908}{1.2432642414200592e-09}}{{29.005065000000002}{2.3062381744384766}{1.24330793162414e-09}}% dit-B-fp32-256-b2
  \workload{4}{0}{{53.23421783396043}{2.7062277793884277}{1.2185554563389253e-09}}{{50.96139316666667}{2.62139892578125}{1.2182596546474363e-09}}{{46.060677}{2.63181209564209}{1.218208876778434e-09}}% dit-B-fp32-256-b4
  \workload{8}{0}{{91.23471116860553}{3.4314322471618652}{1.220257658414426e-09}}{{85.62529850000001}{3.2642107009887695}{1.2201373296520349e-09}}{{82.382527}{3.298811912536621}{1.222020753298256e-09}}% dit-B-fp32-256-b8
  \workload{1}{0}{{30.073541502739925}{2.6717381477355957}{1.8954774913860135e-06}}{{25.313439833333334}{2.589695930480957}{1.8932753126730534e-06}}{{21.65869633333333}{2.5836181640625}{1.8942508719255154e-06}}% dit-B-bf16-512-b1
  \workload{2}{0}{{41.96007733116858}{3.113584041595459}{1.5964162995941712e-06}}{{34.10153083333333}{2.9452972412109375}{1.5962729599855052e-06}}{{32.74090533333333}{2.9518160820007324}{1.5947588141254852e-06}}% dit-B-bf16-512-b2
  \workload{1}{0}{{66.40772450191434}{2.7069640159606934}{1.4928821606061615e-09}}{{63.618846500000004}{2.622669219970703}{1.4874634564173162e-09}}{{59.02794433333334}{2.633108139038086}{1.4889226715971995e-09}}% dit-B-fp32-512-b1
  \workload{2}{0}{{114.35691049943367}{3.4311537742614746}{1.226942541211666e-09}}{{109.95562666666666}{3.2647838592529297}{1.2267356389676708e-09}}{{106.544527}{3.2989139556884766}{1.2268338759293411e-09}}% dit-B-fp32-512-b2
  \workload{1}{0}{{20.618356167688034}{0.6365542411804199}{9.560512679837656e-07}}{{11.8855985}{0.6392626762390137}{9.506686199766914e-07}}{{7.003154166666667}{0.6149249076843262}{9.573429572874497e-07}}% dit-S-bf16-256-b1
  \workload{2}{0}{{18.726189669299252}{0.6803312301635742}{1.9270165506702826e-06}}{{10.990933333333334}{0.6619777679443359}{1.925480454892149e-06}}{{7.2847405}{0.6661663055419922}{1.925643136437447e-06}}% dit-S-bf16-256-b2
  \workload{4}{0}{{16.131520164587222}{0.8042182922363281}{7.924884218563984e-07}}{{12.471854666666665}{0.7548775672912598}{7.8645297403011e-07}}{{7.980597333333334}{0.7609028816223145}{7.85164291637251e-07}}% dit-S-bf16-256-b4
  \workload{8}{0}{{17.210183670007005}{1.036055564880371}{1.380159862051248e-06}}{{12.537724666666666}{0.9439678192138672}{1.3811356427104782e-06}}{{11.246301500000001}{0.9592175483703613}{1.38094642670707e-06}}% dit-S-bf16-256-b8
  \workload{1}{0}{{17.51318299890651}{0.6344943046569824}{1.7501864177404642e-09}}{{11.172439166666667}{0.6357083320617676}{2.5745581572296885e-09}}{{8.490636166666667}{0.5951385498046875}{1.69004433187046e-09}}% dit-S-fp32-256-b1
  \workload{2}{0}{{16.856348166281045}{0.6950693130493164}{1.5665611434842726e-09}}{{13.249235}{0.6775050163269043}{1.5674386517036288e-09}}{{10.769602666666668}{0.679781436920166}{1.5674070398359305e-09}}% dit-S-fp32-256-b2
  \workload{4}{0}{{21.097981836646795}{0.8853340148925781}{1.545827177756048e-09}}{{18.815141833333335}{0.8425707817077637}{1.5458175230677187e-09}}{{16.632954333333334}{0.8510031700134277}{1.5458766533148963e-09}}% dit-S-fp32-256-b4
  \workload{8}{0}{{32.90992150141392}{1.2423992156982422}{1.5408584229136138e-09}}{{29.863040333333334}{1.1595306396484375}{1.5405664775272807e-09}}{{27.113989166666666}{1.1783099174499512}{1.5406680989040308e-09}}% dit-S-fp32-256-b8
}

\newcommand{\studyfont}[1]{\sffamily\fontsize{#1}{#1}\selectfont}
\begin{figure}[!ht]
\centering
\resizebox{\linewidth}{!}{% The overview uses the local table.
% fpeval handles the small RMSE values before TikZ converts them to dimensions.
\begin{tikzpicture}[x=1pt,y=1pt,inner sep=0pt,outer sep=0pt,text=StudyInk,
  font=\studyfont{7.15},
  axis/.style={draw=StudyGray,line width=.55pt},
  gridline/.style={draw=StudyGrid,line width=.45pt},
  tick/.style={anchor=east,font=\studyfont{7.15}},
  title/.style={font=\studyfont{9.2}\bfseries},
  E/.style={fill=ModeE,draw=ModeEdge},
  C/.style={fill=ModeC,draw=ModeEdge},
  R/.style={fill=ModeR,draw=ModeR!80!black}]
\path[use as bounding box] (0,0) rectangle (522,316);
\foreach \x/\mode/\name in {84/E/Eager baseline,192/C/Compiled baseline,320/R/Compiled rewrite}{
  \path[\mode,line width=.45pt] (\x,305) rectangle ++(12,8);
  \node[title,anchor=west] at (\x+16,309) {\mode\quad\name};
}
\foreach \base/\unit in {180/s,35/ms}{
  \node[rotate=90,font=\studyfont{7.9}\bfseries] at (4,\base+88.5) {Time (\unit)};
  \node[rotate=90,font=\studyfont{7.9}\bfseries] at (4,\base+51.5) {GiB};
  \node[rotate=90,font=\studyfont{7.6}\bfseries] at (4,\base+14.5) {RMSE};
}

% Panel coordinates are local to the lower left of its error axis.
% Arguments: title, width, count, time limit, ms per unit, GiB limit, tick size.
\newcommand{\panelsetup}[7]{%
  \def\pw{#2}\edef\pitch{\fpeval{#2/#3}}\def\tcap{#4}\def\msunit{#5}%
  \def\gcap{#6}\def\ticksize{#7}\def\colindex{0}%
  \node[title] at (#2/2,111) {#1};
}
\newcommand{\axisrow}[3]{%
  \draw[axis] (0,#1)--(\pw,#1);
  \draw[gridline] (0,#1+14.5)--(\pw,#1+14.5) (0,#1+29)--(\pw,#1+29);
  \node[tick] at (-2,#1) {0};
  \node[tick] at (-2,#1+14.5) {#2};
  \node[tick] at (-2,#1+29) {#3};
}
\newcommand{\errtick}[2]{#1e\textminus#2}
\newcommand{\continuous}[3]{%
  \def\errcap{#1}\def\errheight{29}\def\splitaxis{0}%
  \axisrow{0}{#2}{#3}}
\newcommand{\broken}[6]{%
  \def\errcap{#1}\def\resumeat{#2}\def\errmax{#3}%
  \def\errheight{13.3}\def\splitaxis{1}%
  \draw[axis] (0,0)--(\pw,0);
  \draw[gridline] (0,13.3)--(\pw,13.3) (0,15.7)--(\pw,15.7) (0,29)--(\pw,29);
  \draw[axis] (-1.5,13)--(1.5,14.5) (-1.5,14.6)--(1.5,16.1);
  \node[tick] at (-2,0) {0};
  \node[tick] at (-2,10.7) {#4};
  \node[tick] at (-2,18.4) {#5};
  \node[tick] at (-2,29) {#6};
}
\newcommand{\band}[1]{%
  \ifnum#1>0
    \foreach \y in {0,37,74}{
      \fill[CaseWash] (\colindex*\pitch,\y) rectangle ++(\pitch,29);
    }
  \fi
  \edef\colindex{\the\numexpr\colindex+1\relax}}
\newcommand{\divider}[1]{%
  \foreach \y in {0,37,74}{\draw[gridline] (#1*\pitch,\y)--++(0,29);}
}
% Show selected backgrounds before drawing the axes or the bars.
\newcommand{\panelframe}[1]{%
  \def\workload##1##2##3##4##5{\band{##2}}#1%
  \def\colindex{0}%
  \axisrow{74}{\fpeval{\tcap/2}}{\tcap}
  \axisrow{37}{\fpeval{\gcap/2}}{\gcap}
}
\newcommand{\onebar}[4]{%
  \path[#1,line width=.2pt] (\barleft,#2) rectangle ++(.25*\pitch,\fpeval{#3*(#4)});
}
% Each arm has a time, an allocation, and an independently measured error.
\newcommand{\plotarm}[5]{%
  \edef\barleft{\fpeval{(\colindex+.375+#2*.275)*\pitch}}%
  \def\sample{#3}\def\missing{OOM}%
  \ifx\sample\missing
    \foreach \y in {0,37}{
      \node[text=OOMRed,font=\studyfont{7.4}\bfseries] at (\barleft+.125*\pitch,37+\y+10+#2*4.7) {\texttimes};
    }
  \else
    \onebar{#1}{74}{29}{#3/(\tcap*\msunit)}
    \onebar{#1}{37}{29}{#4/\gcap}
  \fi
  \onebar{#1}{0}{\errheight}{min(1,#5/\errcap)}
  \ifnum\splitaxis=1
    \ifnum\fpeval{#5>\errcap}=1
      \onebar{#1}{15.7}{13.3}{(#5-\resumeat)/(\errmax-\resumeat)}
    \fi
  \fi}
\newcommand{\panelbars}[1]{%
  \def\workload##1##2##3##4##5{%
    \plotarm{E}{-1}##3\plotarm{C}{0}##4\plotarm{R}{1}##5%
    \ifnum##2>0
      \foreach \y in {29,66,103}{
        \draw[Rust,line width=1pt] (\colindex*\pitch+.04*\pitch,\y)--++(.92*\pitch,0);
      }
      \node[text=Rust,font=\studyfont{\ticksize}\bfseries] at (\colindex*\pitch+.5*\pitch,-6) {##1};
    \else
      \node[font=\studyfont{\ticksize}] at (\colindex*\pitch+.5*\pitch,-6) {##1};
    \fi
    \edef\colindex{\the\numexpr\colindex+1\relax}}#1}
\newcommand{\subgroup}[6]{%
  \draw[StudyGray!55,line width=.6pt] (#1*\pitch+1,#3+5)--(#2*\pitch-1,#3+5);
  \node[font=\studyfont{#4}\bfseries,text=#5] at ({(#1+#2)*\pitch/2},#3) {#6};
}

\begin{scope}[shift={(34,180)}]
  \panelsetup{Qwen3-8B}{89}{11}{34}{1000}{48}{7.55}
  \panelframe{\studyA}
  \broken{5e-7}{1e-6}{8e-5}{\errtick5{7}}{\errtick1{6}}{\errtick8{5}}
  \divider{5}
  \panelbars{\studyA}
  \subgroup{0}{5}{-18}{7.5}{StudyGray}{Full}
  \subgroup{5}{11}{-18}{7.5}{StudyGray}{LoRA}
\end{scope}
\begin{scope}[shift={(155,180)}]
  \panelsetup{DINOv2-B/14}{155}{10}{14}{1000}{24}{6.4}
  \panelframe{\studyB}
  \continuous{5e-7}{\errtick{2.5}{7}}{\errtick5{7}}
  \divider{5}
  \panelbars{\studyB}
  \subgroup{0}{5}{-18}{7.5}{StudyGray}{Strict \textperiodcentered{} side (px)}
  \subgroup{5}{10}{-18}{7.5}{StudyGray}{Mixed \textperiodcentered{} side (px)}
\end{scope}
\begin{scope}[shift={(333,180)}]
  \panelsetup{SAM 3}{48}{2}{1.2}{1000}{18}{6.75}
  \panelframe{\studyC}
  \continuous{2e-7}{\errtick1{7}}{\errtick2{7}}
  \panelbars{\studyC}
  \subgroup{0}{2}{-18}{7.5}{StudyGray}{Task}
\end{scope}
\begin{scope}[shift={(408,180)}]
  \panelsetup{Wan2.1-1.3B}{112}{10}{120}{1000}{48}{7.55}
  \panelframe{\studyD}
  \broken{5e-8}{1e-5}{7e-5}{\errtick5{8}}{\errtick1{5}}{\errtick7{5}}
  \divider{1}\divider{2}
  \panelbars{\studyD}
  \subgroup{0}{1}{-18}{6.9}{StudyGray}{17}
  \subgroup{1}{2}{-18}{6.9}{StudyGray}{33}
  \subgroup{2}{10}{-18}{6.9}{StudyGray}{49 frames}
\end{scope}
\begin{scope}[shift={(34,35)}]
  \panelsetup{SmolVLA}{143}{12}{3000}{1}{48}{6.1}
  \panelframe{\studyE}
  \continuous{3e-7}{\errtick{1.5}{7}}{\errtick3{7}}
  \panelbars{\studyE}
  \subgroup{0}{12}{-18}{7.5}{StudyGray}{Physical batch}
\end{scope}
\begin{scope}[shift={(205,35)}]
  \panelsetup{DiT}{316}{40}{560}{1}{20}{7.4}
  \panelframe{\studyF}
  \broken{3e-9}{2e-7}{5e-6}{\errtick3{9}}{\errtick2{7}}{\errtick5{6}}
  \foreach \boundary in {8,12,20,28,32}{\divider{\boundary}}
  \panelbars{\studyF}
  \foreach \lo/\midpoint/\hi/\model/\side in
    {0/4/8/XL/256,8/10/12/XL/512,12/16/20/L/256,20/24/28/B/256,28/30/32/B/512,32/36/40/S/256}{
    \subgroup{\lo}{\midpoint}{-17}{5.8}{StudyGray}{BF16}
    \subgroup{\midpoint}{\hi}{-17}{5.8}{StudyGray}{FP32}
    \subgroup{\lo}{\hi}{-29}{6.45}{StudyInk}{\model/2\ \ \side\texttwosuperior{}}
  }
\end{scope}
\end{tikzpicture}%
\unskip}\par
\vspace{13pt}
\resizebox{\linewidth}{!}{% Each radar and the error table share the nine highlighted cases.
% Work at the template's column width so labels keep their size in print.
\begin{tikzpicture}[x=1pt,y=1pt,inner sep=0pt,outer sep=0pt,text=StudyInk,
  font=\studyfont{6.1},
  ring/.style={draw=StudyGrid,line width=.42pt},
  heading/.style={font=\studyfont{6.9}\bfseries},
  lineE/.style={draw=ModeE,line width=1.6pt,line join=round},
  lineC/.style={draw=ModeEdge,line width=.8pt,dash pattern=on 2pt off 1.4pt},
  lineR/.style={draw=ModeR,line width=.9pt}]
\path[use as bounding box] (0,-9) rectangle (397,103);
\newcommand{\markE}[1]{\draw[draw=ModeE!72!ModeEdge,fill=white,line width=.76pt] (#1) circle[radius=1.7pt];}
\newcommand{\markC}[1]{\draw[fill=ModeEdge,draw=white,line width=.25pt] (#1) ++(-.97,-.97) rectangle ++(1.94,1.94);}
\newcommand{\markR}[1]{\draw[fill=ModeR,draw=white,line width=.3pt] (#1) ++(0,1.65)--++(1.5,-2.9)--++(-3,0)--cycle;}
\draw[ring] (116,-13)--(116,88) (232,-13)--(232,102);
\node[heading] at (32,98) {Step time};
\node[heading] at (195,98) {Peak GPU memory};
\foreach \x/\mode/\name/\ink in {57/E/E/ModeEdge,82/C/{C = 100\%}/StudyInk,133/R/R/ModeR}{
  \draw[line\mode] (\x,98)--++(11,0);
  \coordinate (key) at (\x+5.5,98);
  \csname mark\mode\endcsname{key}
  \node[heading,anchor=west,text=\ink] at (\x+13,98) {\name};
}
% The compiled baseline is 100% on every axis. Five rings accommodate
% values up to 125%, including the 120.61% eager time on Wan.
\def\baseRadius{22}
\foreach \x in {58,174}{
  \begin{scope}[shift={(\x,41)}]
    \foreach \i in {1,...,5}{\draw[ring] (0,0) circle[radius={\i*\baseRadius/4}];}
    \foreach \i in {1,...,9}{\draw[ring] (0,0)--(130-40*\i:{1.25*\baseRadius});}
  \end{scope}
}
% The short labels refer to the highlighted input for each model and mode.
\newcommand{\radarlabel}[4]{\def\shortname{#1}\def\modelname{#2}\def\setting{#3}\def\referencebits{#4}}
\newcommand{\radarcase}[1]{%
  \ifcase#1\relax
  \or\radarlabel{Full B}{Qwen3 full}{B}{32/64}%
  \or\radarlabel{Full L}{Qwen3 full}{L}{32/64}%
  \or\radarlabel{LoRA R}{Qwen3 LoRA}{R}{32/64}%
  \or\radarlabel{\shortstack{DINOv2\\strict}}{DINOv2}{strict}{64}%
  \or\radarlabel{\shortstack{DINOv2\\mixed}}{DINOv2}{mixed}{64}%
  \or\radarlabel{SAM 3}{SAM 3}{masks}{32/64}%
  \or\radarlabel{Wan2.1}{Wan2.1}{49f B2}{32/64}%
  \or\radarlabel{SmolVLA}{SmolVLA}{B144}{32/64}%
  \or\radarlabel{DiT}{DiT-XL/2}{BF16}{64}%
  \fi}
\newcommand{\printdigits}[2]{\pgfmathprintnumber[fixed,precision=#1,fixed zerofill,assume math mode=true]{#2}}
\def\printerror#1e-#2\enderror{\printdigits3{#1}e\textminus\the\numexpr#2\relax}
\newcommand{\ray}[5]{%
  \begin{scope}[shift={(#2,41)}]
    \coordinate (#1E\caseid) at (\rayangle:\fpeval{\baseRadius*#3/#4});
    \coordinate (#1C\caseid) at (\rayangle:\baseRadius);
    \coordinate (#1R\caseid) at (\rayangle:\fpeval{\baseRadius*#5/#4});
    % Stagger the DINOv2 labels below the outer ring on both radars.
    \pgfmathsetmacro{\labelx}{44*cos(\rayangle)}
    \pgfmathsetmacro{\labely}{38*sin(\rayangle)}
    \ifnum\caseid=4 \def\labelx{43.5}\def\labely{-23.25}\fi
    \ifnum\caseid=5 \def\labelx{16.5}\def\labely{-44.5}\fi
    \ifnum\caseid=6 \def\labelx{-16.5}\def\labely{-44.5}\fi
    \node[anchor=base] at (\labelx,\labely+4.5) {\shortname};
    \node[font=\studyfont{6},text=ModeEdge] at (\labelx,\labely)
      {\printdigits1{\fpeval{100*#3/#4}}\%};
    \node[font=\studyfont{6}\bfseries,text=ModeR] at (\labelx,\labely-6.6)
      {\printdigits1{\fpeval{100*#5/#4}}\%};
  \end{scope}}
\newcommand{\errorrow}[3]{%
  \begin{scope}[shift={(235,98-10.1*\caseid)}]
    \ifodd\caseid\relax\fill[CaseWash] (0,-5.05) rectangle (162,5.05);\fi
    \node[anchor=west] at (1,0) {\modelname\ \textcolor{Rust}{\textbf{\setting}}};
    \node[text=StudyGray] at (63,0) {\referencebits};
    \node[anchor=east,text=StudyGray] at (100,0) {\printerror#1\enderror};
    \node[anchor=east,text=StudyBlue] at (130,0) {\printerror#2\enderror};
    \node[anchor=east,text=ModeR,font=\studyfont{6.1}\bfseries] at (161,0) {\printerror#3\enderror};
  \end{scope}}
\newcommand{\selectedarms}[9]{%
  \ray{time}{58}{#1}{#4}{#7}
  \ray{peak}{174}{#2}{#5}{#8}
  \errorrow{#3}{#6}{#9}}
\newcommand{\workload}[5]{%
  \ifnum#2>0\relax
    \def\caseid{#2}\edef\rayangle{\the\numexpr130-40*#2\relax}%
    \radarcase{#2}\selectedarms#3#4#5%
  \fi}
\studyA\studyB\studyC\studyD\studyE\studyF

\foreach \metric in {time,peak}{
  \foreach \mode/\alpha in {E/.08,C/.03,R/.10}{
    \path[line\mode,fill=Mode\mode,fill opacity=\alpha]
      (\metric\mode1) \foreach \i in {2,...,9}{--(\metric\mode\i)} --cycle;
    \foreach \i in {1,...,9}{\csname mark\mode\endcsname{\metric\mode\i}}
  }
}
\begin{scope}[shift={(235,0)}]
  \node[anchor=west,heading] at (1,98) {Weight RMSE};
  \foreach \x/\mode/\ink in {63/Ref./StudyGray,87/E/StudyGray,117/C/StudyBlue,147/R/ModeR}{
    \node[heading,text=\ink] at (\x,98) {\mode};
  }
  \draw[StudyGray,line width=.4pt] (0,92.95)--(162,92.95) (0,2.05)--(162,2.05);
  \node[text=StudyGray] at (81,-4.5) {32/64 = FP32 model + FP64 AdamW\quad 64 = FP64};
\end{scope}
\end{tikzpicture}%
\unskip}\par
\caption{Shading marks nine inputs. Radar rings are 25 percentage points apart. Labels show $E/C$ above $R/C$. \textcolor{OOMRed}{\textbf{\texttimes}} marks GPU memory exhaustion. Those error checks used staged tensors. LoRA R replays cached lengths on new sequences. We timed DiT $C$ and $R$ together and $E$ separately.}\label{fig:highlights}
\end{figure}
\endgroup

\clearpage
% Featured rows from enigma/matrix.csv. The DiT compiled timings and
% peaks come from dit-uvl-20261222/report-02/main.csv, cache4.
\begingroup
\setlength{\parskip}{4pt plus .12fill minus .4pt}
\phantomsection\label{sec:result-guide}
\subsubsection*{Step time and peak allocation}
Table~\ref{tab:featured} reports the nine highlighted workloads in Figure~\ref{fig:highlights}. We measure speedup as the ratio of compiled baseline time to rewrite time ($C/R$).

\begin{table}[!ht]
\centering
\caption{\textbf{Complete updates on one RTX A6000.} Ratios use unrounded times. Qwen3 batches B, L and R contain 1,142, 29,037 and 699 tokens across 16 sequences in update two. B and L run without replay. The DiT row uses \variant{dit}{Release} for $R$ and an earlier measurement for $E$.}\label{tab:featured}
\small\setlength{\tabcolsep}{1.9pt}\renewcommand{\arraystretch}{1.19}
\begin{tabular*}{\linewidth}{@{\extracolsep{\fill}}llrrrrrrr@{}}
\toprule
& & & \multicolumn{3}{c}{\textbf{Step time (ms)}} & \textbf{Speedup} & \multicolumn{2}{c}{\textbf{Peak GiB}}\\
\cmidrule(lr){4-6}\cmidrule(lr){8-9}
\textbf{Model} & \textbf{Input} & \textbf{Batch} & $E$ & $C$ & $R$ & $C/R$ & $C$ & $R$\\
\midrule
Qwen3-8B, full & B & 16 & 4,778.80 & 4,806.01 & 1,460.65 & $\mathbf{3.290}\times$ & 42.30 & 44.53\\
Qwen3-8B, full & L & 16 & 31,477.63 & 31,898.99 & 16,207.31 & $\mathbf{1.968}\times$ & 45.21 & 45.74\\
Qwen3-8B, LoRA & R (warm) & 16 & 7,242.68 & 7,270.76 & 1,360.22 & $\mathbf{5.345}\times$ & 15.75 & 15.80\\\addlinespace[2pt]
DINOv2, strict & $2048^2$ & 2 & 5,699.96 & 5,606.97 & 2,508.17 & $\mathbf{2.235}\times$ & 14.82 & 2.49\\
DINOv2, mixed & $2048^2$ & 2 & 5,699.96 & 5,606.97 & 1,310.42 & $\mathbf{4.279}\times$ & 14.82 & 2.12\\\addlinespace[2pt]
SAM 3, masks & $1008^2$ & 1 & 1,073.49 & 1,008.31 & 531.89 & $\mathbf{1.896}\times$ & 15.72 & 15.54\\\addlinespace[2pt]
Wan2.1-1.3B & 49 frames & 2 & 24,106.75 & 19,987.10 & 12,344.22 & $\mathbf{1.619}\times$ & 15.68 & 6.37\\
SmolVLA & 3 views & 144 & 2,720.16 & 2,501.54 & 1,398.03 & $\mathbf{1.789}\times$ & 41.84 & 11.27\\
DiT-XL/2, BF16 & $256^2$ & 2 & 94.92 & 84.76 & 54.40 & $\mathbf{1.558}\times$ & 12.62 & 12.04\\
\bottomrule
\end{tabular*}
\end{table}
% Compare C and R within each row of enigma/matrix.csv.
\textbf{Step time.} Across the 83 completed pairs, $R$ was faster than $C$ in every case, although the smallest gain ($1.0014\times$) is consistent with parity. Among the nine highlighted workloads, speedups ranged from $1.558\times$ to $5.345\times$. The largest absolute savings per update were 15.69\,s for Qwen3 full tuning on L and 7.64\,s for Wan with 49 frames.

\textbf{Peak GPU allocation.} Of the 83 pairs, 55 used less memory after rewriting, one used the same amount and 27 used more. In 15 pairs, the rewrite at least halved peak allocation while achieving a speedup of $1.5\times$ or more.

Six of the nine highlighted workloads used less GPU memory. SmolVLA saved the most in absolute terms (30.57\,GiB). Mixed DINOv2 at $2048^2$ had the largest proportional reduction (85.7\%, from 14.82 to 2.12\,GiB). The three Qwen3 peaks rose by 5.3\% (full B), 1.2\% (full L) and 0.3\% (LoRA R).

% SAM 3 fill: sam-p4.tex. Qwen3 fill: qwen-p1.tex and px-modes.tex.
\textbf{Execution conditions.} The largest speedup in Table~\ref{tab:featured} ($5.345\times$) excludes CUDA Graph capture time. LoRA R uses new sequences, but all nine lengths match cached graphs. The Qwen3 full-tuning and SAM~3 mask rewrites change the memory initialization policy. Section~\ref{sec:ablations} reports matched controls for L and masks.

% px-scaling.tex: checking the 49-frame states. enigma/CASES.md.
\textbf{Capacity limits.} All five missing baseline timings occurred on 49-frame Wan inputs. The eager baseline ran out of GPU memory at batch sizes 10, 12 and 17, and the compiled baseline at 12 and 17. The rewrite completed all three batches. We report no speedup against a baseline that ran out of memory. Separate runs staged tensors on the host or disk to measure weight errors with the same batches and update rules. The final concurrent Wan runs experienced intermittent thermal throttling.

% px-modes.tex and px-scaling.tex. Three-mode measurements and checks
% are separate from earlier ablations and the search experiment.
\textbf{Numerical checks.} For Qwen3, the final $C$ and $R$ state digests matched in all eleven cases.
For SAM 3, separate processes matched all seven updates for both tasks. The four large SmolVLA batches in Figure~\ref{fig:sensitivity}(f) passed all 48 compiled state checks.
For DINOv2, the strict rewrite passed four deterministic checks per size.
The timing baseline permits nondeterministic reductions.

% enigma/matrix.csv, rows 15, 20 and 47. RMSE is an absolute error of final weights.
\textbf{Agreement with a reference.} At $2048^2$, strict DINOv2 matched deterministic execution, yet its weight RMSE against FP64 was $\mathrm{2.280\times10^{-7}}$, above the compiled baseline's $\mathrm{1.537\times10^{-7}}$. The mixed rewrite reduced it to $\mathrm{1.153\times10^{-7}}$. We checked the DiT rewrite against FP64 on all 40 inputs. Section~\ref{sec:ablations} compares both DiT rewrites directly.

\par\endgroup

\clearpage
\studyheading{Sensitivity Analysis}\label{sec:sensitivity}
% Shared by the two final experiment subsections.
\tikzset{
  study/.style={paper,inner sep=0pt,outer sep=0pt,text=black,font=\micro,
                line join=round,line cap=round},
  sthead/.style={anchor=west,font=\fine\bfseries},
  stlabel/.style={font=\micro\bfseries},
  stgrid/.style={draw=FlowRule,line width=.43pt},
  stbase/.style={draw=FlowLine,line width=.74pt,dash pattern=on 2.8pt off 2.1pt},
  stcurve/.style={draw=FlowAccent,line width=1.5pt},
  stopen/.style={draw=Teal,line width=1.5pt,dash pattern=on 3.4pt off 1.9pt}}
\newcommand{\studytitle}[4]{%
  \node[sthead] at (#1,#2) {#4};
  \draw[stgrid,line width=.7pt] (#1,#2-8)--++(#3,0);}
\newcommand{\studykey}[4]{%
  \draw[#3] (#1,#2)--++(14,0);
  \node[anchor=west] at (#1+18,#2) {#4};}
\newcommand{\studyline}[3]{%
  \fill[FlowTint] (#1,#2-9) rectangle ++(146,18);
  \node[stlabel] at (#1+73,#2) {#3};}
\newcommand{\studyspacing}{%
  \setlength{\parskip}{4pt plus .08fill minus .5pt}%
  \setlength{\intextsep}{9pt plus .07fill minus 1pt}}

\begingroup
\setlength{\parskip}{3pt plus .08fill minus 1pt}
\setlength{\intextsep}{5pt plus .07fill minus 1pt}
\setlength{\abovecaptionskip}{5pt}
We test whether the speedups in Section~\ref{sec:model-results} persist across model sizes, batch sizes, and input shapes. For each configuration, we also compare peak GPU memory and weight RMSE against the baseline.

% enigma/matrix.csv and wan/full-p0-20261221/results/paired-*.json.
%
  \begin{figure}[!ht]
    \centering
    \resizebox{1\linewidth}{!}{% enigma/matrix.csv (DiT, DINOv2, SmolVLA). Wan full-p0-20261221/results/paired-*.json.
\begin{tikzpicture}[study]
\xy{301}
\node[font=\fine\bfseries,anchor=west] at (0,293) {DiT speedups shrink as batches grow};
\node[anchor=east] at (460,293) {Speedup above $1\times$ is faster};
\studykey{76}{274}{draw=Teal,line width=1.65pt}{S/2}
\studykey{162}{274}{draw=Plum,line width=1.65pt}{B/2}
\studykey{248}{274}{draw=Wire,line width=1.65pt,dashed}{L/2}
\studykey{334}{274}{draw=FlowAccent,line width=1.65pt}{XL/2}
\studytitle{0}{254}{146}{(a) DiT FP32, $256^2$}
\draw[stbase] (27,169.0268)--(137,169.0268);
\node[anchor=east] at (23,169.0268) {$1\times$};
\draw[stgrid] (27,199.8697)--(137,199.8697);
\node[anchor=east] at (23,199.8697) {$1.35\times$};
\draw[stgrid] (27,230.7126)--(137,230.7126);
\node[anchor=east] at (23,230.7126) {$1.7\times$};
\draw[draw=Wire,line width=.5pt] (27,167)--(27,164.75);
\node[] at (27,157.5) {1};
\draw[draw=Wire,line width=.5pt] (63.6667,167)--(63.6667,164.75);
\node[] at (63.6667,157.5) {2};
\draw[draw=Wire,line width=.5pt] (100.3333,167)--(100.3333,164.75);
\node[] at (100.3333,157.5) {4};
\draw[draw=Wire,line width=.5pt] (137,167)--(137,164.75);
\node[] at (137,157.5) {8};
% S/2 fp32  [1.31585, 1.23024, 1.1312, 1.10139]
\draw[draw=Teal,line width=1.35pt,mark=*,mark size=1.85pt,mark options={solid,line width=.9pt,draw=Teal,fill=Teal}] plot coordinates {
  (27,196.8607) (63.6667,189.3165) (100.3333,180.5882) (137,177.9615)
};
% B/2 fp32  [1.14647, 1.1416, 1.1064, 1.03936]
\draw[draw=Plum,line width=1.35pt,mark=*,mark size=1.85pt,mark options={solid,line width=.9pt,draw=Plum,fill=Plum}] plot coordinates {
  (27,181.934) (63.6667,181.505) (100.3333,178.4028) (137,172.4955)
};
% L/2 fp32  [1.21699, 1.18074, 1.11443, 1.0244]
\draw[draw=Wire,line width=1.35pt,dash pattern=on 3.5pt off 1.95pt,mark=*,mark size=1.85pt,mark options={solid,line width=.9pt,draw=Wire,fill=white}] plot coordinates {
  (27,188.1489) (63.6667,184.9539) (100.3333,179.1105) (137,171.1772)
};
% XL/2 fp32  [1.18691, 1.14533, 1.09705, 1.00451]
\draw[draw=FlowAccent,line width=1.35pt,mark=*,mark size=1.85pt,mark options={solid,line width=.9pt,draw=FlowAccent,fill=FlowAccent}] plot coordinates {
  (27,185.4974) (63.6667,181.8341) (100.3333,177.5794) (137,169.4244)
};
\node[] at (82,146) {Batch size};
\studytitle{157}{254}{146}{(b) DiT BF16, $256^2$}
\draw[stbase] (184,169.0268)--(294,169.0268);
\node[anchor=east] at (180,169.0268) {$1\times$};
\draw[stgrid] (184,199.8697)--(294,199.8697);
\node[anchor=east] at (180,199.8697) {$1.35\times$};
\draw[stgrid] (184,230.7126)--(294,230.7126);
\node[anchor=east] at (180,230.7126) {$1.7\times$};
\draw[draw=Wire,line width=.5pt] (184,167)--(184,164.75);
\node[] at (184,157.5) {1};
\draw[draw=Wire,line width=.5pt] (220.6667,167)--(220.6667,164.75);
\node[] at (220.6667,157.5) {2};
\draw[draw=Wire,line width=.5pt] (257.3333,167)--(257.3333,164.75);
\node[] at (257.3333,157.5) {4};
\draw[draw=Wire,line width=.5pt] (294,167)--(294,164.75);
\node[] at (294,157.5) {8};
% S/2 bf16  [1.69718, 1.50876, 1.56277, 1.11483]
\draw[draw=Teal,line width=1.35pt,mark=*,mark size=1.85pt,mark options={solid,line width=.9pt,draw=Teal,fill=Teal}] plot coordinates {
  (184,230.464) (220.6667,213.8602) (257.3333,218.6198) (294,179.146)
};
% B/2 bf16  [1.4845, 1.27936, 1.17899, 1.02987]
\draw[draw=Plum,line width=1.35pt,mark=*,mark size=1.85pt,mark options={solid,line width=.9pt,draw=Plum,fill=Plum}] plot coordinates {
  (184,211.7224) (220.6667,193.6451) (257.3333,184.7998) (294,171.6587)
};
% L/2 bf16  [1.4078, 1.30816, 1.19702, 1.05923]
\draw[draw=Wire,line width=1.35pt,dash pattern=on 3.5pt off 1.95pt,mark=*,mark size=1.85pt,mark options={solid,line width=.9pt,draw=Wire,fill=white}] plot coordinates {
  (184,204.9635) (220.6667,196.1826) (257.3333,186.3889) (294,174.2459)
};
% XL/2 bf16  [1.39245, 1.55814, 1.20199, 1.04492]
\draw[draw=FlowAccent,line width=1.35pt,mark=*,mark size=1.85pt,mark options={solid,line width=.9pt,draw=FlowAccent,fill=FlowAccent}] plot coordinates {
  (184,203.6105) (220.6667,218.2115) (257.3333,186.8267) (294,172.9854)
};
\node[] at (239,146) {Batch size};
\studytitle{314}{254}{146}{(c) DiT, $512^2$}
\draw[stbase] (341,169.2258)--(451,169.2258);
\node[anchor=east] at (337,169.2258) {$1\times$};
\draw[stgrid] (341,201.023)--(451,201.023);
\node[anchor=east] at (337,201.023) {$1.1\times$};
\draw[stgrid] (341,232.8203)--(451,232.8203);
\node[anchor=east] at (337,232.8203) {$1.2\times$};
\draw[draw=Wire,line width=.5pt] (341,167)--(341,164.75);
\node[] at (341,157.5) {1};
\draw[draw=Wire,line width=.5pt] (451,167)--(451,164.75);
\node[] at (451,157.5) {2};
% B/2 fp32  [1.07778, 1.03202]
\draw[draw=Plum,line width=1.35pt,dash pattern=on 3.5pt off 1.95pt,mark=*,mark size=1.85pt,mark options={solid,line width=.9pt,draw=Plum,fill=white}] plot coordinates {
  (341,193.9561) (451,179.4059)
};
% B/2 bf16  [1.16874, 1.04156]
\draw[draw=Plum,line width=1.35pt,mark=*,mark size=1.85pt,mark options={solid,line width=.9pt,draw=Plum,fill=Plum}] plot coordinates {
  (341,222.8813) (451,182.4399)
};
% XL/2 fp32  [1.07041, 1.00143]
\draw[draw=FlowAccent,line width=1.35pt,dash pattern=on 3.5pt off 1.95pt,mark=*,mark size=1.85pt,mark options={solid,line width=.9pt,draw=FlowAccent,fill=white}] plot coordinates {
  (341,191.6135) (451,169.6806)
};
% XL/2 bf16  [1.19591, 1.05403]
\draw[draw=FlowAccent,line width=1.35pt,mark=*,mark size=1.85pt,mark options={solid,line width=.9pt,draw=FlowAccent,fill=FlowAccent}] plot coordinates {
  (341,231.521) (451,186.4059)
};
\node[] at (396,146) {Batch size};
\studykey{397}{231}{draw=Wire,line width=1.2pt}{BF16}
\studykey{397}{219}{draw=Wire,dashed,line width=1.2pt}{FP32}
\studytitle{0}{124}{146}{(d) DINOv2, batch 2}
\draw[stbase] (21,33.587)--(134,33.587);
\node[anchor=east] at (17,33.587) {$1\times$};
\draw[stgrid] (21,68.8527)--(134,68.8527);
\node[anchor=east] at (17,68.8527) {$3\times$};
\draw[stgrid] (21,104.1184)--(134,104.1184);
\node[anchor=east] at (17,104.1184) {$5\times$};
\draw[draw=Wire,line width=.5pt] (21,32)--(21,29.75);
\node[] at (21,22.5) {512};
\draw[draw=Wire,line width=.5pt] (77.5,32)--(77.5,29.75);
\node[] at (77.5,22.5) {1,536};
\draw[draw=Wire,line width=.5pt] (134,32)--(134,29.75);
\node[] at (134,22.5) {2,560};
\draw[draw=FlowAccent,line width=1.55pt,mark=*,mark size=1.95pt,mark options={solid,line width=.9pt,draw=FlowAccent,fill=FlowAccent}] plot coordinates {
  (21,53.8822) (49.25,43.0076) (77.5,54.8064) (105.75,55.3721) (134,55.9717)
};
\draw[draw=Teal,line width=1.55pt,dash pattern=on 3.5pt off 1.95pt,mark=*,mark size=1.95pt,mark options={solid,line width=.9pt,draw=Teal,fill=white}] plot coordinates {
  (21,65.1586) (49.25,69.582) (77.5,84.812) (105.75,91.401) (134,99.1559)
};
\node[stlabel,fill=white,inner sep=.8pt,anchor=west] at (36,94) {Mixed};
\node[stlabel,fill=white,inner sep=.8pt,anchor=west] at (74,41) {Strict};
\node[] at (78,11) {Crop side (px)};
\studytitle{157}{124}{146}{(e) Wan, batch 1}
\draw[stbase] (185,35.4762)--(293,35.4762);
\node[anchor=east] at (181,35.4762) {$1\times$};
\draw[stgrid] (185,70.2381)--(293,70.2381);
\node[anchor=east] at (181,70.2381) {$1.1\times$};
\draw[stgrid] (185,105)--(293,105);
\node[anchor=east] at (181,105) {$1.2\times$};
\draw[draw=Wire,line width=.5pt] (185,32)--(185,29.75);
\node[] at (185,22.5) {17};
\draw[draw=Wire,line width=.5pt] (239,32)--(239,29.75);
\node[] at (239,22.5) {33};
\draw[draw=Wire,line width=.5pt] (293,32)--(293,29.75);
\node[] at (293,22.5) {49};
\draw[draw=FlowAccent,line width=1.6pt,mark=*,mark size=2.15pt,mark options={solid,line width=.9pt,draw=FlowAccent,fill=FlowAccent}] plot coordinates {
  (185,59.6095) (239,71.6302) (293,78.8707)
};
\node[stlabel,fill=white,inner sep=.8pt,anchor=west] at (184,45) {$1.069\times$};
\node[stlabel,fill=white,inner sep=.8pt,anchor=east] at (296,89) {$1.125\times$};
\node[] at (239,11) {Frames per video};
\studytitle{314}{124}{146}{(f) SmolVLA, fresh views}
\draw[stbase] (335,33.9381)--(447,33.9381);
\node[anchor=east] at (331,33.9381) {$1\times$};
\draw[stgrid] (335,66.2389)--(447,66.2389);
\node[anchor=east] at (331,66.2389) {$1.5\times$};
\draw[stgrid] (335,98.5398)--(447,98.5398);
\node[anchor=east] at (331,98.5398) {$2\times$};
\draw[draw=Wire,line width=.5pt] (335,32)--(335,29.75);
\node[] at (335,22.5) {64};
\draw[draw=Wire,line width=.5pt] (379.8,32)--(379.8,29.75);
\node[] at (379.8,22.5) {96};
\draw[draw=Wire,line width=.5pt] (424.6,32)--(424.6,29.75);
\node[] at (424.6,22.5) {128};
\draw[draw=Wire,line width=.5pt] (447,32)--(447,29.75);
\node[] at (447,22.5) {144};
\draw[draw=FlowAccent,line width=1.65pt,mark=*,mark size=2.15pt,mark options={solid,line width=.9pt,draw=FlowAccent,fill=FlowAccent}] plot coordinates {
  (335,85.6106) (379.8,85.6185) (424.6,85.8815) (447,84.9304)
};
\node[stlabel] at (392,54) {$1.79$--$1.80\times$};
\node[] at (390,11) {Batch size};
\end{tikzpicture}%
\unskip}
    \caption{Panel (e) uses \variant{wan}{Quad} (\modelref{wan}{Wan}) throughout. Panel (f) uses \variant{smolvla}{Entry} (\modelref{smolvla}{SmolVLA}) with three fresh views per sample.}\label{fig:sensitivity}
  \end{figure}

As batch size grows, FP32 DiT speedups fall while SmolVLA stays near $1.8\times$ (Figure~\ref{fig:sensitivity}). Input shape and execution mode can also vary together. Qwen3 LoRA uses warm replay on R and runs without replay on M ($1.298\times$, 4.35\,GiB of extra pinned host memory). The two inputs differ in sequence lengths, so this comparison cannot isolate the effect of replay.

% Each joint comparison joins all three measurements from one row of enigma/matrix.csv.
%
  \begin{figure}[!ht]
    \centering
    \resizebox{1\linewidth}{!}{\input{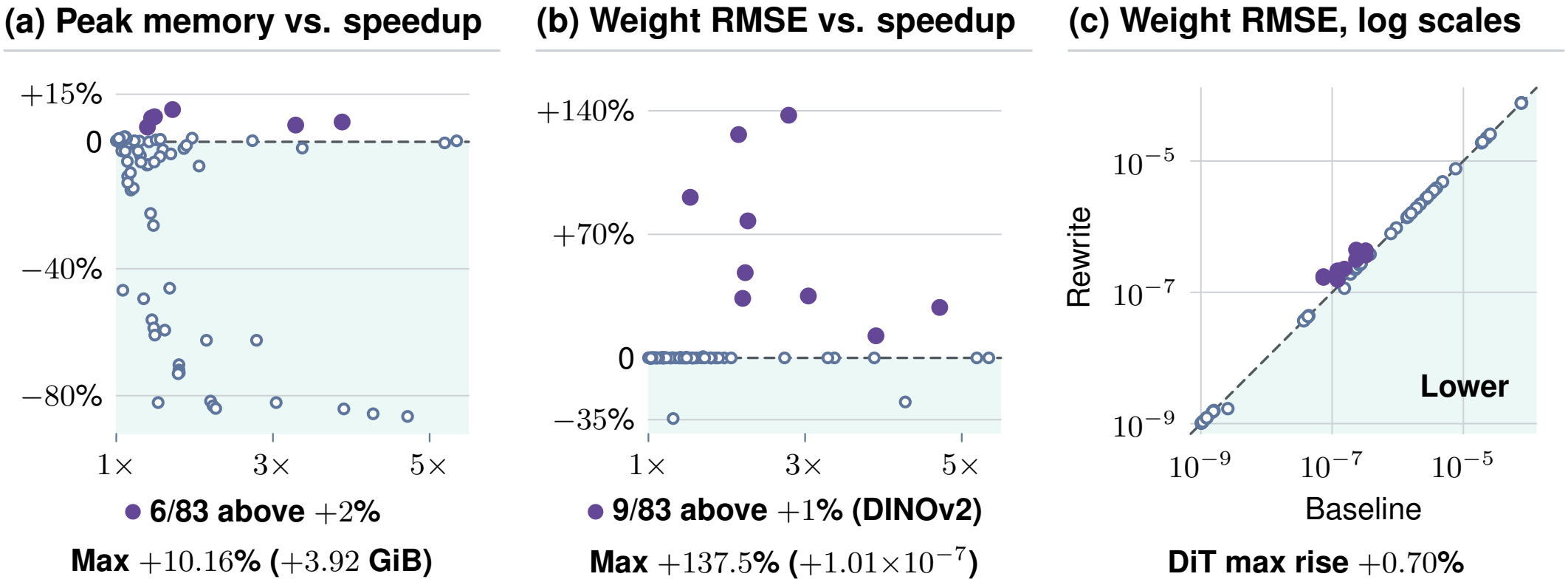}\unskip}
    \caption{Each point represents one configuration. Purple circles mark increases above 2\% in peak GPU memory (a) or 1\% in weight RMSE (b, c). Shading indicates values below parity.}\label{fig:outcomes}
  \end{figure}

All eight speedups below $1.05\times$ occurred in DiT at 2,048 spatial tokens. Of the 83 configurations in Figure~\ref{fig:outcomes}, 60 met all three cutoffs and 23 missed exactly one. Wan at batch eight had the largest peak increase. Only DINOv2 exceeded the RMSE cutoff. At $512^2$, its mixed-precision RMSE rose from $7.37\times10^{-8}$ to $1.75\times10^{-7}$. These descriptive cutoffs do not establish numerical equivalence or task accuracy.

Eager beat $C$ in 11 of 42 non-DiT cases with all timings. Median speedup over the faster baseline was $1.800\times$. DiT's eager runs predate the compiled retests.
\par
\clearpage
% dit-uvl-20261222/report-02/{main,storage,deterministic}.csv.
%
  \begin{figure}[!ht]
    \centering
    \resizebox{1\linewidth}{!}{\input{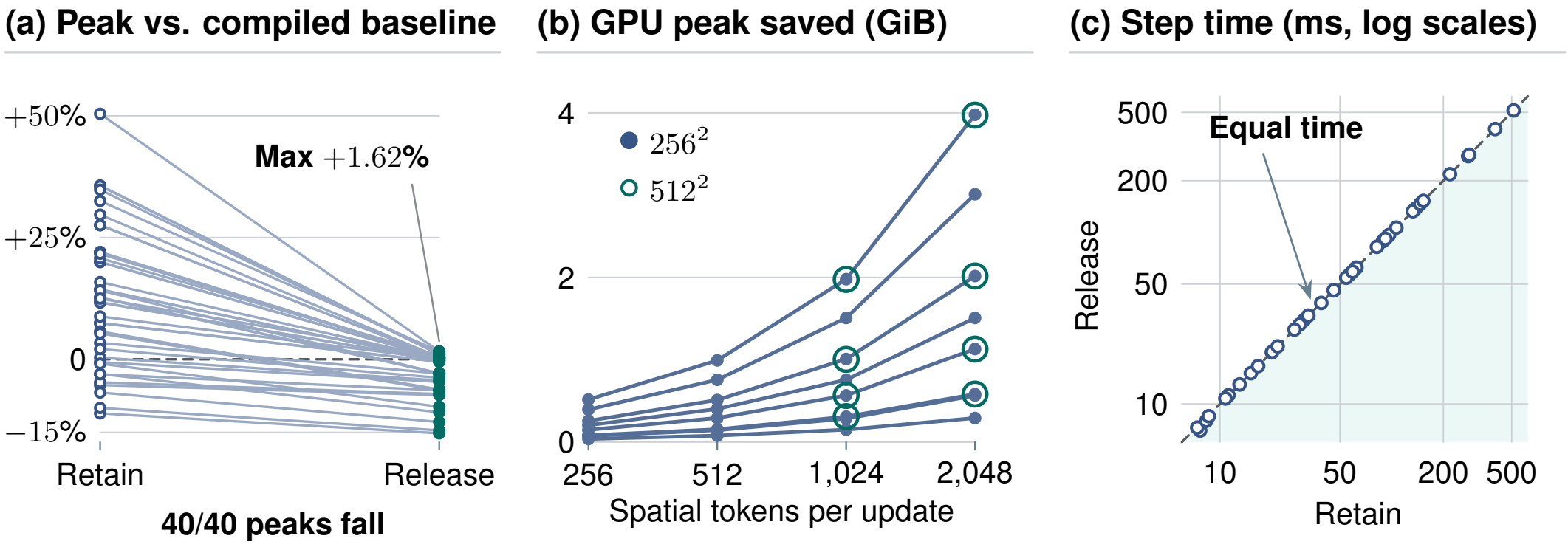}\unskip}
    \caption{Peak GPU allocation and step time for 40 matched DiT configurations. Each pair ran on the same GPU. At equal token counts, the median absolute difference in memory savings between resolutions was 1.49\,MiB.}\label{fig:paired-grid}
  \end{figure}

\variant{dit}{Release} reduced peak allocation relative to \variant{dit}{Retain} in all 40 configurations, with a median reduction of 11.98\% (Figure~\ref{fig:paired-grid}, \modelref{dit}{DiT}). Seventeen peaks still exceeded $C$'s. Under default execution, the median ratio of Retain to Release step time was $1.0007\times$. The largest slowdown was 0.43\%.

For the DiT-XL/2 workload in Table~\ref{tab:featured}, peak allocation fell from 12.55\,GiB with Retain to 12.04\,GiB with Release. Step time changed from 54.37 to 54.40\,ms.

Under deterministic execution, Retain and Release matched bit for bit on all 560 updates. Median memory savings were 11.85\% and the largest slowdown was 2.33\%. Four BF16 cases used matched fallback settings after a warmup failure.

In six order-balanced retests both large XL/2 inputs stayed within 0.6\% of parity. S/2 BF16 at batch one fell from $1.697\times$ to $1.512\times$ amid intermittent thermal throttling.
\par\endgroup

\studyheading{Ablation Studies}\label{sec:ablations}
We first examine how compilation coverage and memory initialization affect the measured speedups. We then test rewrites alone and in combination to measure their gains and check the updated state.

\begingroup\studyspacing
\phantomsection\label{sec:joint}
% dinov2/p3-20261221/{speed,lower,cross} and p3-pairs-20261221/{rejoin,paired}.
%
  \begin{figure}[!ht]
    \centering
    \resizebox{1\linewidth}{!}{% DINOv2 p3-pairs-20261221/rejoin and paired. Median baseline ms / median rewrite ms in each study.
\begin{tikzpicture}[study]
\xy{181}
\studykey{96}{174}{stcurve}{Default baseline}
\studykey{265}{174}{stopen}{Extended baseline}
\studytitle{0}{154}{146}{(a) Strict}
\draw[stbase] (21,49.0952)--(132,49.0952);
\node[anchor=east] at (17,49.0952) {$1\times$};
\draw[stgrid] (21,91)--(132,91);
\node[anchor=east] at (17,91) {$3\times$};
\draw[stgrid] (21,132.9048)--(132,132.9048);
\node[anchor=east] at (17,132.9048) {$5\times$};
\draw[draw=Wire,line width=.5pt] (21,47)--(21,44.75);
\node[] at (21,37.5) {1,536};
\draw[draw=Wire,line width=.5pt] (76.5,47)--(76.5,44.75);
\node[] at (76.5,37.5) {2,048};
\draw[draw=Wire,line width=.5pt] (132,47)--(132,44.75);
\node[] at (132,37.5) {2,560};
% native [2.19828, 2.26278, 2.22999]
\draw[draw=FlowAccent,line width=1.42pt,mark=*,mark size=2pt,mark options={solid,line width=.9pt,draw=FlowAccent,fill=FlowAccent}] plot coordinates {
  (21,74.2021) (76.5,75.5535) (132,74.8665)
};
% aot_native [1.93824, 2.09614, 2.12057]
\draw[draw=Teal,line width=1.42pt,dash pattern=on 3.5pt off 1.95pt,mark=*,mark size=2pt,mark options={solid,line width=.9pt,draw=Teal,fill=white}] plot coordinates {
  (21,68.7536) (76.5,72.0619) (132,72.5739)
};
\node[] at (77,26) {Crop side (px)};
\studyline{0}{9}{Min. $1.94\times$ vs. extended}
\studytitle{157}{154}{146}{(b) Mixed}
\draw[stbase] (178,49.0952)--(289,49.0952);
\node[anchor=east] at (174,49.0952) {$1\times$};
\draw[stgrid] (178,91)--(289,91);
\node[anchor=east] at (174,91) {$3\times$};
\draw[stgrid] (178,132.9048)--(289,132.9048);
\node[anchor=east] at (174,132.9048) {$5\times$};
\draw[draw=Wire,line width=.5pt] (178,47)--(178,44.75);
\node[] at (178,37.5) {1,536};
\draw[draw=Wire,line width=.5pt] (233.5,47)--(233.5,44.75);
\node[] at (233.5,37.5) {2,048};
\draw[draw=Wire,line width=.5pt] (289,47)--(289,44.75);
\node[] at (289,37.5) {2,560};
% native [3.89216, 4.33274, 4.68297]
\draw[draw=FlowAccent,line width=1.42pt,mark=*,mark size=2pt,mark options={solid,line width=.9pt,draw=FlowAccent,fill=FlowAccent}] plot coordinates {
  (178,109.6929) (233.5,118.9241) (289,126.2621)
};
% aot_native [3.43174, 4.01365, 4.45318]
\draw[draw=Teal,line width=1.42pt,dash pattern=on 3.5pt off 1.95pt,mark=*,mark size=2pt,mark options={solid,line width=.9pt,draw=Teal,fill=white}] plot coordinates {
  (178,100.046) (233.5,112.2384) (289,121.4476)
};
\node[] at (234,26) {Crop side (px)};
\studyline{157}{9}{Min. $3.43\times$ vs. extended}
\input{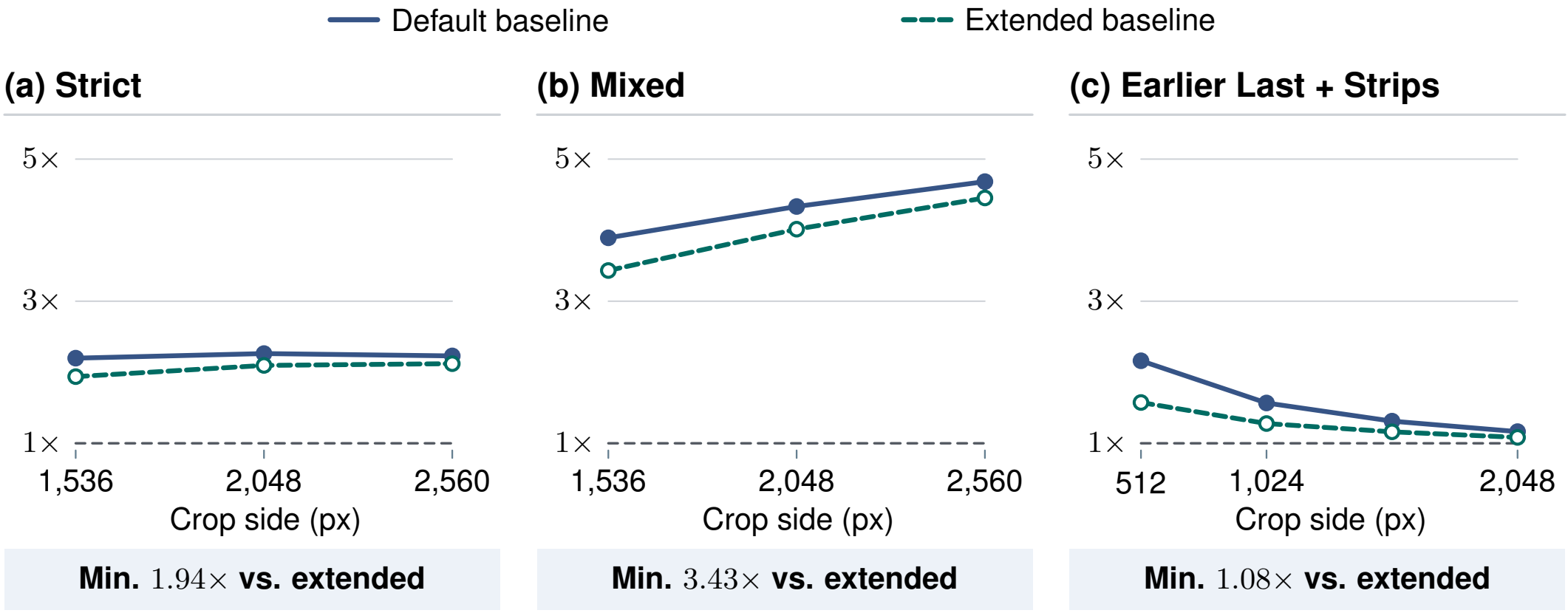}
\end{tikzpicture}%
\unskip}
    \caption{DINOv2 speedup is the ratio of median baseline time to median rewrite time within each study. Values above $1\times$ favor the rewrite. We check Strict under deterministic execution. The timing baselines permit nondeterministic reductions.}\label{fig:compiler}
  \end{figure}

All three DINOv2 rewrites outperform the extended compiled baseline at every tested crop size (Figure~\ref{fig:compiler}). At $2048^2$, \variant{dinov2}{Last} cuts peak allocation by 1.1\% alone and 12.4\% with \variant{dinov2}{Strips} (\modelref{dinov2}{DINOv2}). The respective time costs are 0.2\% and 0.1\%. The later \variant{dinov2}{Mixed} program gives $4.002$--$4.029\times$ across four comparisons with the extended baseline.

\textbf{What improves?} At $2048^2$, \variant{dinov2}{Offset} reduces weight-change error from $9.64\times10^{-5}$ to $2.98\times10^{-5}$. We selected this crop after comparing \variant{dinov2}{Four}, \variant{dinov2}{Offset} and \variant{dinov2}{Center}. With \variant{dinov2}{Mixed}, weight changes improve in 0/4 checks at $1536^2$, 4/4 at $2048^2$ and 2/4 at $2560^2$. Only two ADE20K examples were used.
\par\endgroup
\clearpage
\begingroup\studyspacing
% sam3/p4-memory-20261222, qwen3-8b/p1-memory-20261222.
%
  \begin{figure}[!ht]
    \centering
    \resizebox{1\linewidth}{!}{% SAM 3 p4-memory-20261222/summary.json rotations. Qwen3 p1-memory-20261222/summary.json aggregates.
% Abscissa = 100 * (allocated / baseline - 1). Ordinate = baseline time / variant time.
\begin{tikzpicture}[study,
   trial/.style={circle,draw=FlowAccent,fill=white,minimum size=4.3pt,line width=.95pt},
   chosen/.style={circle,draw=Teal,fill=Teal,minimum size=5pt},
   legendpoint/.style={fill=white,inner sep=1.3pt,anchor=west}]
\xy{188}
\studytitle{0}{181}{221}{(a) SAM 3, single-frame masks}
\studytitle{239}{181}{221}{(b) Qwen3-8B LoRA, batch M}
\draw[stgrid] (230,26)--(230,171);
\newcommand{\costaxes}[2]{%
  \draw[stbase] (#1,54)--(#1,159);
  \draw[stbase] (31,54)--(211,54);
  \node[anchor=east] at (26,54) {$1.0\times$};
  \node[trial] at (#1,54) {};
  \node[legendpoint] at (#1+5,63) {Baseline};
  \foreach \y/\tick in {#2}{
    \draw[stgrid] (31,\y)--(211,\y);
    \node[anchor=east] at (26,\y) {$\tick\times$};}
  \node at (119,26) {Change in peak GPU allocation};}
\newcommand{\selectedpoint}[3]{%
  \draw[FlowAccent,line width=.85pt] (#1,#2) circle (5.1pt);
  \node[chosen] at (#1,#2) {};
  \node[stlabel,legendpoint] at (#1+8,#2) {#3};}
\newcommand{\costtick}[2]{%
  \draw[FlowLine,line width=.5pt] (#1,51)--(#1,48);
  \node at (#1,41) {#2};}
% x = 81 + 24 * percent, y = 54 + 100 * (ratio - 1).
\costaxes{81}{104/1.5,154/2.0}
\costtick{33}{$-2\%$}\costtick{81}{$0$}\costtick{129}{$+2\%$}\costtick{177}{$+4\%$}
\selectedpoint{53.6366}{141.6274}{Balanced}
\node[trial] at (53.6366,123.5779) {};
\node[legendpoint] at (61.6366,123.5779) {Matched init.\enspace $1.696\times$};
\node[trial] at (194.0497,145.9333) {};
\node[stlabel,anchor=east,fill=white,inner sep=1pt] at (188,145.9333) {Keep};
\fill[FlowTint] (0,0) rectangle (221,18);
\node[stlabel] at (110.5,9) {Balanced \quad $1.876\times$ \quad $-1.14\%$ peak};
\begin{scope}[xshift=239pt]
% x = 34 + 58 * percent, y = 54 + 250 * (ratio - 1).
\costaxes{34}{104/1.2,154/1.4}
\costtick{34}{$0$}\costtick{92}{$+1\%$}\costtick{150}{$+2\%$}\costtick{208}{$+3\%$}
\foreach \x/\y in {46.7971/116.6425,46.7971/126.2975,191.2153/113.8575,191.2153/131.5700,191.2153/136.7225}
  \node[trial] at (\x,\y) {};
\selectedpoint{46.7971}{133.1899}{All}
\node[anchor=west] at (55,92) {All pins 4.35 GiB on the host};
\node[stlabel,anchor=east] at (184,138) {Bundle};
\node[anchor=east] at (184,114) {Joined};
\fill[FlowTint] (0,0) rectangle (221,18);
\node[stlabel] at (110.5,9) {All \quad $1.317\times$ \quad $+0.22\%$ peak};
\end{scope}
\end{tikzpicture}%
\unskip}
    \caption{Speedup and peak GPU allocation relative to each compiled baseline. Green centers mark selected variants. We time 16 steps per SAM~3 variant. For LoRA we use one or two pairs per variant, time step two without replay, and measure the peak over both steps.}\label{fig:placement}
  \end{figure}
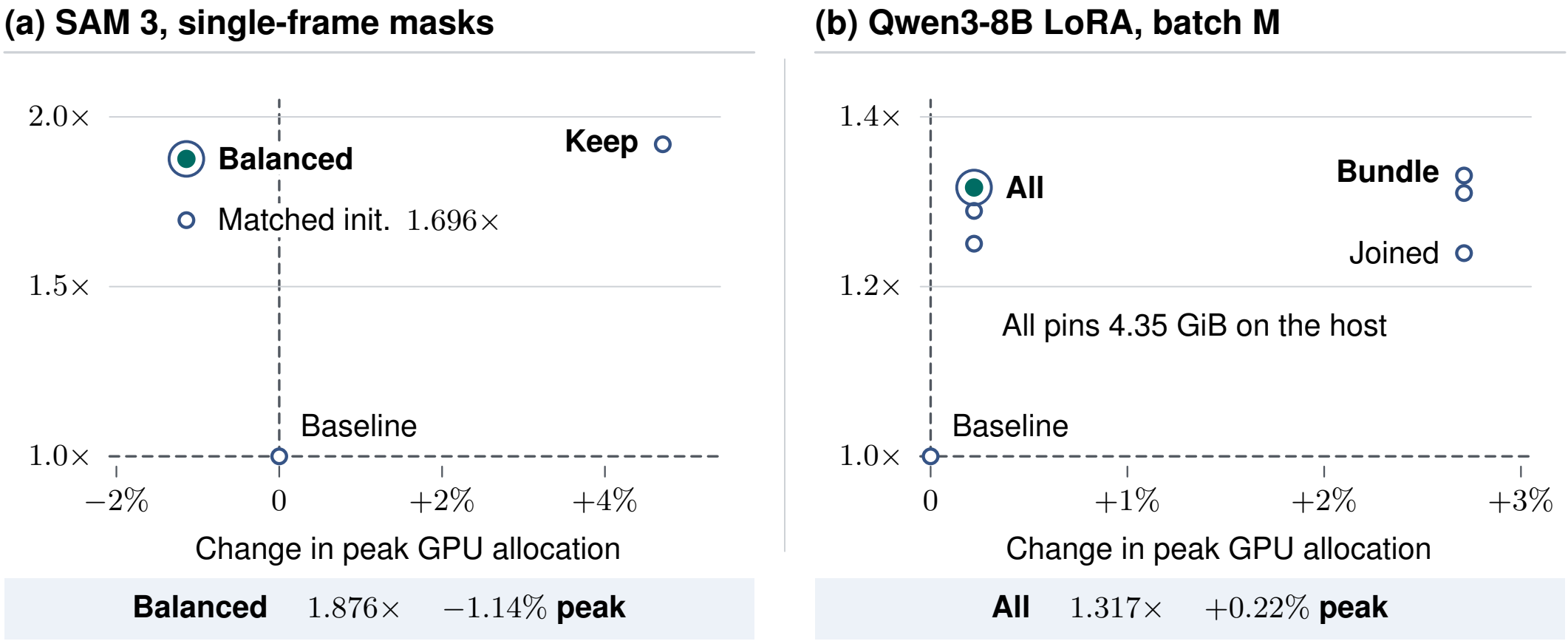

\textbf{What does lower peak memory cost?} Both selected variants reduce step time. Peak allocation falls by 1.14\% for SAM~3 and rises by 0.22\% for LoRA (Figure~\ref{fig:placement}). On SAM~3 (\modelref{sam3}{SAM~3}), \variant{sam3}{Balanced} saves 0.920\,GiB for 11.91\,ms more than \variant{sam3}{Keep}. Matching the baseline's memory initialization reduces the speedup from $1.876\times$ to $1.696\times$ at the same peak.

On Qwen3-8B LoRA (\modelref{qwen3}{Qwen3-8B}), \variant{qwen3}{All} adds 42.75\,MiB of GPU allocation and uses 4.35\,GiB of pinned host memory. Reserved GPU memory rises from 19.61 to 21.34\,GiB. \variant{qwen3}{Bundle} uses 3.44\,GiB on the host. \variant{qwen3}{Joined} needs no pinned pool.

In a separate Qwen3-8B full-tuning test on L, matched initialization gives $1.936\times$ and $2.022\times$ against two baselines. Only the first fits with pretrained weights.
\par\endgroup

\begingroup\studyspacing
\phantomsection\label{sec:throughput}
% wan/{p0-adjoint,p0-capacity}-20261221. Compare each candidate only with its own baseline.
%
  \begin{figure}[!ht]
    \centering
    \resizebox{1\linewidth}{!}{% wan/p0-adjoint-20261221/results/{orig1,orig2,exact2,fast2,exact4,fast4}.json
% wan/p0-capacity-20261221/results/{original7,order7,original8,same8,base12,staged12,base17,host17}.json
% A common zero and 600 pt per video/s. Pinned = (saved + state and gradients) / 2^30.
\begin{tikzpicture}[study]
\xy{206}
\studytitle{0}{199}{221}{(a) 16 GiB GPU allocation limit}
\studytitle{239}{199}{221}{(b) Full RTX A6000}
\draw[stgrid] (230,24)--(230,191);
\newcommand{\wanheads}{%
  \node[anchor=west] at (0,179) {Batch};
  \node at (103,179) {Videos/s};
  \node[anchor=east] at (221,179) {Host pinned (GiB)};
  \draw[stgrid] (0,170)--(221,170);
  \draw[stgrid] (49,25)--(49,170);}
\newcommand{\wanbar}[5]{%
  \node[anchor=west] at (22,#1) {#2};
  \fill[#3] (49,#1-3.7) rectangle ({49+600*#4},#1+3.7);
  \node[anchor=west] at ({52+600*#4},#1) {#4};
  \node[anchor=east] at (217,#1) {#5};}
\newcommand{\wanfail}[1]{%
  \node[anchor=west] at (22,#1) {C};
  \node[anchor=west] at (52,#1) {Out of GPU memory};
  \node[anchor=east] at (217,#1) {--};}
\newcommand{\wanbatch}[2]{\node[stlabel] at (10,#1) {#2};}
\wanheads
\wanbatch{158}{1}
\wanbar{158}{C}{Wire}{0.1042}{0}
\draw[stgrid] (0,146)--(221,146);
\wanbatch{111}{2}
\wanfail{133}
\wanbar{111}{Exact}{FlowAccent}{0.1050}{6.03}
\wanbar{89}{Fast}{Teal}{0.1651}{6.03}
\draw[stgrid] (0,76)--(221,76);
\wanbatch{51}{4}
\wanbar{62}{Exact}{FlowAccent}{0.1045}{17.83}
\wanbar{40}{Fast}{Teal}{0.1651}{17.83}
\fill[FlowTint] (0,0) rectangle (221,18);
\node[stlabel] at (110.5,9) {Fast at batch 2 \quad $1.58\times$ the rate of C at 1};
\begin{scope}[xshift=239pt]
\wanheads
\foreach \y/\b in {152/7,116/8,80/12,44/17}{\wanbatch{\y}{\b}}
\foreach \y in {134,98,62}{\draw[stgrid] (0,\y)--(221,\y);}
\wanbar{160}{C}{Wire}{0.1072}{0}
\wanbar{144}{R}{Teal}{0.1544}{0}
\wanbar{124}{C}{Wire}{0.0983}{0}
\wanbar{108}{R}{Teal}{0.1686}{6.96}
\wanfail{88}
\wanbar{72}{R}{Teal}{0.1516}{12.53}
\wanfail{52}
\wanbar{36}{R}{Teal}{0.1487}{30.94}
\fill[FlowTint] (0,0) rectangle (221,18);
\node[stlabel] at (110.5,9) {Batch 8 \quad $1.72\times$ the throughput of C};
\end{scope}
\end{tikzpicture}%
\unskip}
    \caption{Wan2.1-1.3B throughput for 49-frame videos. $C$ is the compiled baseline. Panel (a) compares \variant{wan}{Exact} and \variant{wan}{Fast} under the same limit. In (b), $R$ is the selected rewrite for each batch size. Pinned memory is on the host.}\label{fig:throughput}
  \end{figure}
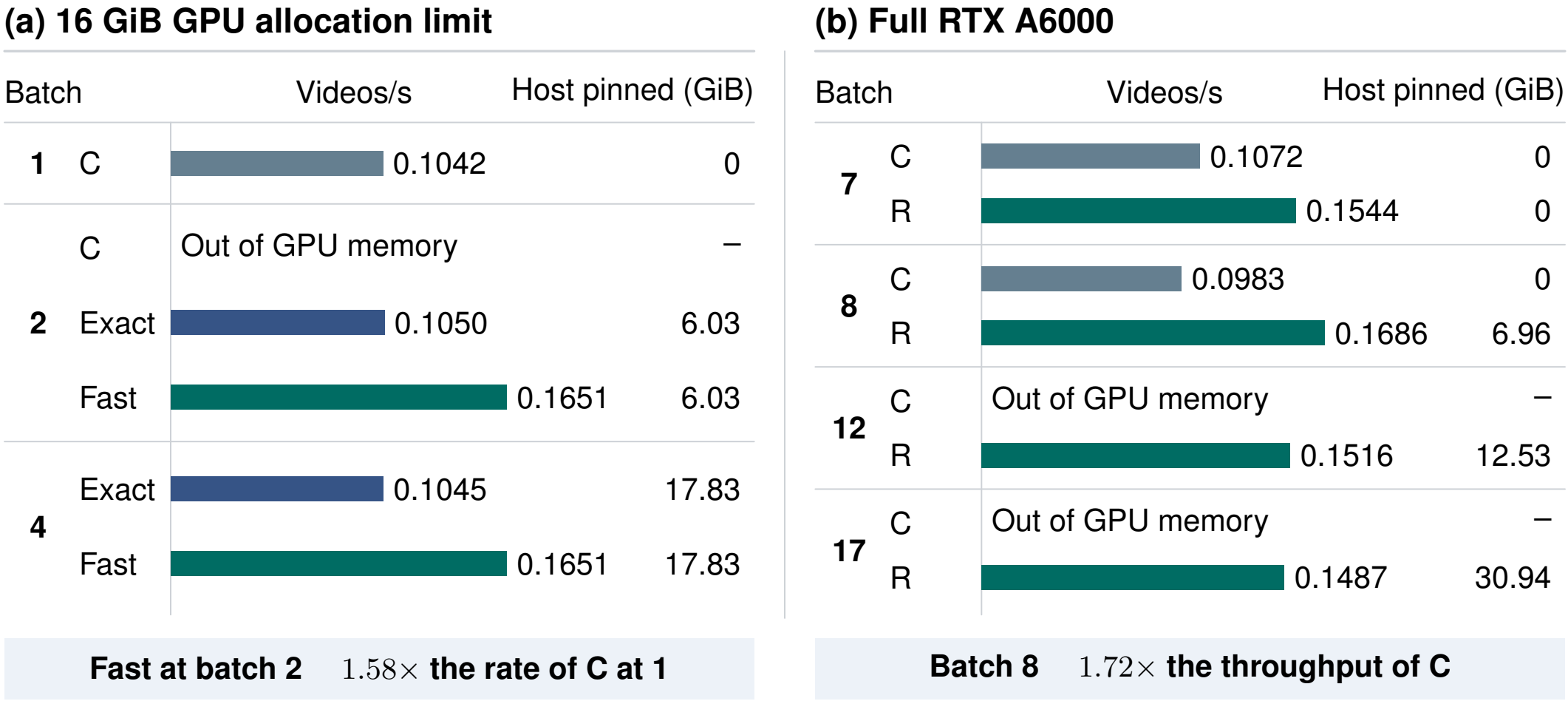

\textbf{Throughput and capacity.} Under the 16\,GiB limit, doubling the batch raises throughput by 0.8\% with Exact and 58.4\% with Fast (Figure~\ref{fig:throughput}). On the full card, $C$ fits batch 10 but fails at 11. $R$ fits 17 at 42.07\,GiB on the GPU. Throughput peaks at batch 8, where $R$ processes $1.72\times$ as many videos per second as $C$, and falls 11.8\% at batch 17.

\textbf{Validation.} A faster batch-seven candidate fails both weight and moment checks on both inputs. The selected one passes. At batch two, \variant{wan}{Low} takes 12.611\,s against 20.216\,s for deterministic C. A separate unrestricted run of C takes 11.671\,s with a variable gradient norm.
\par\endgroup
\clearpage
\begingroup\studyspacing
\setlength{\intextsep}{4pt plus .06fill minus 1pt}\setlength{\parskip}{2pt plus .05fill}
\phantomsection\label{sec:dit-uvl}
% dit-uvl-20261222/report-02/{contrasts,edges}.csv. These are the generic arms, including XL/2 BF16.
\textbf{What does each switch contribute?} We test all eight settings of \variant{dit}{U}, \variant{dit}{V} and \variant{dit}{L} on 40 DiT configurations (\modelref{dit}{DiT}). When added last, U and L each reduce peak memory in all 40 cases, and V reduces step time in 36 of 40 (Figure~\ref{fig:uvl}). Across all four settings of the other two switches, U and L each lower all 160 peaks. V speeds up 132/160 pairs, 60 by more than 1\%.

  \begin{figure}[!ht]
    \centering
    \resizebox{1\linewidth}{!}{\input{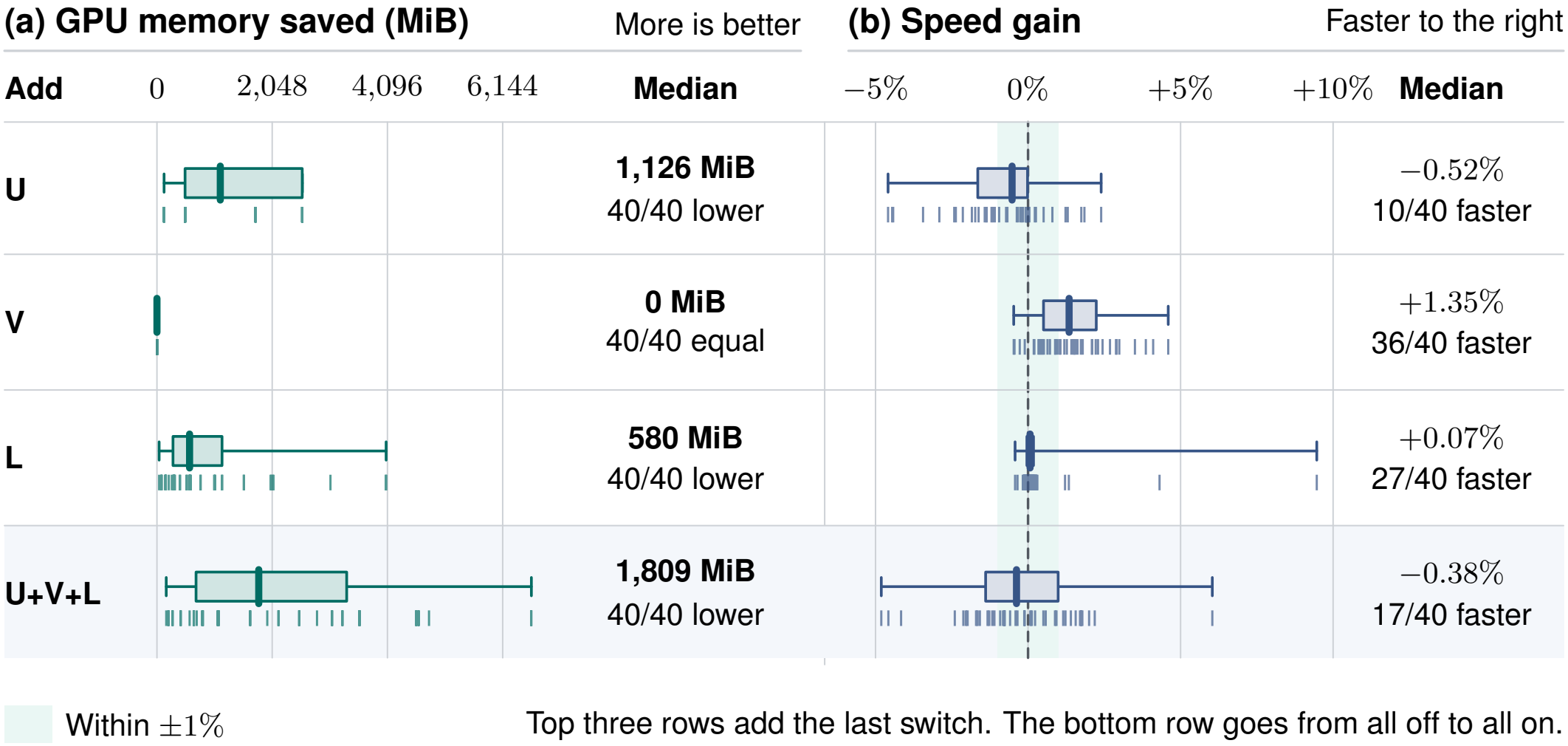}\unskip}
    \caption{Boxes show the middle 50\% and whiskers the range. Ticks mark individual cases. Speed gain is $100(t_{\rm before}/t_{\rm after}-1)$. Both axes favor larger values.}\label{fig:uvl}
  \end{figure}

With all switches off, the generic rewrite beats $C$ in 38/40 cases. Turning all three on saves a median 1,809\,MiB at a median speed change of $-0.38\%$ relative to all off. Against $C$, the full rewrite is faster in 40/40 cases and lowers the peak in 23/40.

\phantomsection\label{sec:precision}
% DiT report-02 and DINOv2 p3-20261221, p3-pairs-20261221.
%
  \begin{figure}[!ht]
    \centering
    \resizebox{1\linewidth}{!}{% DiT report-02/{PRECISION,JOINT}.md, precision.csv. Step-seven absolute errors across
% 40 trajectories per precision. RMSE includes the packed weight buffer's padding.
% DINOv2 p3-20261221/{oracle,speed} and p3-pairs-20261221/{rejoin,paired}.
\begin{tikzpicture}[study]
\xy{264}
\studytitle{0}{255}{215}{(a) Bitwise matches in deterministic runs}
\studytitle{231}{255}{229}{(b) DiT weights vs. compiled original (C)}
\draw[stgrid] (223,177)--(223,262);
\newcommand{\checkline}[3]{%
  \node[anchor=west] at (3,#1) {#2};
  \node[anchor=east,stlabel] at (212,#1) {#3};}
\fill[FlowTint] (0,211) rectangle (215,228);
\fill[FlowTint] (0,177) rectangle (215,194);
\checkline{237}{DiT \quad Release vs. Retain}{560/560}
\checkline{220}{DiT \quad Seven switch pairs}{1,960/1,960}
\checkline{203}{DINOv2 \quad Last + Strips}{16/16}
\checkline{186}{DINOv2 \quad Strict}{12/12}
\node[anchor=west] at (232,237) {Step 7};
\node[stlabel] at (335,237) {Median RMSE};
\node[stlabel] at (421,237) {Max.\ $|\Delta w|$};
\fill[FlowTint] (231,211) rectangle (460,228);
\foreach \y/\dtype/\rms/\worst in {220/FP32/{1.80\times10^{-10}}/{5.67\times10^{-7}},203/BF16/{2.43\times10^{-7}}/{2.86\times10^{-4}}}{
  \node[anchor=west] at (232,\y) {\dtype};
  \node at (335,\y) {$\rms$};
  \node at (421,\y) {$\worst$};}
\node[anchor=west] at (232,186) {None of the 560 updates matches C bit for bit.};
\input{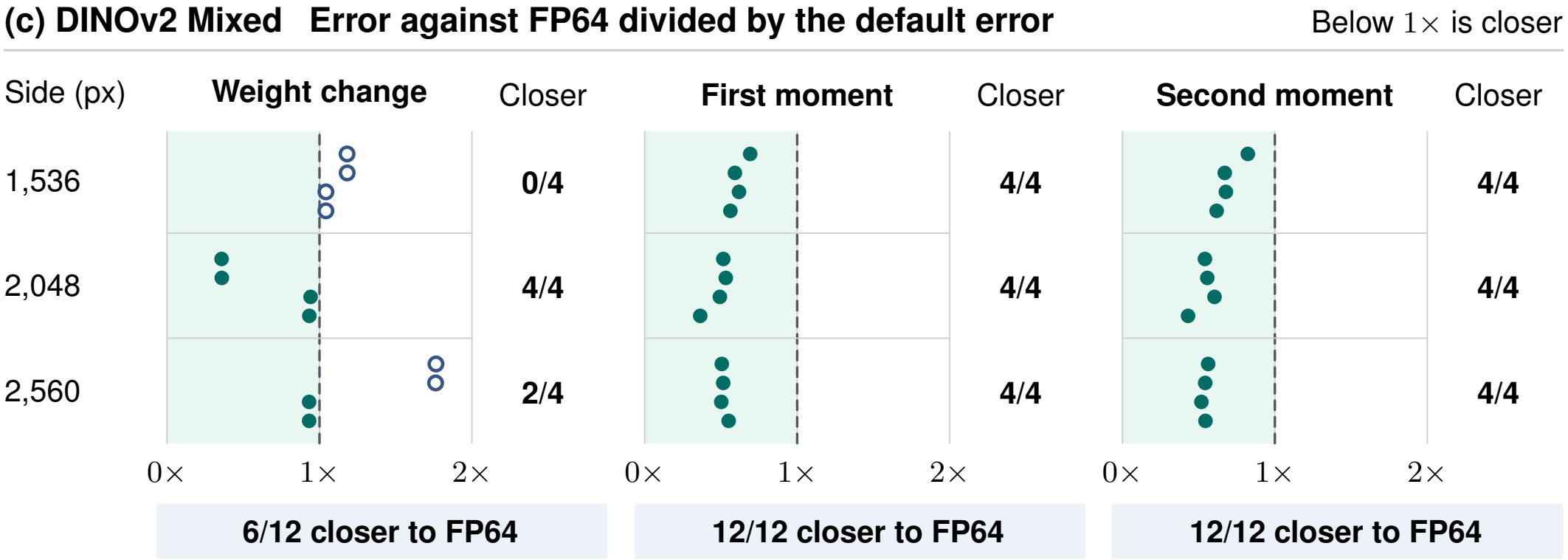}
\end{tikzpicture}%
\unskip}
    \caption{DiT checks weights, moments, counters, learning rate, predictions and loss. Release uses two seeds and the switch pairs use one. Panel (b) includes padding in RMSE. Panel (c) compares relative $\ell_2$ errors in changes from initialization over two steps on each of two trajectories per size.}\label{fig:precision}
  \end{figure}

\textbf{Which reference?} The DiT switches preserve the shared rewrite bit for bit. Differences from $C$ remain. For DINOv2, Strict matches the deterministic reference, which processes images separately with joint batch statistics at $2560^2$. Mixed moves both moments closer to FP64 in all 24 checks. Weight error falls in six of twelve. In the earlier sweep, Four, Offset and Center improve second-step weight error in 3/12 comparisons, all at $2048^2$.
\par
\phantomsection\label{sec:study-end}
\par\endgroup
\clearpage

\endgroup

% Related-work cards in web/strategies.js, organized around the two observations
% in the Introduction. Retained source sentences keep their original ink.
\section{Related Work}\label{sec:related}
\begingroup
\setlength{\parskip}{7pt}

% Observation 1. Cards 01 and 10.
\textbf{Graph substitution.}
TASO generates and verifies equivalent subgraphs from operator specifications~\citep{taso}.
Its backtracking search can accept a temporary increase in estimated cost.
TENSAT stores equivalent alternatives in an e-graph and uses a cost model to select a low-cost graph~\citep{tensat}.
ENIGMA expands $\mathcal S_{t+1}=\mathcal F(\mathcal S_t,\mathcal B_t)$ into indexed expressions and groups terms by dependency across operator boundaries. The forward pass, loss, backward pass and optimizer can all disappear as distinct stages if the graph preserves the entire next state in exact arithmetic.

% Observation 1. Card 08 and the DiT implementation in Appendix G.
\textbf{Forward and backward operators.} KernelFuser plans fusions on forward and backward graphs~\citep{kf}. Jiang et al.~\citep{optfusion} fuse optimizer updates with operations that share their data. ENIGMA requires no one-to-one pairing between forward and backward operators. Our \hyperref[fig:storage]{DiT update} keeps $Y=XW^{\mathsf T}+b$ unchanged. AdamW computes the weight gradient $D^{\mathsf T}X$ directly from $X$ and $D=\partial L/\partial Y$. Each tile updates the weights and both moments without storing the full gradient.

\textbf{Optimizer state.} Shampoo~\citep{shampoo} couples entries of a matrix gradient $G$ through $GG^{\mathsf T}$ and $G^{\mathsf T}G$. ENIGMA derives dependencies from the optimizer's state equations. AdamW can square each $G_{ij}$ once its sum is complete. Squaring partial sums separately loses cross terms.

% Observation 2. Cards 03 and 07. Section 2.3 illustrates a proposed schedule.
\textbf{Exposing parallelism.}
Unity jointly searches algebraic rewrites and ways to distribute training across devices~\citep{unity}.
HFuse combines independent CUDA kernels so their threads can use different GPU resources concurrently~\citep{hfuse}.
ENIGMA asks the LLM to expose parallelism by expanding $H^{\mathsf T}(P-Y)$. The extra product $H^{\mathsf T}Y$ sums rows of $H$ by label for one-hot $Y$. This sum can overlap with softmax on one GPU (Figure~\ref{fig:search}).

% Cards 06 and 08.
\textbf{Memory allocation and recomputation.} Lamprou et al.~\citep{lamprou} identify tensors that can share storage for a given graph and execution streams.
MONeT jointly chooses which activations to save and how to implement each operator~\citep{monet}.
ENIGMA traces each value to its consumers before deciding what to store. If every consumer of $T$ tests only $T>0$, the graph can retain one bit per entry. It can also recompute a value in several branches so that none has to wait for a shared copy.

\textbf{Memory traffic.} Online softmax~\citep{online} computes the normalizer in one pass. FlashAttention~\citep{flash} tiles attention and recomputes probabilities during the backward pass. ENIGMA asks whether two uses of a coefficient should share its computation. In Figure~\ref{fig:shared-matrix}, Wan saves a transpose for reuse. Qwen3 recomputes entries from the inputs and saved row statistics.

% Cards 02, 04 and 05. Section 2.1 links to the square-root example here.
\textbf{Numerical accuracy.} Herbie rewrites expressions to reduce floating-point error~\citep{herbie}. Pherbie also varies precision~\citep{pherbie}. Nguyen et al.~\citep{llmstable} test whether LLMs can detect and repair unstable expressions. DeepSeek-V3 promotes partial sums of FP8 products to FP32~\citep{deepseek}. ENIGMA traces rounding errors across operator boundaries to the updated state. Even at fixed precision, extra arithmetic can preserve information. For $A=10^8$ and $B=A+8$, both FP32 square roots round to 10,000. Rewriting $\sqrt B-\sqrt A$ as $(B-A)/(\sqrt B+\sqrt A)$ preserves the difference in the numerator.

\textbf{Averaging.}
Liptaj averages results from slightly perturbed inputs to reduce round-off error under symmetry assumptions~\citep{liptaj}.
We keep the input fixed and average two equivalent FP32 graphs. In the \hyperref[sec:s05]{cubic example}, the errors cancel for one set of coefficients and persist for another.

% Cards 09 and 10. Separate the proposed search from the bounded tests.
\textbf{Search with language models.} AlphaEvolve uses feedback from automated evaluators to evolve programs~\citep{alphaevolve}.
Astra coordinates specialized agents to rewrite, test and profile individual GPU kernels~\citep{astra}.
ENIGMA searches over complete updates. Even assigning memory offsets for a fixed parallel graph is NP-hard~\citep{lamprou}. Our \hyperref[sec:claims]{ten claims} guide the LLM to explore rewrites that initially enlarge the graph. Adding an intermediate can enable a later cancellation. Duplicating a sum can shorten a dependency chain. The LLM can also recombine parts of slower trials and test the resulting update. Appendix~\ref{app:comparison} compares strategies on one GPU.
\par\endgroup

\clearpage
\section{Discussion and Limitations}\label{sec:discussion}
\begingroup
\setlength{\parskip}{2pt plus .25pt minus .4pt}
\principlesubsection{What the experiments show}\label{sec:discussion-results}

% DiT-S/2 in Appendix G, numerical checks in Section 3 and agent attribution in Appendix H.
\phantomsection\label{sec:discussion-cost}%
\textbf{Graph size.} Adding 109 nodes sped up \hyperref[example:dit-more]{DiT-S/2} in all 15 pairs (14.367 to 14.078\,ms).

\phantomsection\label{sec:discussion-accuracy}%
\textbf{Numerical agreement.} At $2048^2$, DINOv2 \hyperref[code:dinov2:Strict]{\textit{Strict}} matched deterministic execution bitwise, yet \hyperref[code:dinov2:Mixed]{\textit{Mixed}} had lower weight RMSE against FP64. At $512^2$, $C$ had lower RMSE than \textit{Mixed}.

\phantomsection\label{sec:discussion-search}%
\textbf{Agent contribution.} The agent grouped \hyperref[app:extra]{Transformer AdamW updates} by shape. We grouped \hyperref[example:momentum]{MobileNetV2 updates} by hand. The searches in Appendix~\ref{app:comparison} used a fixed set of operations.

% Section 3.1 defines the timing window. The inequality is a break-even condition.
\principlesubsection{Limits of the evidence}\label{sec:limitations}
Our short main runs on one RTX A6000 cannot establish convergence or downstream accuracy. Shape, compiler and host memory affect performance. We check equivalence case by case and cannot guarantee optimality. Timings exclude search and compilation. An extra cost $K$ pays off over $N$ steps only if \mbox{$N(T_C-T_R)>K$}, where $T_C$ and $T_R$ are mean compiled baseline and rewrite times.

% A constructive factorization for linear heads in exact arithmetic.
\principlesubsection{Can we refold a rewritten graph into a different training pipeline?}\label{sec:discussion-inverse}
\setlength{\parskip}{1.5pt plus .25pt minus .5pt}
\setlength{\intextsep}{3pt}
\setlength{\abovecaptionskip}{2pt}
  \begin{figure}[!ht]
    \centering
    \resizebox{1\linewidth}{!}{% Use Figure 1's stage boxes and operator DAGs. Read transformations across,
% dependencies down. The common momentum decay and final subtraction are shared.
\begin{tikzpicture}[comparison,text=black,inner sep=0pt,
  heading/.style={font=\fine\bfseries,text=black},
  stage/.style={cell,minimum width=101pt,inner xsep=1pt,text=black},
  op/.style={circle,draw=FlowLine,fill=white,line width=.85pt,minimum size=13pt,
             inner sep=0pt,text=black},
  arg/.style={inner sep=1pt,font=\fine,text=black},
  transform/.style={dependency,draw=FlowAccent,line width=1pt}]
\xy{170}
% Each arrow transforms a whole program, not the output of one step.
\node at (50.5,151) {$(f,\ell,\mathrm{Opt})$};
\node at (170,151) {$\mathcal G(N,E)$};
\node at (290,151) {$\mathcal G'(N',E')$};
\node at (409.5,151) {$(f',\ell',\mathrm{Opt}')$};
\foreach \x/\labeltext in {111/{(a) Unfolding},230/{(b) Rewriting},349/{(c) Refolding}}{
  \node[heading] at (\x,163) {\labeltext};
  \draw[transform] (\x-32,151)--(\x+32,151);
  \draw[hairline] (\x,137)--(\x,21);}
\draw[separator] (0,142)--(460,142);
% The coupling moves from the readout A to the optimizer C.
\foreach \x/\id in {50.5/L,409.5/R}
  \node[arg] (in\id) at (\x,132) {$(\theta_W,m,\mathbf X,\mathbf Y)$};
\node[stage,focus] (fL) at (50.5,113) {$\hat{\mathbf Y}=\mathbf X\theta_W\mathbf A$};
\node[stage] (lossL) at (50.5,86.5) {$\ell=\frac12\|\hat{\mathbf Y}-\mathbf Y\|_F^2$};
\node[stage] (gradL) at (50.5,60) {$g=\nabla_{\theta_W}\ell$};
\node[stage] (optL) at (50.5,33.5) {$m\gets\alpha m+g$};
\node[stage] (fR) at (409.5,113) {$\hat{\mathbf Y}'=\mathbf X\theta_W$};
\node[stage] (lossR) at (409.5,86.5) {$\ell'\!=\!\frac12\|\hat{\mathbf Y}'-\mathbf Y\mathbf A^{-1}\|_F^2$};
\node[stage] (gradR) at (409.5,60) {$g'=\nabla_{\theta_W}\ell'$};
\node[stage,focus] (optR) at (409.5,33.5) {$m\gets\alpha m+g'\mathbf C$};
\foreach \id in {L,R}{
  \foreach \i/\j in {in/f,f/loss,loss/grad,grad/opt}
    \draw[dependency] (\i\id)--(\j\id);}

% G computes X^T ((X theta_W)A - Y) A^T before adding alpha m.
\node[arg] (wx) at (165,131) {$\mathbf X,\theta_W$};
\foreach \n/\y/\sign in {p/114/\times,y/95/\times,r/76/-,s/57/\times,g/38/\times}
  \node[op] (l\n) at (165,\y) {$\sign$};
\node[op] (lm) at (178,23) {$+$};
\foreach \i/\j in {wx/lp,lp/ly,ly/lr,lr/ls,ls/lg,lg/lm}
  \draw[dependency] (\i)--(\j);
\foreach \x/\y/\a/\toid in {204/114/\mathbf A/ly,204/95/\mathbf Y/lr,
  129/76/\mathbf X^\top/ls,204/57/\mathbf A^\top/lg,208/38/\alpha m/lm}{
  \node[arg] (arg\toid) at (\x,\y) {$\a$};
  \draw[dependency] (arg\toid)--(\toid);}

% G' computes (alpha m + (X^T X)(theta_W C)) - (X^T Y)A^T.
\foreach \x/\id/\args in {250/h/{\mathbf X^\top,\mathbf X},
  286/c/{\theta_W,\mathbf C},322/b/{\mathbf X^\top,\mathbf Y}}{
  \node[arg] (src\id) at (\x,131) {$\args$};
  \node[op] (r\id) at (\x,109) {$\times$};
  \draw[dependency] (src\id)--(r\id);}
\node[arg] (at) at (337,84) {$\mathbf A^\top$};
\node[op] (ra) at (317,67) {$\times$};
\node[op] (ru) at (268,75) {$\times$};
\node[arg] (rmom) at (245,62) {$\alpha m$};
\node[op] (rv) at (268,46) {$+$};
\node[op] (rm) at (290,23) {$-$};
\foreach \i/\j in {rc/ru,rh/ru,rb/ra,at/ra,ru/rv,rmom/rv,rv/rm,ra/rm}
  \draw[dependency] (\i)--(\j);

\fill[FlowPaper] (0,0) rectangle (460,10);
\foreach \i in {optL,lm,rm,optR} \draw[dependency] (\i.south)--(\i.south |- 0,10);
\node[heading] at (230,5) {$\theta_W\gets\theta_W-\epsilon m$\qquad Same next state $(\theta_W,m)$};
\end{tikzpicture}%
\unskip}
    \caption{\textbf{One update, two training pipelines.} Mixing moves from predictions to gradients.}\label{fig:refolding}
  \end{figure}
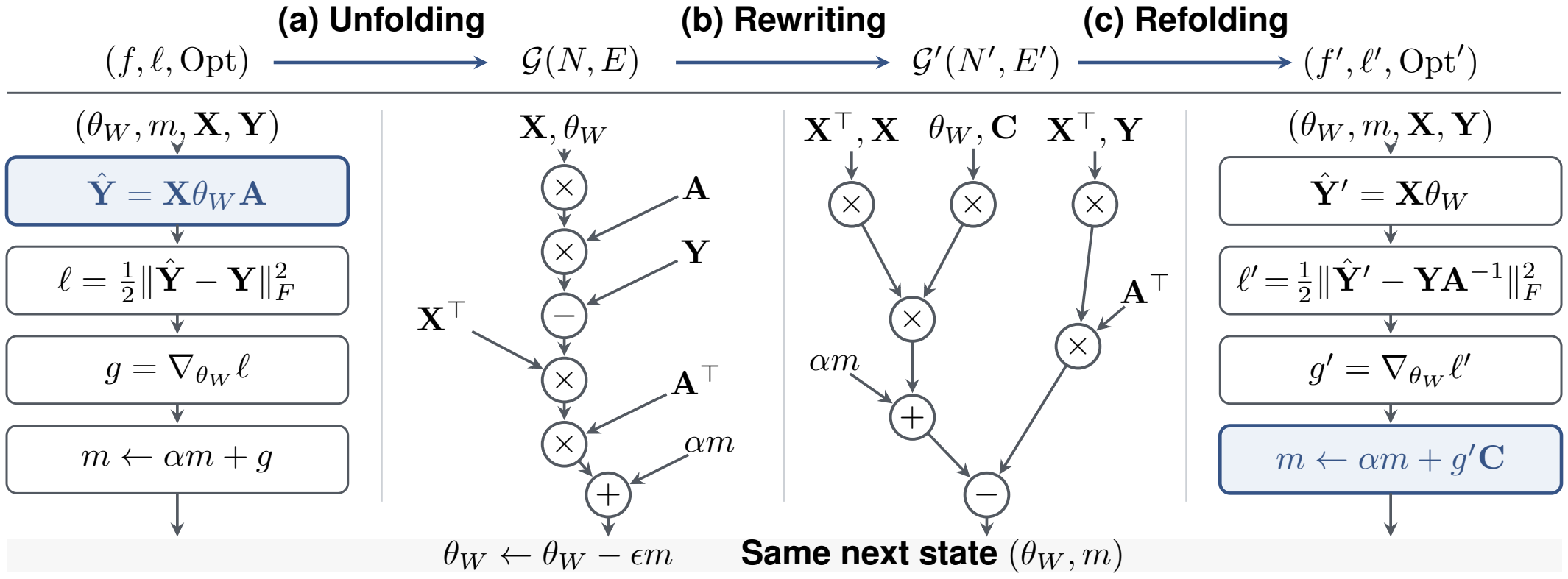

% The two expressions in each row use the same batch and incoming state.
\vspace{2pt}Let $\mathbf X\theta_W=[\mathbf p,\mathbf d]$ give position and displacement, with target positions $\mathbf Y=[\mathbf y_1,\mathbf y_2]$.
\par\vspace{1pt}
\begingroup
\setlength{\tabcolsep}{3pt}
\renewcommand{\arraystretch}{1.34}
\newcommand{\foldlabel}[1]{\textsf{\small\textbf{#1}}}
\newcommand{\foldrule}{\noalign{\color{Rule}\hrule height .55pt}}
\noindent\makebox[\linewidth][c]{%
\begin{tabular*}{\linewidth}{@{\extracolsep{\fill}}lll@{\hspace{12pt}}}
\noalign{\hrule height .45pt}
 & \foldlabel{Original} & \foldlabel{Refolded}\\
\foldrule
\foldlabel{Model} &
  $f_{\theta_W}(\mathbf X)=[\mathbf p,\,\mathbf p+\mathbf d]$ &
  $f'_{\theta_W}(\mathbf X)=[\mathbf p,\,\mathbf d]$\\
\foldlabel{Loss} &
  $\ell=\tfrac12\|\hat{\mathbf Y}-[\mathbf y_1,\mathbf y_2]\|_F^2$ &
  $\ell'=\tfrac12\|\hat{\mathbf Y}'-[\mathbf y_1,\mathbf y_2-\mathbf y_1]\|_F^2$\\
\foldlabel{Optimizer} &
  $\mathrm{Opt}=\mathrm{Momentum}(\theta_W,m,g)$ &
  $\mathrm{Opt}'=\mathrm{Momentum}(\theta_W,m,g'\mathbf C)$\\
\noalign{\hrule height .45pt}
\end{tabular*}}\par\endgroup
\vspace{3pt}For $\mathbf A=\bigl[\begin{smallmatrix}1&1\\0&1\end{smallmatrix}\bigr]$ and $\mathbf C=\mathbf A\mathbf A^\top=\bigl[\begin{smallmatrix}2&1\\1&1\end{smallmatrix}\bigr]$, $g'\mathbf C=g$, so the two updates agree in exact arithmetic.

\vspace{1pt}\textbf{Conjecture.} Refolding could reveal new architectures, losses and optimizers.
\par\endgroup

% Section 1, web claims 01, 08--10, DiT G.2 and Qwen3 B.2.
\section{Conclusion}\label{sec:conclusion}
Part of the cost of training a model comes from how we express its update. Even with the model, loss, optimizer and batch fixed, many non-isomorphic graphs can implement the same state transition. They differ in which intermediate results occupy memory and which operations must wait.

Consider a weight gradient. In our \hyperref[fig:storage]{DiT update}, AdamW can use each tile as soon as its sum is complete. In \hyperref[sec:qwen3-clip]{Qwen3-8B full tuning}, clipping first requires a norm across tensors. For a wide matrix, we compute its contribution to that norm, discard the matrix and reconstruct it from the original factors once the clipping coefficient is available. The key question is what each consumer needs and when it can use it.

Our ten claims guide language models to ask such questions about the expanded update. Across six model families, step time, peak memory and numerical error sometimes moved in different directions. A practical search must verify the next state, then find the fastest graph that meets the memory and accuracy requirements on the target hardware.

\clearpage
\phantomsection\label{sec:refs}
% Titles link directly to the article or proceedings entry.
\begingroup
\small
\newcommand{\source}[5]{\bibitem{#1}#2. \href{#3}{#4}. #5.}
\pdfbookmark[1]{References}{references}

\endgroup

\clearpage
\appendix
% Standalone sources. Black passages and the original TikZ panels come from
% paper/latex/{experiments,figures}, web/strategies.js and the original manuscript.
\begingroup
\setlength{\parskip}{4pt plus .07fill minus .6pt}
\setlength{\abovedisplayskip}{5pt plus 1pt minus 2pt}
\setlength{\belowdisplayskip}{5pt plus 1pt minus 2pt}
\newcommand{\appmodel}[2]{\par\section{#2}\label{app:#1}}
\newcommand{\atitle}[1]{\subsection{#1}}
\newcommand{\aname}[1]{\phantomsection\label{code:#1}}
\newcommand{\pxhead}[1]{\par\addvspace{5pt plus 1pt}\noindent\textbf{#1}\par\nobreak}
\newcommand{\ah}[1]{\pxhead{#1}}
\newcommand{\anote}[1]{\par{#1\par}}
\newcommand{\examplehead}[2]{\phantomsection\label{example:#1}\textbf{#2.}}
\newcommand{\apfig}[3]{%
  \par\addvspace{6pt plus 1pt}\noindent
  \begin{minipage}{\linewidth}
  \refstepcounter{figure}\label{fig:#2}%
  \centering
  \resizebox{\linewidth}{!}{\IfFileExists{appendices/figures/#1.tex}%
    {\input{appendices/figures/#1}\unskip}{\input{figures/#1}\unskip}}\par
  \vspace{3pt}%
  \raggedright\small\textbf{Figure \thefigure.} #3\par
  \end{minipage}\par}
\newcommand{\pxscheme}[2]{\apfig{#1}{ap-#1}{#2}}
% A common two-row, three-stage comparison for the supplemental diagrams.
\newcommand{\aprow}[6]{%
  \node[tag,text=black] at (0,#1) {#3};
  \node[#2,text=black,font=\micro,minimum width=111pt,minimum height=33pt] (a) at (127,#1) {#4};
  \node[#2,text=black,font=\micro,minimum width=111pt,minimum height=33pt] (b) at (262,#1) {#5};
  \node[#2,text=black,font=\micro,minimum width=111pt,minimum height=33pt] (c) at (399,#1) {#6};
  \draw[edge] (a)--(b);\draw[edge] (b)--(c);}
% Static snapshot of ENIGMA matrix.csv in release order. All links are Hub
% file-browser URLs, with no build dependency on the experiment directories.
% SHA-256: ddf49dc651b04b8828227657bc951677c5d5fb8280e3e754e41bf386cfaa8fcd
\begingroup
\section{Hugging Face Cases}\label{app:guide}
\setlength{\parskip}{0pt}
\newcommand{\hfroot}{https://huggingface.co/UniversalAlgorithmic/ENIGMA}
\newcommand{\hfdoc}[2]{\href{\hfroot/blob/main/#1}{\textcolor{Teal}{\textbf{#2}}}}
\newcommand{\hfprogram}[3]{\href{\hfroot/blob/main/cases/#1/#2.py}{\textcolor{Teal}{\makebox[14pt]{\bfseries #3}}}}
\newcommand{\hfid}[1]{\texttt{#1}}
\newcommand{\hffeatured}[1]{\textbf{#1}}
% A vector link symbol and two-tone badges. No network or external images.
\definecolor{BadgeInk}{HTML}{394450}
\definecolor{BadgeGold}{HTML}{F1CB61}
\definecolor{BadgePale}{HTML}{F3E6BE}
\newcommand{\chainmark}[3]{%
  \begin{scope}[shift={(#1,#2)},scale=#3,rotate=38]
    \draw[white,rounded corners=1.6pt,line cap=round,line width=.83pt]
      (-.6,1.7)--(-4.7,1.7)--(-4.7,-1.7)--(-.6,-1.7)
      (.6,1.7)--(4.7,1.7)--(4.7,-1.7)--(.6,-1.7)
      (-2,0)--(2,0);
  \end{scope}}
\newcommand{\hfmodelbadge}[2]{%
  \href{\hfroot/blob/main/results/#1/README.md}{%
    \begin{tikzpicture}[x=1pt,y=1pt,baseline=4pt,inner sep=0pt,outer sep=0pt]
      \clip[rounded corners=2pt] (0,0) rectangle (153,14);
      \fill[BadgeInk] (0,0) rectangle (77,14);
      \fill[BadgeGold] (77,0) rectangle (153,14);
      \chainmark{9}{7}{1}
      \node[text=white,font=\sffamily\bfseries\small] at (45,7) {Hugging Face};
      \node[text=Navy,font=\sffamily\bfseries\small] at (115,7) {#2};
    \end{tikzpicture}}}
\newcommand{\hfcasebadge}[2]{%
  \href{\hfroot/tree/main/cases/#2}{%
    \begin{tikzpicture}[x=1pt,y=1pt,baseline=1.8pt,inner sep=0pt,outer sep=0pt]
      \clip[rounded corners=1.3pt] (0,0) rectangle (104,9);
      \fill[BadgeInk!86] (0,0) rectangle (11,9);
      \fill[BadgePale] (11,0) rectangle (104,9);
      \draw[white,line width=.72pt,line cap=round,line join=round]
        (3.4,2.4)--(7.6,6.6) (3.9,6.6)--(7.6,6.6)--(7.6,2.9);
      \node[anchor=west,text=Navy] at (14,4.5) {#1{#2}};
    \end{tikzpicture}}}
% Do not extend a clickable area into the row above or below.
\pdflinkmargin=0pt
\newcommand{\hfrow}[5]{%
  \hfcasebadge{#1}{#2} &
  #3 & #4 &
  \hfprogram{#2}{baseline_eager}{E}\hspace{3pt}%
  \hfprogram{#2}{baseline_compiled}{C}\hspace{3pt}%
  \hfprogram{#2}{compiled_rewrite}{R} & #5\\}
\newcommand{\hfgroup}[3]{%
  \noalign{\vskip 1pt{\color{FlowRule}\hrule height .4pt}\vskip 1pt
    \hbox to \linewidth{\hfmodelbadge{#1}{#2}%
    \hfil#3}\vskip 1pt}}
\newcommand{\hfhead}{%
  \noalign{\color{Teal}\hrule height .75pt\vskip 1pt}
  \makebox[104pt][l]{\textbf{Case ID}} & \makebox[87pt]{\textbf{Input}} & \textbf{Batch} & \textbf{Programs} & \textbf{C/R}\\}
\newcommand{\hfend}{\noalign{\vskip 2pt\color{Teal}\hrule height .65pt}}
\newenvironment{hflist}[1]{%
  \par\vspace{5pt}\noindent\begingroup\small\sffamily%
  \setlength{\tabcolsep}{2pt}\renewcommand{\arraystretch}{#1}%
  \begin{tabular*}{\linewidth}{@{\extracolsep{\fill}}lcccr@{}}\hfhead
}{\end{tabular*}\endgroup\par}
% Keep both legends on fixed lines. The link labels and text use the table edges.
\newcommand{\hfnav}[2]{%
  \par\noindent\makebox[\linewidth][l]{\sffamily\small #1\hfill#2}\par
  \vspace{3pt}}
\newcommand{\hfkey}{%
  \noindent Select a case ID to open its folder. Bold IDs mark the nine cases in Table~\ref{tab:featured}.\par
  \vspace{2pt}
  \noindent\makebox[\linewidth][l]{\small\sffamily%
    \textbf{E}\enspace Eager baseline\hfill
    \textbf{C}\enspace Compiled baseline\hfill
    \textbf{R}\enspace Compiled rewrite\hfill
    \textbf{C/R}\enspace Step speedup}\par}
\newcommand{\hfnote}[1]{%
  \par\addvspace{3pt}\noindent{\small#1\par}}
\hfnav{\hfdoc{GUIDE.md}{Setup guide}\quad\hfdoc{matrix.csv}{Full results}\quad\hfdoc{VALIDATION.md}{Validation}}{85 cases on one RTX A6000}
\hfkey
\begin{hflist}{.93}
\hfgroup{qwen3-8b}{Qwen3-8B}{Full tuning and LoRA $\cdot$ tokens in step 1 $\to$ step 2}
\hfrow{\hfid}{qwen3-full-A}{1,038 $\to$ 791}{16}{$1.087\times$}
\hfrow{\hfid}{qwen3-full-T}{795 $\to$ 795}{16}{$3.883\times$}
\hfrow{\hffeatured}{qwen3-full-B}{795 $\to$ 1,142}{16}{$3.290\times$}
\hfrow{\hfid}{qwen3-full-M}{13,058 $\to$ 18,677}{16}{$1.864\times$}
\hfrow{\hffeatured}{qwen3-full-L}{22,140 $\to$ 29,037}{16}{$1.968\times$}
\hfrow{\hffeatured}{qwen3-lora-R}{699 $\to$ 699}{16}{$5.345\times$}
\hfrow{\hfid}{qwen3-lora-A}{1,038 $\to$ 791}{16}{$1.398\times$}
\hfrow{\hfid}{qwen3-lora-T}{795 $\to$ 795}{16}{$5.192\times$}
\hfrow{\hfid}{qwen3-lora-B}{795 $\to$ 1,142}{16}{$1.451\times$}
\hfrow{\hfid}{qwen3-lora-D}{2,477 $\to$ 2,477}{16}{$3.374\times$}
\hfrow{\hfid}{qwen3-lora-M}{13,058 $\to$ 18,677}{16}{$1.298\times$}
\hfgroup{dinov2}{DINOv2-B/14}{Strict and mixed precision $\cdot$ crop size in pixels}
\hfrow{\hfid}{dinov2-strict-512}{512$^2$}{2}{$2.151\times$}
\hfrow{\hfid}{dinov2-strict-1024}{1024$^2$}{2}{$1.534\times$}
\hfrow{\hfid}{dinov2-strict-1536}{1536$^2$}{2}{$2.203\times$}
\hfrow{\hffeatured}{dinov2-strict-2048}{2048$^2$}{2}{$2.235\times$}
\hfrow{\hfid}{dinov2-strict-2560}{2560$^2$}{2}{$2.269\times$}
\hfrow{\hfid}{dinov2-mixed-512}{512$^2$}{2}{$2.791\times$}
\hfrow{\hfid}{dinov2-mixed-1024}{1024$^2$}{2}{$3.041\times$}
\hfrow{\hfid}{dinov2-mixed-1536}{1536$^2$}{2}{$3.905\times$}
\hfrow{\hffeatured}{dinov2-mixed-2048}{2048$^2$}{2}{$4.279\times$}
\hfrow{\hfid}{dinov2-mixed-2560}{2560$^2$}{2}{$4.719\times$}
\hfgroup{sam3}{SAM 3}{Single-frame segmentation and detection}
\hfrow{\hffeatured}{sam3-masks}{1008$^2$}{1}{$1.896\times$}
\hfrow{\hfid}{sam3-boxes}{1008$^2$}{1}{$1.595\times$}
\hfgroup{wan}{Wan2.1-1.3B}{Frames $\times$ height $\times$ width}
\hfrow{\hfid}{wan-17f-b1}{17$\times$480$\times$832}{1}{$1.072\times$}
\hfrow{\hfid}{wan-33f-b1}{33$\times$480$\times$832}{1}{$1.108\times$}
\hfrow{\hfid}{wan-49f-b1}{49$\times$480$\times$832}{1}{$1.488\times$}
\hfrow{\hffeatured}{wan-49f-b2}{49$\times$480$\times$832}{2}{$1.619\times$}
\hfrow{\hfid}{wan-49f-b4}{49$\times$480$\times$832}{4}{$1.681\times$}
\hfrow{\hfid}{wan-49f-b7}{49$\times$480$\times$832}{7}{$1.418\times$}
\hfrow{\hfid}{wan-49f-b8}{49$\times$480$\times$832}{8}{$1.718\times$}
\hfrow{\hfid}{wan-49f-b10}{49$\times$480$\times$832}{10}{$1.438\times$}
\hfrow{\hfid}{wan-49f-b12}{49$\times$480$\times$832}{12}{---}
\hfrow{\hfid}{wan-49f-b17}{49$\times$480$\times$832}{17}{---}
\hfgroup{smolvla}{SmolVLA}{Three fresh camera views per example}
\hfrow{\hfid}{smolvla-b1}{3$\times$256$^2$ $\to$ 512$^2$}{1}{$2.738\times$}
\hfrow{\hfid}{smolvla-b2}{3$\times$256$^2$ $\to$ 512$^2$}{2}{$2.057\times$}
\hfrow{\hfid}{smolvla-b4}{3$\times$256$^2$ $\to$ 512$^2$}{4}{$1.474\times$}
\hfrow{\hfid}{smolvla-b8}{3$\times$256$^2$ $\to$ 512$^2$}{8}{$1.084\times$}
\hfrow{\hfid}{smolvla-b16}{3$\times$256$^2$ $\to$ 512$^2$}{16}{$1.349\times$}
\hfrow{\hfid}{smolvla-b32}{3$\times$256$^2$ $\to$ 512$^2$}{32}{$1.454\times$}
\hfrow{\hfid}{smolvla-b48}{3$\times$256$^2$ $\to$ 512$^2$}{48}{$1.478\times$}
\hfrow{\hfid}{smolvla-b64}{3$\times$256$^2$ $\to$ 512$^2$}{64}{$1.800\times$}
\hfrow{\hfid}{smolvla-b80}{3$\times$256$^2$ $\to$ 512$^2$}{80}{$1.492\times$}
\hfrow{\hfid}{smolvla-b96}{3$\times$256$^2$ $\to$ 512$^2$}{96}{$1.800\times$}
\hfrow{\hfid}{smolvla-b128}{3$\times$256$^2$ $\to$ 512$^2$}{128}{$1.804\times$}
\hfrow{\hffeatured}{smolvla-b144}{3$\times$256$^2$ $\to$ 512$^2$}{144}{$1.789\times$}
\hfend\end{hflist}
\hfnote{A dash in the C/R column means the compiled baseline ran out of GPU memory.}
\clearpage
\noindent{\large\bfseries Hugging Face Cases \normalfont\normalsize (continued)}\par\vspace{5pt}
\hfnav{\hfdoc{results/dit/README.md}{DiT model page}\quad\hfdoc{results/dit/validation.json}{Validation records}}{DiT \enspace 40 configurations}
\hfkey
\begin{hflist}{1.08}
\hfgroup{dit}{DiT-XL/2}{Image size in pixels $\cdot$ 12 configurations}
\hfrow{\hfid}{dit-XL-bf16-256-b1}{256$^2$}{1}{$1.392\times$}
\hfrow{\hffeatured}{dit-XL-bf16-256-b2}{256$^2$}{2}{$1.558\times$}
\hfrow{\hfid}{dit-XL-bf16-256-b4}{256$^2$}{4}{$1.202\times$}
\hfrow{\hfid}{dit-XL-bf16-256-b8}{256$^2$}{8}{$1.045\times$}
\hfrow{\hfid}{dit-XL-fp32-256-b1}{256$^2$}{1}{$1.187\times$}
\hfrow{\hfid}{dit-XL-fp32-256-b2}{256$^2$}{2}{$1.145\times$}
\hfrow{\hfid}{dit-XL-fp32-256-b4}{256$^2$}{4}{$1.097\times$}
\hfrow{\hfid}{dit-XL-fp32-256-b8}{256$^2$}{8}{$1.005\times$}
\hfrow{\hfid}{dit-XL-bf16-512-b1}{512$^2$}{1}{$1.196\times$}
\hfrow{\hfid}{dit-XL-bf16-512-b2}{512$^2$}{2}{$1.054\times$}
\hfrow{\hfid}{dit-XL-fp32-512-b1}{512$^2$}{1}{$1.070\times$}
\hfrow{\hfid}{dit-XL-fp32-512-b2}{512$^2$}{2}{$1.001\times$}
\hfgroup{dit}{DiT-L/2}{Image size in pixels $\cdot$ 8 configurations}
\hfrow{\hfid}{dit-L-bf16-256-b1}{256$^2$}{1}{$1.408\times$}
\hfrow{\hfid}{dit-L-bf16-256-b2}{256$^2$}{2}{$1.308\times$}
\hfrow{\hfid}{dit-L-bf16-256-b4}{256$^2$}{4}{$1.197\times$}
\hfrow{\hfid}{dit-L-bf16-256-b8}{256$^2$}{8}{$1.059\times$}
\hfrow{\hfid}{dit-L-fp32-256-b1}{256$^2$}{1}{$1.217\times$}
\hfrow{\hfid}{dit-L-fp32-256-b2}{256$^2$}{2}{$1.181\times$}
\hfrow{\hfid}{dit-L-fp32-256-b4}{256$^2$}{4}{$1.114\times$}
\hfrow{\hfid}{dit-L-fp32-256-b8}{256$^2$}{8}{$1.024\times$}
\hfgroup{dit}{DiT-B/2}{Image size in pixels $\cdot$ 12 configurations}
\hfrow{\hfid}{dit-B-bf16-256-b1}{256$^2$}{1}{$1.485\times$}
\hfrow{\hfid}{dit-B-bf16-256-b2}{256$^2$}{2}{$1.279\times$}
\hfrow{\hfid}{dit-B-bf16-256-b4}{256$^2$}{4}{$1.179\times$}
\hfrow{\hfid}{dit-B-bf16-256-b8}{256$^2$}{8}{$1.030\times$}
\hfrow{\hfid}{dit-B-fp32-256-b1}{256$^2$}{1}{$1.146\times$}
\hfrow{\hfid}{dit-B-fp32-256-b2}{256$^2$}{2}{$1.142\times$}
\hfrow{\hfid}{dit-B-fp32-256-b4}{256$^2$}{4}{$1.106\times$}
\hfrow{\hfid}{dit-B-fp32-256-b8}{256$^2$}{8}{$1.039\times$}
\hfrow{\hfid}{dit-B-bf16-512-b1}{512$^2$}{1}{$1.169\times$}
\hfrow{\hfid}{dit-B-bf16-512-b2}{512$^2$}{2}{$1.042\times$}
\hfrow{\hfid}{dit-B-fp32-512-b1}{512$^2$}{1}{$1.078\times$}
\hfrow{\hfid}{dit-B-fp32-512-b2}{512$^2$}{2}{$1.032\times$}
\hfgroup{dit}{DiT-S/2}{Image size in pixels $\cdot$ 8 configurations}
\hfrow{\hfid}{dit-S-bf16-256-b1}{256$^2$}{1}{$1.697\times$}
\hfrow{\hfid}{dit-S-bf16-256-b2}{256$^2$}{2}{$1.509\times$}
\hfrow{\hfid}{dit-S-bf16-256-b4}{256$^2$}{4}{$1.563\times$}
\hfrow{\hfid}{dit-S-bf16-256-b8}{256$^2$}{8}{$1.115\times$}
\hfrow{\hfid}{dit-S-fp32-256-b1}{256$^2$}{1}{$1.316\times$}
\hfrow{\hfid}{dit-S-fp32-256-b2}{256$^2$}{2}{$1.230\times$}
\hfrow{\hfid}{dit-S-fp32-256-b4}{256$^2$}{4}{$1.131\times$}
\hfrow{\hfid}{dit-S-fp32-256-b8}{256$^2$}{8}{$1.101\times$}
\hfend\end{hflist}
\hfnote{BF16 denotes autocast. DiT weights and both AdamW moments remain in FP32.}
\vspace{4pt}
\noindent{\small\textbf{Example.} Run this command from the repository root with a new output directory.}\par
\vspace{2pt}
\noindent{\small\texttt{python -B reproduce.py dit-XL-bf16-256-b2 -{}-out runs/dit-XL-bf16-256-b2}}\par
\clearpage
\endgroup

\raggedbottom
\clubpenalty=10000
\widowpenalty=10000
\predisplaypenalty=10000
\postdisplaypenalty=2300
\setlength{\parskip}{4pt plus 1pt minus .6pt}
% ENIGMA qwen3-full-{A,B,T,M,L}, qwen3-lora-{A,B,T,M,R,D}.
% p1-lattice/{long,bridge,fold,selector}, p1-memory/{residual,offload}, p1-stream.
\appmodel{qwen3}{Qwen3-8B}
\atitle{Full tuning. Rebuild the gradient after clipping}\label{sec:qwen3-clip}
\anote{The \href{https://qwen.readthedocs.io/en/stable/training/ms_swift.html}{MS-SWIFT objective} averages over $N$ valid labels in 16 sequences. Sequence $b$ contributes $n_b$ labels. At each valid position form $h=-(n_b/N)/n_b$ and send $h(\mathbf1_{r=y}-p_r)$ directly to logit $r$. This skips the dense log-probability derivative while retaining the full vocabulary softmax.}
\anote{For a selected wide weight on long inputs, let $Y_b=X_bW^\top$. Keep the 16 pairs $(D_b,X_b)$ with $D_b=\bar Y_b$ until the global clip is known. Let $R$ round to BF16. Round each product and each running sum in sequence order in both passes.}
{\[
 G_0=0,\quad G_b=R\!\left(G_{b-1}+R(D_b^\top X_b)\right),\qquad
 c=\min\!\left(1,\frac{1}{\sqrt{\sum_\ell\|G_{16}^{(\ell)}\|_F^2}+10^{-6}}\right).
\]}
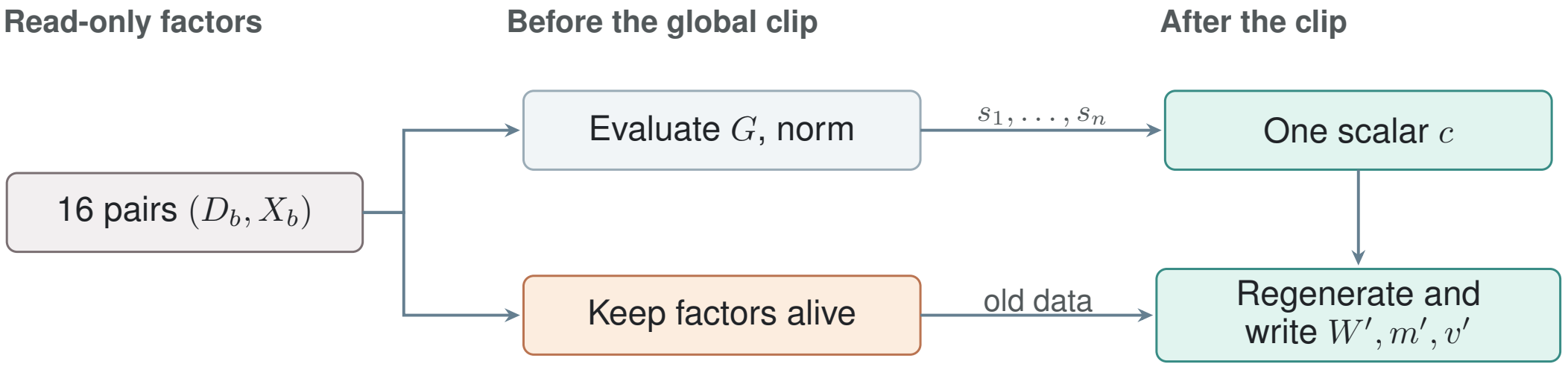
\apfig{commit}{ap-commit}{The first pass releases the matrix after recording its norm. The second regenerates tiles from the same inputs and sends $R(cG_{16})$ directly to AdamW.}
\anote{For $g=R(cG_{16})$, update $m'=R(m+.1(g-m))$ and $v'=R(R(.95v)+.05g^2)$ before bias correction and decay. All 399 tensors share $c$.}
\anote{For the input embeddings, compute the full norm before gathering rows. Update every row seen so far. Rows absent from this batch can still have nonzero moments. Only never-seen rows with initially zero moments can take decay alone.}
\anote{Two kernels regenerate the causal coefficients in Figure~\ref{fig:shared-matrix} from saved row log normalizers and BF16 outputs. One sums by query for $\bar Q$ and the other by key for $\bar K,\bar V$. Preserve the four-head reduction order for shared keys and values. Neither kernel stores the triangle.}

\atitle{LoRA. Reuse frozen products and propagate their derivatives}
\anote{For a rank-eight adapter with dropout mask $D=\operatorname{diag}(m_i/0.95)$, let $t=Dx$, $a=At$ and $z=Wx+4Ba$. Freezing $W$ removes $\bar W$. Earlier adapters still require $W^\top\delta$, where $\delta=\bar z$. The same mask gives}
{\[
 \bar B=4\delta a^\top,\qquad \bar A=4(B^\top\delta)t^\top,\qquad
 \bar x=W^\top\delta+4DA^\top B^\top\delta .
\]}
\anote{For a residual $y=h+(Wx+4Ba)$, retaining $y$ supplies the next input directly. Where a nonlinearity needs $Wx$, reload that product and evaluate the adapter with the saved mask.}
\anote{\aname{qwen3:Joined}\textbf{Joined} retains the residual outputs of the attention output and down projections on the GPU. \aname{qwen3:Bundle}\textbf{Bundle} also prefetches the query, key, value, gate and up products from pinned memory. \aname{qwen3:All}\textbf{All} stages all seven products. For sequences up to 192 tokens we retain activations directly.}
\anote{On R and D, capture $H=F_\theta(x)$ and $J_\theta F^\top\bar H$ separately by input length. Evaluate the current loss between replays so labels can change. T replays a fixed shape.}

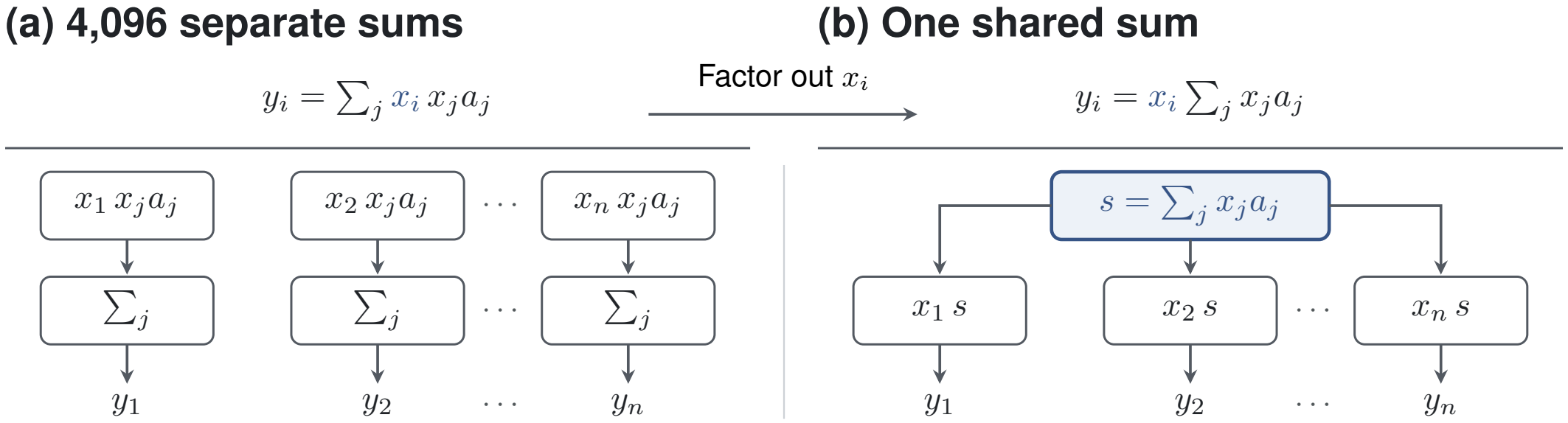
\apfig{rmsnorm}{rmsnorm}{\textbf{Qwen3-8B RMSNorm.} For $f_i=w_i x_i r$, $r=(\epsilon+\|x\|^2/n)^{-1/2}$ and $a_i=w_i\bar f_i$, compute $s=x^\top a$ once per row. All $n=4{,}096$ channels use $\bar x_i=ra_i-r^3 x_i s/n$.}

% p3/{training,sums,precision_mix}, p3-pairs/{replacement,quad,lanes,hoist,fixed1}.
\appmodel{dinov2}{DINOv2-B/14}
\atitle{Accumulate two sums from one score tile}
\anote{For query $q$, stream keys and values in tiles. With fixed shifts $\kappa,\nu$, let $s_j=q(k_j-\kappa)^\top/8$. Start with $(m,D,A)=(-\infty,0,0)$. For each tile $J$, update}
{\[
 \begin{aligned}
 m'&=\max\!\left(m,\max_{j\in J}s_j\right),&
 p_j&=\exp(s_j-m'),\qquad \rho=\exp(m-m'),\\
 D'&=\rho D+\sum_{j\in J}p_j,&
 A'&=\rho A+\sum_{j\in J}p_j(v_j-\nu).
 \end{aligned}
\]}
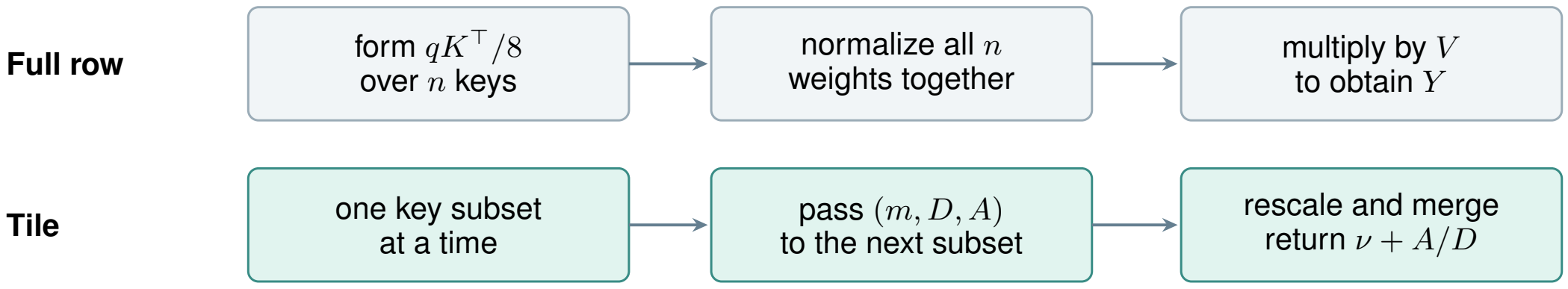
\apfig{pair}{ap-pair}{Each score feeds the normalizer and the weighted sum. The common key shift cancels. Return $A/D+\nu$ after the last tile.}

\aname{dinov2:Strict}
\anote{\textbf{Strict.} At $512^2$ and $1024^2$ keep the original weighted sums. At larger sizes split each FP32 operand into a truncated TF32 high part and a TF32 residual. Accumulate low--high, high--low and high--high in backend order. Within each 64-term block, preserve fragment groups 0, 1--4 and 5--7. Rescale the running numerator before the second contraction. Keep the native projection layout at $1536^2$.}
\aname{dinov2:Mixed}
\anote{\textbf{Mixed.} Store two scaled FP16 components per operand and accumulate in FP32. At the three larger sizes subtract the key and value means and scale $q,k,v$ by 256 and the exponential weights by 16,384 before conversion. At $512^2$ and $1024^2$ scale the residual by 2,048. For $x\simeq h_x+l_x$ and $y\simeq h_y+l_y$, accumulate $h_xh_y+l_xh_y+h_xl_y$.}
\anote{\aname{dinov2:Four}\textbf{Four} restores $l_xl_y$. \aname{dinov2:Offset}\textbf{Offset} also subtracts the means. \aname{dinov2:Center}\textbf{Center} carries a rounding correction between tiles.}

\atitle{Stream the pixel derivative back to the patch grid}
\anote{\aname{dinov2:Last}\textbf{Last.} The \href{https://dl.fbaipublicfiles.com/dinov2/dinov2_vitb14/dinov2_vitb14_ade20k_linear_config.py}{ADE20K head} reads only the fourth encoder map. Run all twelve blocks, return just that map and read slot zero. Compute batch statistics over both images before splitting the loss.}
\anote{\aname{dinov2:Strips}\textbf{Strips.} For patch logits $Z$ and bilinear upsampling $R$ to side $S$, regenerate the 150-class derivatives one strip at a time. Ignored pixels have zero derivative and remain in the divisor.}
{\[
 \bar Z=R^\top\Delta,\qquad
 \Delta_{jc}=\frac{\mathbf1_{y_j\ne255}}{2S^2}
 \left[\operatorname{softmax}(RZ)_{jc}-\mathbf1_{y_j=c}\right].
\]}
\anote{At $1536^2$ and $2048^2$, group pixels by their lower interpolation corner. Split each derivative vertically and then horizontally. Accumulate corners in order $3,2,1,0$, retaining both contributions at a clamped edge. \aname{dinov2:Default}\textbf{Default} compiles the encoder. \aname{dinov2:Extended}\textbf{Extended} also compiles interpolation and cross-entropy.}

% ENIGMA sam3-{masks,boxes}. p4/{basis5,lanes5,pullback5,reconnect,rotate,alphabet,joint}.
\appmodel{sam3}{SAM 3}
\atitle{Select mask rows before the matrix product}
\anote{The \href{https://github.com/facebookresearch/sam3/tree/86ed77094094e5cabb16b0414ec60c5ba9ce0a0f/sam3/train}{SAM 3 matchers} use scores and boxes. Run them first. Offset the second set of 200 queries by 200 and deduplicate the indices across both prompts. Let $S$ select those rows from query coefficients $E$. For pixel features $X$ and $P=WX+u\mathbf1^\top$, form $Z_*=(SE)P$. Remap the matches before interpolation and both mask losses. Repeated matches still add into $G_*=\bar Z_*$.}
{\[
 \bar E=S^\top(G_*P^\top),\qquad
 \bar P=(SE)^\top G_*=(JSE)^\top(JG_*),\qquad J^\top J=I .
\]}
\anote{The first product reduces over pixels, so pack its rows together. The second reduces over queries. To preserve the original reduction order, $J$ maps query $j$ to $32b(j)+(j\bmod 32)$, where $b(j)$ ranks the nonempty groups of 32. Fill unused slots with zeros.}
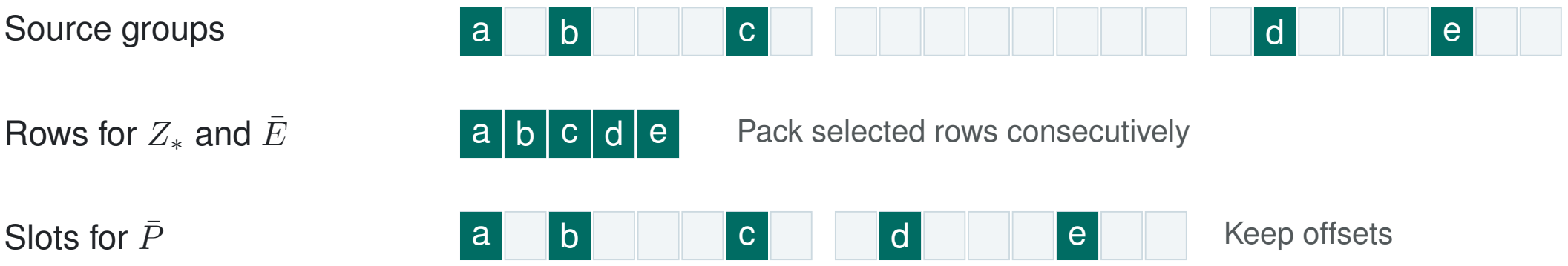
\apfig{lanes}{ap-lanes}{Only $\bar P$ needs the original within-group offsets. The diagram uses eight slots per group. The kernel uses 32.}
\anote{Return $W^\top\bar P$ to the pixel features and add the semantic derivative. Sum $\bar P X^\top$ and $\bar P\mathbf1$ across prompts for the weight and bias. Box-only training skips this mask path.}

\atitle{Reconstruct visual activations on demand}
\anote{\aname{sam3:Balanced}\textbf{Balanced.} A saved-tensor hook retains a narrow input or its residual operands. On the first backward read, recompute the joint projection with the original weights and BF16 casts. Split its 3,072 columns and rotate queries and keys. Release each output after its last use.}
\anote{\aname{sam3:Keep}\textbf{Keep} saves the rotated queries and keys. Copy the strided values into compact storage to release the joint projection buffer.}
\anote{Both paths reconstruct the 4,736-channel preactivation $Z=UL^\top+c$ once from normalized input $U$. For $H=Z\odot\Phi(Z)$, $Y=HR^\top+b$ and $G=\bar Y$, the same $Z$ supplies two derivatives ($\Phi$ and $\phi$ are the normal CDF and density).}
{\[
 \bar R=G^\top H,\qquad
 E_Z=(GR)\odot[\Phi(Z)+Z\odot\phi(Z)],\qquad
 \bar L=E_Z^\top U,\quad \bar U=E_Z L .
\]}
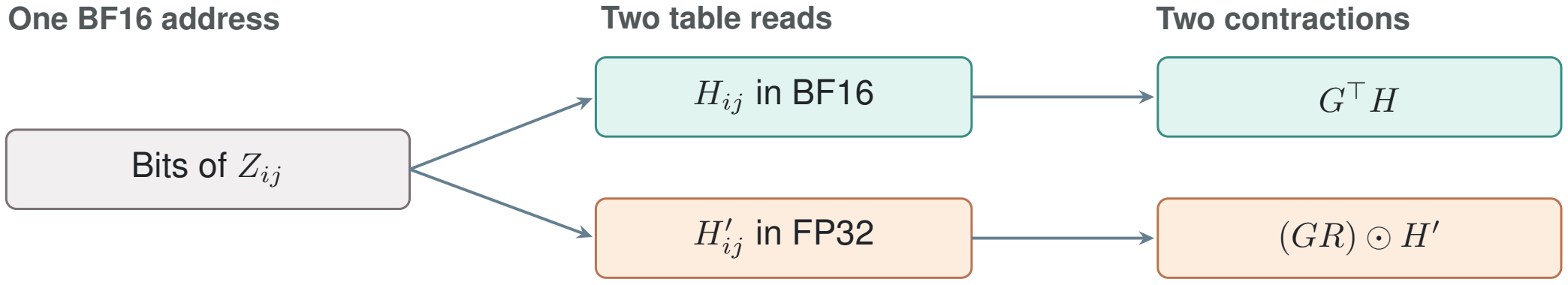
\apfig{gelu}{ap-gelu}{The mask path indexes two tables with the BF16 bits of $Z_{ij}$. The first returns the activation. The second returns the FP32 derivative evaluated at that same rounded input.}
\anote{\aname{sam3:Matched}\textbf{Matched initialization} applies the same memory fill to both programs. Unscale, clip once at 0.1 and preserve the overflow check.}

% wan/p0-adjoint-20261221/{route,replacement,transpose,frontier}.py,
% wan/p0-capacity-20261221/capacity.py and p0-partition-20261221/stream.py.
\appmodel{wan}{Wan2.1-1.3B}
\atitle{Compute the score derivative once and read its transpose}
\anote{At 49 frames, ENIGMA replaces 30 square attention derivatives over 20,280 positions. The rectangular text path stays unchanged. For width 128, output $O=PV$ and incoming derivative $D=\bar O$, recover probabilities from the saved row log normalizer $\ell_i$.}
{\[
 \begin{aligned}
 P_{ij}&=\exp(Q_i K_j^\top/\sqrt{128}-\ell_i), &
 T_{ij}&=P_{ij}(D_i V_j^\top-D_i O_i^\top),\\
 \bar K&=T^\top Q/\sqrt{128}, &
 \bar Q&=TK/\sqrt{128},\qquad \bar V=P^\top D .
 \end{aligned}
\]}
\anote{Each 64-column tile computes $\bar K,\bar V$ and writes its part of $T^\top$ into a reusable BF16 buffer per active head. Row tiles then read it for $\bar Q$. Pad to 20,288 positions and exclude the padding from normalization.}
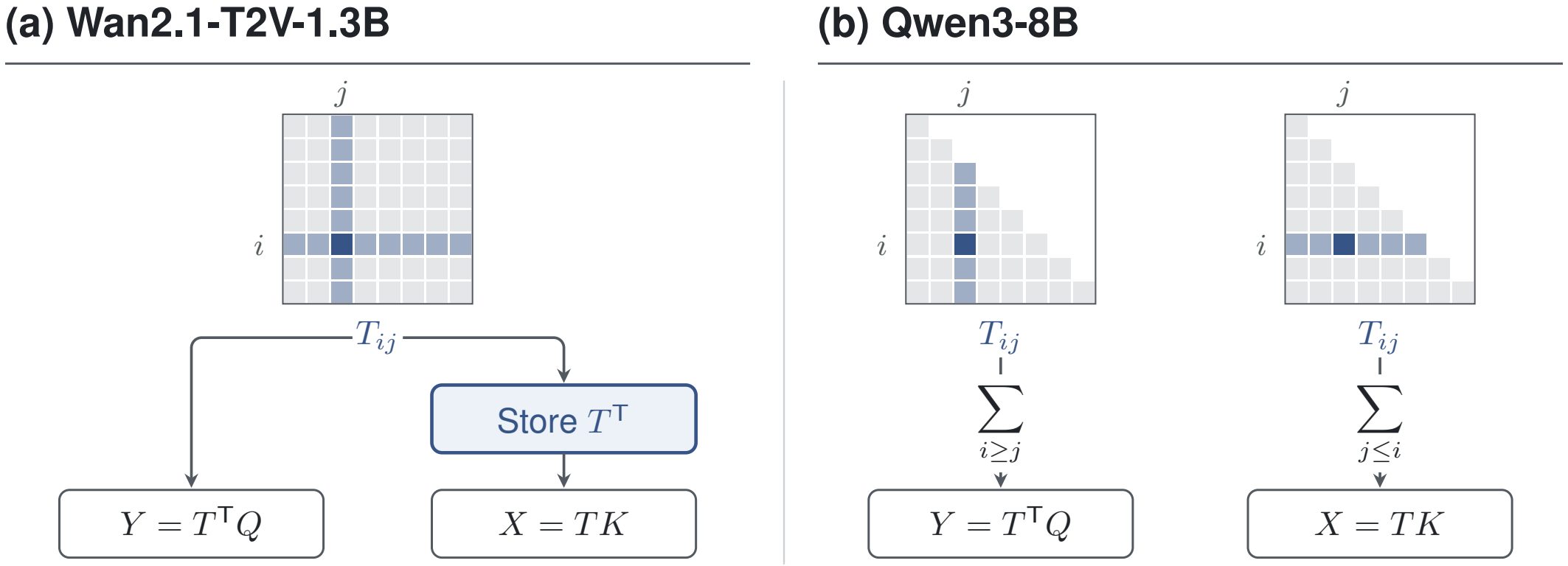
\apfig{shared-matrix}{shared-matrix}{Wan shares the highlighted entry between $X=TK$ and $Y=T^\top Q$ before scaling. Qwen3 computes it twice, traversing only the visible triangle.}

\atitle{Stage tensors around one global clip}
\anote{\aname{wan:Quad}\textbf{Quad} saves $O$ for reductions of length at least 2,048 so checkpoint recomputation can skip that sum. \aname{wan:Exact}\textbf{Exact} stages tensors and prefetches them for the native backward. \aname{wan:Fast}\textbf{Fast} adds the transpose above. \aname{wan:Low}\textbf{Low} also transfers completed gradients and both moments to pinned host memory.}
\anote{Record $s_i=\|g_i\|_2$ after the last contribution to each gradient. Group the 825 tensors by dtype and order into 92 groups of about 40\,MiB each. Restore group $b$ after its transfer and the moment write for $b-3$ finish. Every group uses $c=\min(1,1/(\|s\|_2+10^{-6}))$ before AdamW. Advance the schedule once.}

% Same measurements as the allocator-limit table in paper/latex/experiments/wan-p0.tex.
\par\noindent\begin{minipage}{\linewidth}
\refstepcounter{table}\label{tab:wan-p0-budget}
\small\textbf{Table \thetable.} Warm updates under an allocator limit. The baseline exceeds 16\,GiB at batch two.\par\vspace{3pt}
\sffamily\renewcommand{\arraystretch}{1.08}
\begin{tabular*}{\linewidth}{@{\extracolsep{\fill}}lrrrrr@{}}
\toprule
Program & Limit (GiB) & Batch & Seconds & Videos/s & Pinned (GiB)\\\midrule
Baseline & 16 & 1 & 9.595 & 0.1042 & 0\\
Exact & 16 & 2 & 19.041 & 0.1050 & 6.03\\
Fast & 16 & 2 & 12.112 & 0.1651 & 6.03\\
Low & 8 & 2 & 12.701 & 0.1575 & 15.03\\
\bottomrule
\end{tabular*}\end{minipage}\par

% smolvla/p2-dense-20261221/{train_dense,entry8}.py and
% p2-stream-20261221/{training_stream,connect,lattice}.py.
\appmodel{smolvla}{SmolVLA}
\atitle{Write each activation in the layout its consumer reads}\label{code:smolvla:Entry}
\anote{\textbf{Entry.} For each new $256^2$ camera view, one gather writes the $512^2$ patch layout. At output coordinate $r$, clamp the neighbors of $r/2-1/4$, interpolate columns before rows, apply $2x-1$ and round to BF16. Embed RGB in eight lanes by padding with five zeros. Apply the same embedding $J$ to each filter, so $(Jw)^\top(Jx)=w^\top x$.}
\anote{In the twelve frozen visual blocks, the first product expands 768 channels to 3,072. Accumulate in FP32 and round to BF16 before adding the bias. Evaluate tanh GELU $\phi$ in that kernel. Store the activation $H$ once, skipping the write and read of the preactivation.}
{\[
 H=\phi\!\left(\operatorname{BF16}(XU^\top)+a\right),\qquad Y=HV^\top+b .
\]}

\atitle{Skip only derivatives with no trainable ancestor}\label{sec:smol-prefix}
\anote{The first 240 keys and values come from three groups of 64 image rows and 48 text slots. They cannot attend to the trainable state or actions. Let $P$ be the masked softmax of $QK^\top/8$, $Y=PV$ and $\Delta=\bar Y$. Keep every visible key in $P$ and every term in $\bar Q$. Let $I$ index the key and value rows with a trainable ancestor. Form $u_{ij}=P_{ij}\Delta_i V_j^\top$ and compute}
{\[
 S_{ij}=\tfrac18(u_{ij}-P_{ij}\textstyle\sum_l u_{il}),\quad
 \bar Q=SK,\quad \bar K_I=S_{:I}^\top Q,\quad \bar V_I=P_{:I}^\top\Delta .
\]}
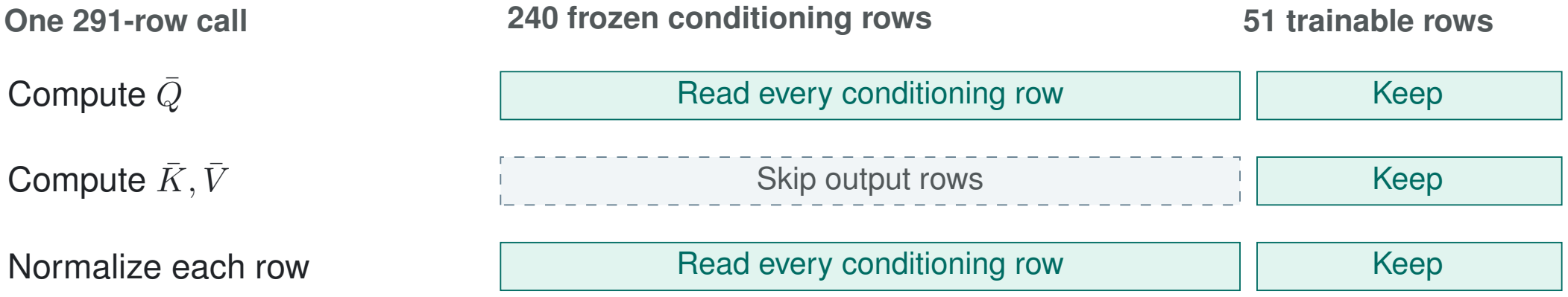
\apfig{prefix}{ap-prefix}{In a $67\times291$ call, only 51 rows of $\bar K$ and $\bar V$ reach trainable inputs. The $17\times241$ calls retain just the state row.}
\anote{The $50\times241$ calls keep all 241 rows because a trainable projection reads the frozen features. Where three heads share keys, stack their queries for the forward product. In the backward pass reduce within each head before rounding and combining the three contributions.}

% dit/robustness-20261219/{xl.objective,longsum.factor,longsum.product}.py,
% dit/xl-a6000-search-20261219-bf16/{schedule,longsum}.py and dit-uvl-20261222.
\appmodel{dit}{DiT}
\atitle{Pass the operands of a gradient to AdamW}
\anote{For $Y=XW^\top+b$, let $D=\bar Y$ include every downstream contribution. Preserve the detached noise prediction in the variance loss. When a complete weight gradient is a single product $G=D^\top X$, return contiguous $D,X$ in its place and remove the unused product. The pass looks through a final FP32 cast and cancelling transposes. It requires both output dimensions to be multiples of 64, matching operand types and inner length $1\le K\le8192$.}
\aname{dit:U}
\anote{\textbf{U.} Each kernel instance completes a $64\times64$ tile. For $K\le8$ it adds outer products directly. Otherwise it processes 32 terms at a time in FP32. Let $R$ be the identity in FP32 or a BF16 round trip under autocast. With step count $t$ after increment and zero decay, each entry gives}
{\[
 \begin{aligned}
 g&=R\!\left(\sum_{k=1}^KD_{ki}X_{kj}\right),&
 m'&=.9m+.1g,\qquad v'=.999v+.001g^2,\\[-1pt]
 && w'&=w-\frac{\alpha_t}{1-.9^t}\frac{m'}{\sqrt{v'/(1-.999^t)}+10^{-8}} .
 \end{aligned}
\]}
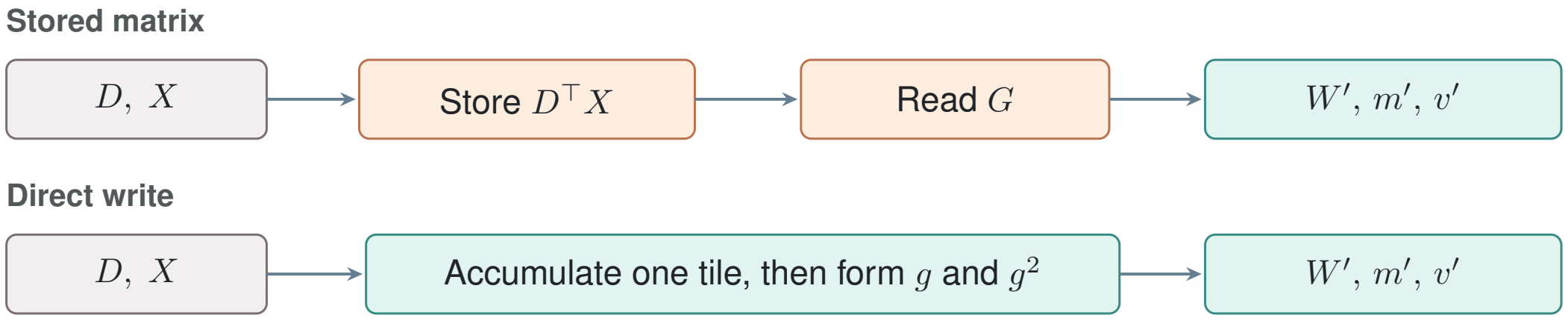
\apfig{dit-state}{storage}{U bypasses the full gradient buffer. Complete the sum before squaring it to preserve the cross terms. No global clip delays the three writes.}

\atitle{Order the tiles and release their operands}
\anote{\aname{dit:V}\textbf{V.} Group products by inner length and dtype. Within each product, sort tile indices $(i,j)$ by $(\lfloor i/4\rfloor,j,i)$. Up to four consecutive tiles can reuse the same columns of $X$ without changing the order of the sum.}
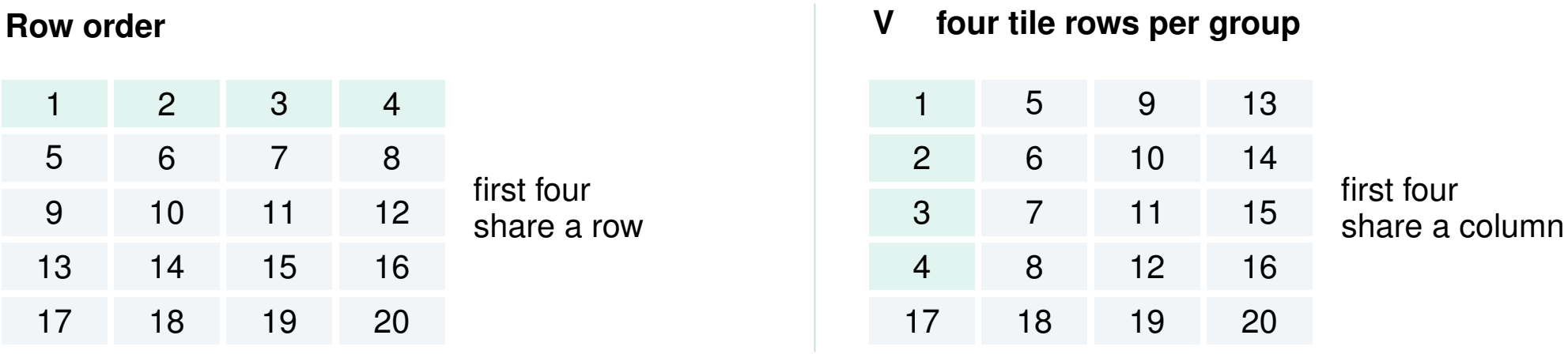
\apfig{tiles}{ap-tiles}{Numbers give the order of the work list. A final partial group visits each remaining tile once.}
\anote{\aname{dit:L}\textbf{L.} \aname{dit:Retain}\textbf{Retain} holds the factor tuple until the next call. \aname{dit:Release}\textbf{Release} drops the reference after queuing the last read. Subsequent allocations on the same CUDA stream can reuse the storage. The ablation switches U, V and L independently. Even $000$ extracts factors.}
\anote{The published BF16 XL/2 case at $256^2$, batch two, uses four warps per long tile (Cache4). The other 39 cases use the generic implementation.}

\anote{\examplehead{dit-more}{DiT-S/2} After expanding products and stabilizing exponential differences, combine 13 compatible products into one contraction, $\sum_{i=1}^{13} A_iB_i=[A_1\cdots A_{13}][B_1^\top\cdots B_{13}^\top]^\top$. \examplehead{dit-budget}{Capacity} Pair eight schedules with the default or reduced cuBLAS workspace (\texttt{:16:8}). Two of the 16 combinations fit at 460\,MiB and all fit at 640\,MiB.}

% Additional Transformer control outside the 85-case comparison. This snapshot is
% self-contained. Source paths below are provenance, never build inputs.
\begingroup
% Shared by the two final experiment subsections.
\tikzset{
  study/.style={paper,inner sep=0pt,outer sep=0pt,text=black,font=\micro,
                line join=round,line cap=round},
  sthead/.style={anchor=west,font=\fine\bfseries},
  stlabel/.style={font=\micro\bfseries},
  stgrid/.style={draw=FlowRule,line width=.43pt},
  stbase/.style={draw=FlowLine,line width=.74pt,dash pattern=on 2.8pt off 2.1pt},
  stcurve/.style={draw=FlowAccent,line width=1.5pt},
  stopen/.style={draw=Teal,line width=1.5pt,dash pattern=on 3.4pt off 1.9pt}}
\newcommand{\studytitle}[4]{%
  \node[sthead] at (#1,#2) {#4};
  \draw[stgrid,line width=.7pt] (#1,#2-8)--++(#3,0);}
\newcommand{\studykey}[4]{%
  \draw[#3] (#1,#2)--++(14,0);
  \node[anchor=west] at (#1+18,#2) {#4};}
\newcommand{\studyline}[3]{%
  \fill[FlowTint] (#1,#2-9) rectangle ++(146,18);
  \node[stlabel] at (#1+73,#2) {#3};}
\newcommand{\studyspacing}{%
  \setlength{\parskip}{4pt plus .08fill minus .5pt}%
  \setlength{\intextsep}{9pt plus .07fill minus 1pt}}

\appmodel{extra}{Decomposing and Visualizing a Transformer Update}\label{extra:profile}
\newcommand{\extrafig}[2]{\apfig{extra-#1}{extra-#1}{#2}}
% See anc/appendix_H for the original and rewritten updates.
% Curves use the common full-comparison time range of the two web captures.
% Time moves horizontally. Heights in the data are fractions of one window.
\newcommand{\profileaxes}[3]{%
  \def\proftime{#1}\def\profx{#2}%
  \foreach \px/\tick in {#3}{
    \draw[stgrid] (\px,0)--(\px,\profhi);
    \node[anchor=north,yshift=-32pt] at (\px,0) {\tick};}
  \foreach \py/\tick in \profsteps{
    \draw[stgrid] (0,\py)--(418,\py);
    \node[anchor=east,xshift=-5pt] at (0,\py) {\tick\%};}}
% PGF rectangles retain the measured sub-point intervals even in the enlarged PDF.
% Keep copy/fill markers separate from the duration rectangles.
\newcommand{\ktrace}[2]{\pgfpathrectangle{\pgfqpoint{#1pt}{-3.1pt}}{\pgfqpoint{#2pt}{6.2pt}}}
\newcommand{\mtrace}[2]{\ktrace{#1}{#2}\pgfusepath{fill}\pgfpathmoveto{\pgfqpoint{#1pt}{1.4pt}}\pgfpathlineto{\pgfqpoint{#1pt}{5.5pt}}\pgfusepath{stroke}}
\newcommand{\profileband}[6]{%
  \begin{scope}[y=1pt,yshift=#3pt]
    \node[anchor=east,xshift=-4pt,font=\sffamily\footnotesize,text=#2] at (0,0) {#1};
    \path[draw=FlowRule,line width=.42pt,fill=#2!6] (0,-3.7) rectangle (#4,3.7);
    \begin{scope}
      \pgfsetfillcolor{#2}#5
      \pgfsetfillcolor{Teal}\pgfsetstrokecolor{Teal}\pgfsetlinewidth{.72pt}\pgfsetbuttcap
      #6
    \end{scope}
  \end{scope}}
\newcommand{\profilecursor}{%
  \node[anchor=north east,xshift=-14pt,yshift=-32pt] at (0,0) {ms};
  \draw[stbase,draw=FlowLine] ([yshift=-28pt]\profx,0)--(\profx,\profhi);
  \node[stlabel,anchor=south,fill=FlowTint,rounded corners=2pt,inner sep=1.5pt,yshift=1pt]
    at (\profx,\profhi) {\proftime\,ms};}
\newcommand{\profilelines}[5]{%
  \node[sthead] at (0,#2+#3+21) {#4};
  \draw[FlowAccent,line width=1.8pt] (234,#2+#3+21)--++(14,0);
  \node[anchor=west] at (252,#2+#3+21) {Original};
  \draw[Rust,line width=1.8pt] (301,#2+#3+21)--++(14,0);
  \node[anchor=west] at (319,#2+#3+21) {Rewrite};
  \draw[Teal,line width=1.1pt] (379,#2+#3+17)--++(0,8) (382,#2+#3+17)--++(0,8);
  \node[anchor=west] at (388,#2+#3+21) {Copy / fill start};
  \def\profhi{#5}%
  \ifdim#5pt=1pt\def\profsteps{0/0,.5/50,1/100}\else
   \def\profsteps{0/0,.05/5,.1/10}\fi
  \begin{scope}[shift={(35,#2)},y={#3/#5*1pt}]
    \input{appendices/figures/extra-#1-trace}
  \end{scope}}
\tikzset{profileop/.style={rounded corners=3pt,draw=FlowRule,fill=white,
           inner sep=3pt,align=center,minimum height=21pt,minimum width=73pt},
  profleft/.style={profileop,fill=FlowTint,draw=FlowAccent,line width=1.3pt,font=\micro\bfseries},
  profright/.style={profileop,fill=Sand,draw=Rust,line width=1.3pt,font=\micro\bfseries}}

\ah{Batch AdamW by parameter shape}
\anote{The agent keeps the four-layer Transformer and its gradients unchanged. For each shape, stack the weights, gradients and both moments in the same parameter order. Increment the step counters separately and broadcast each over its own slice. With $t_i$ the incremented counter and $\eta$ the current rate, the batched operations compute}
{\[
 \begin{aligned}
 M_i'&=M_i+0.1(G_i-M_i), &V_i'&=0.999V_i+0.001G_i^2,\\
 u_i&=-\eta/(1-0.9^{t_i}), &
 W_i'&=(1-0.01\eta)W_i+
 \frac{M_i'}{\sqrt{V_i'}/(u_i\sqrt{1-0.999^{t_i}})+10^{-8}/u_i}.
 \end{aligned}
\]}
\anote{No operation reduces over the stack axis. Select the updated slices, copy them back under the original names and advance the shared learning rate once. All 115 returned tensors match bitwise.}
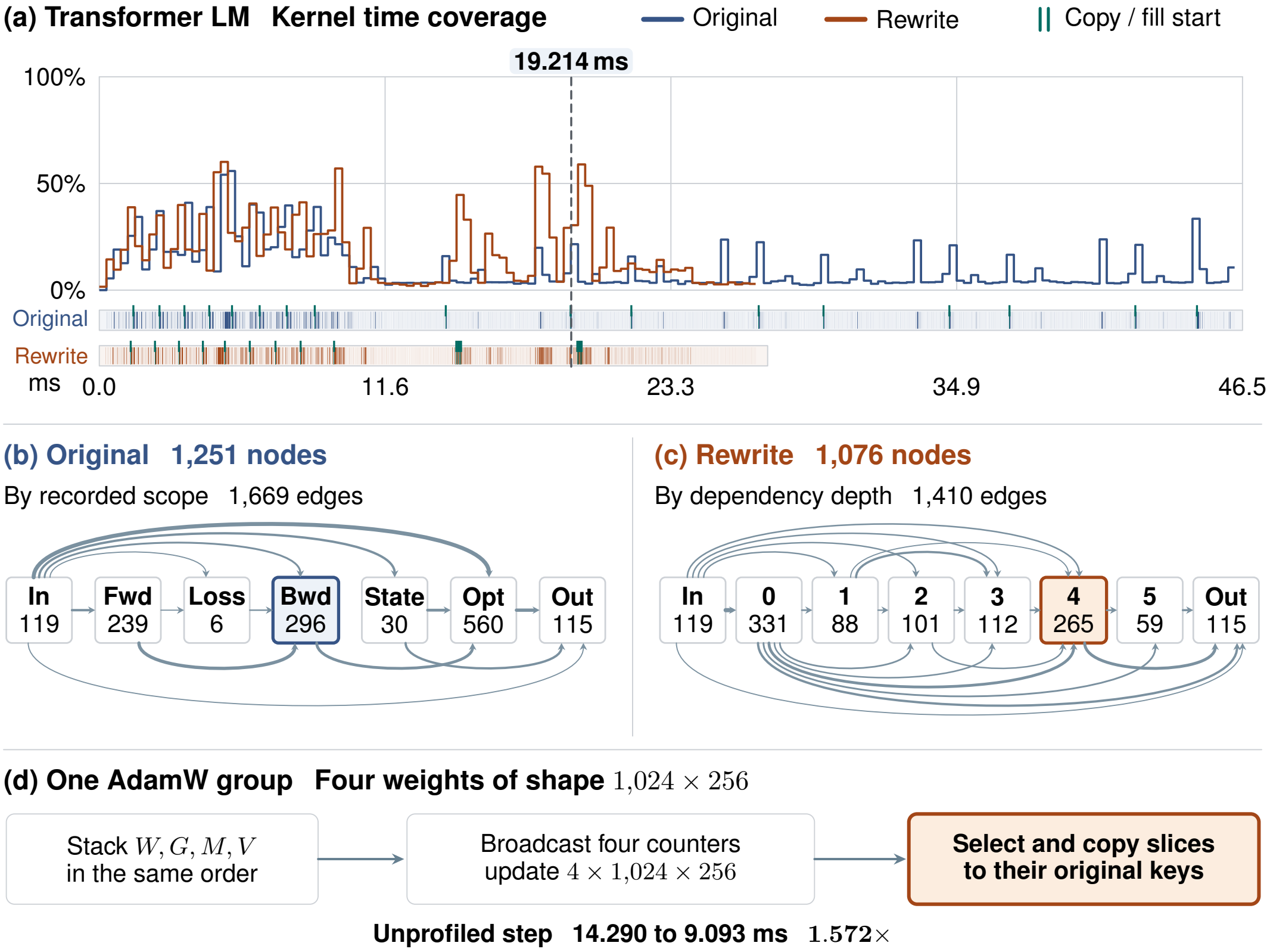
\extrafig{lm}{Transformer LM on an RTX A4000. The bands mark kernel intervals including reads and writes. At 19.214\,ms the original graph executes a matrix product and the rewrite copies an updated slice. Step times exclude profiling.}

\endgroup

% Rebuild the table with anc/appendix_I/table.py.
% Paired time medians from pairs.csv, matching the arm selection in
% qwen3-operators-20261223/table.py. TASO, TENSAT and Unity use that run.
% ENIGMA uses qwen3-fair-20261222 and the others qwen3-independent-20261223.
% Take C and T from each record's control_mode and effective exec_mode.
% C/T is the median of the four unrounded paired ratios, not a ratio of medians.
\begingroup
\appmodel{comparison}{ENIGMA vs. Other Optimization Strategies}
\setlength{\parskip}{4pt}
\noindent\begin{minipage}{\linewidth}
\refstepcounter{table}\label{tab:related}
\textbf{Table \thetable. Qwen3-0.6B LoRA on one RTX A6000.} $C$ and $T$ give seconds per update for the paired compiled baseline and the method. Speedup is the median of paired ratios. 
\par\vspace{5pt}
\footnotesize\sffamily\setlength{\tabcolsep}{1.1pt}\renewcommand{\arraystretch}{1.26}
\begin{tabular*}{\linewidth}{@{\extracolsep{\fill}}lrrr@{\hspace{7pt}}rrr@{\hspace{7pt}}rrr@{}}
\toprule
& \multicolumn{3}{c}{\textbf{Short, 10\,GiB}} & \multicolumn{3}{c}{\textbf{Long, 10\,GiB}} & \multicolumn{3}{c}{\textbf{Long, 5\,GiB}}\\
\cmidrule(r){2-4}\cmidrule(r){5-7}\cmidrule{8-10}
\textbf{Method} & $C$ (s) & $T$ (s) & $C/T$ & $C$ (s) & $T$ (s) & $C/T$ & $C$ (s) & $T$ (s) & $C/T$\\
\midrule
Compiled original & 3.902 & 3.902 & $1.000\times$ & 11.562 & 11.562 & $1.000\times$ & 11.794 & 11.794 & $1.000\times$\\
FlashAttention~\citep{flash} & 3.902 & 2.465 & $1.581\times$ & 11.562 & 5.552 & $2.083\times$ & 11.794 & 5.851 & $2.016\times$\\
TASO~\citep{taso} & 3.901 & 1.986 & $1.963\times$ & 11.554 & 4.406 & $2.623\times$ & 11.785 & 4.515 & $2.610\times$\\
TENSAT~\citep{tensat} & 3.901 & 1.986 & $1.963\times$ & 11.554 & 4.406 & $2.623\times$ & 11.785 & 4.515 & $2.610\times$\\
Unity~\citep{unity} & 3.901 & 2.030 & $1.920\times$ & 11.554 & 4.507 & $2.563\times$ & 11.785 & 4.627 & $2.546\times$\\
MONeT~\citep{monet} & 3.902 & 1.549 & $2.519\times$ & 11.562 & 3.476 & $3.325\times$ & 11.794 & 11.794 & $1.000\times$\\
KernelFuser~\citep{kf} & 3.902 & 2.001 & $1.948\times$ & 11.562 & 4.449 & $2.599\times$ & 11.794 & 11.794 & $1.000\times$\\
AlphaEvolve~\citep{alphaevolve} & 3.902 & 1.697 & $2.298\times$ & 11.562 & 3.841 & $3.014\times$ & 11.794 & 8.464 & $1.655\times$\\
\midrule
\textbf{ENIGMA} & 3.850 & \textbf{0.885} & $\mathbf{4.345\times}$ & 11.474 & \textbf{1.909} & $\mathbf{6.023\times}$ & 11.830 & \textbf{1.909} & $\mathbf{6.200\times}$\\
\bottomrule
\end{tabular*}
\end{minipage}

\anote{\textbf{Setup.} We adapt the \href{https://qwen.readthedocs.io/en/stable/training/ms_swift.html}{Qwen3-8B MS-SWIFT recipe} to \href{https://huggingface.co/Qwen/Qwen3-0.6B/tree/c1899de289a04d12100db370d81485cdf75e47ca}{Qwen3-0.6B}. AdamW trains rank-eight adapters on 16 sequences (15k or 32k tokens). In all three settings, ENIGMA pairs the FlashAttention forward kernel with a custom backward pass. Each search gets eight initial trials and 16 proposals per seed.}

\anote{\textbf{Evaluation.} We check two held-out updates and report second-step medians over two seeds and both execution orders. Each run times its own baseline with warm replay at 10\,GiB or direct execution at 5\,GiB. ENIGMA uses a separate dropout replay implementation. TASO and TENSAT share timings for identical selected graphs.}
\par\vfill
\endgroup

\endgroup

\end{document}